\documentclass[letterpaper]{article}
\usepackage{aaai2027}

\usepackage[hyphens]{url}
\usepackage{graphicx}
\usepackage{natbib}
\usepackage{caption}
\usepackage{algorithm}
\usepackage{algorithmic}

\usepackage{xcolor}
\usepackage{multirow}

\usepackage{newfloat}
\usepackage{dsfont}

\usepackage{amsfonts}
\usepackage{amsthm}
\newtheorem{theorem}{Theorem}
\usepackage{amsmath}
\newtheorem{proposition}{Proposition}

\newtheorem*{restatedTheoremOne}{Theorem~\ref{thm:fractional_count}\ (restated)}
\newtheorem*{restatedTheoremTwo}{Theorem~\ref{thm:confidence_entropy}\ (restated)}
\newtheorem*{restatedPropositionOne}{Proposition~\ref{prop:mc_reduction}\ (restated)}

\usepackage{listings}
\DeclareCaptionStyle{ruled}{labelfont=normalfont,labelsep=colon,strut=off}
\floatstyle{ruled}
\newfloat{listing}{tb}{lst}{}
\floatname{listing}{Listing}

\usepackage{booktabs}

\title{PMI-OE: Propagating Decision Uncertainty to Final Outcomes in Multi-Step LLM Systems}
\newcommand{\PMIAuthorNames}{%
Tianhao Wang\textsuperscript{\rm 1}, Yuzhe Ou\textsuperscript{\rm 1},
Lance M. Kaplan\textsuperscript{\rm 2}, Audun J{\o}sang\textsuperscript{\rm 3},\\
Dong Hyun Jeong\textsuperscript{\rm 4}, Jin-Hee Cho\textsuperscript{\rm 5},
Feng Chen\textsuperscript{\rm 1}}
\author{\PMIAuthorNames}
\affiliations{%
\textsuperscript{\rm 1}The University of Texas at Dallas,
Richardson, TX 75080, USA\\
\textsuperscript{\rm 2}U.S. Army DEVCOM Army Research Laboratory,
Adelphi, MD 20783, USA\\
\textsuperscript{\rm 3}Department of Informatics, University of Oslo,
0316 Oslo, Norway\\
\textsuperscript{\rm 4}University of the District of Columbia,
Washington, DC 20008, USA\\
\textsuperscript{\rm 5}Virginia Tech,
Arlington, VA 22203, USA\\
\{tianhao.wang, yuzhe.ou, feng.chen\}@utdallas.edu,
lance.m.kaplan.civ@army.mil,\\
audun.josang@mn.uio.no, djeong@udc.edu, jicho@vt.edu
}

\begin{document}

\maketitle

\begin{abstract}
LLM agents solve complex tasks through multi-step decision processes, including
intermediate reasoning and interactions with tools or environments, before
producing a final answer or terminal state. Existing uncertainty quantification
methods primarily measure uncertainty at the token, action, or trajectory
level. Such uncertainty need not reflect uncertainty in the final outcome:
behaviorally different trajectories may be outcome-equivalent, while locally
confident decisions may lead to systematic failure. We introduce
\textbf{PMI-Outcome-Entropy (PMI-OE)}, a training-free framework that propagates
decision instability to an explicit distribution over final outcomes. PMI-OE
samples complete trajectories, maps them to task-specific, prediction-only
outcome buckets, and estimates propagated instability from alternative
decisions using PMI-inspired quantities. This evidence is combined with
intrinsic uncertainty to estimate how confidently each trajectory supports its
realized outcome. Each trajectory then contributes a confidence-dependent
mixture of its observed outcome and a reference distribution containing an
unobserved-outcome bucket. The entropy of the resulting distribution measures
uncertainty over the final result. We evaluate PMI-OE on three multi-step
decision-making benchmarks using three LLM backbones and three random seeds.
PMI-OE achieves the best failure-detection AUPR in all nine dataset--backbone
settings, outperforming the strongest competing baseline by
\(0.063\)--\(0.264\) AUPR and empirical outcome entropy by \(0.068\)
macro-average AUPR. Sampling, ablation, and sensitivity studies further show
that PMI-OE is sample-efficient, robust, and benefits from combining
outcome-level evidence with intrinsic and propagated decision signals.

\end{abstract}
\begin{links}
    \link{Code}{https://github.com/Mtigeroffsay/PMI-OE}
\end{links}

\section{Introduction}
\label{sec:introduction}

LLM agents solve complex tasks through sequences of
intermediate decisions before producing a final answer or outcome. These
decisions may correspond to tool calls and environment actions, as in database
agents, or to intermediate reasoning steps, as in multi-hop question answering.
This sequential structure creates a fundamental challenge for uncertainty
quantification (UQ): uncertainty in an intermediate decision need not imply
uncertainty in the final outcome. Different decision paths can be functionally
equivalent, whereas a locally confident decision can silently commit the model
to failure. Token-, action-, or step-level uncertainty therefore does not
necessarily measure uncertainty about what the model ultimately accomplishes.

\begin{figure*}[t]
    \centering
    \includegraphics[width=\textwidth]{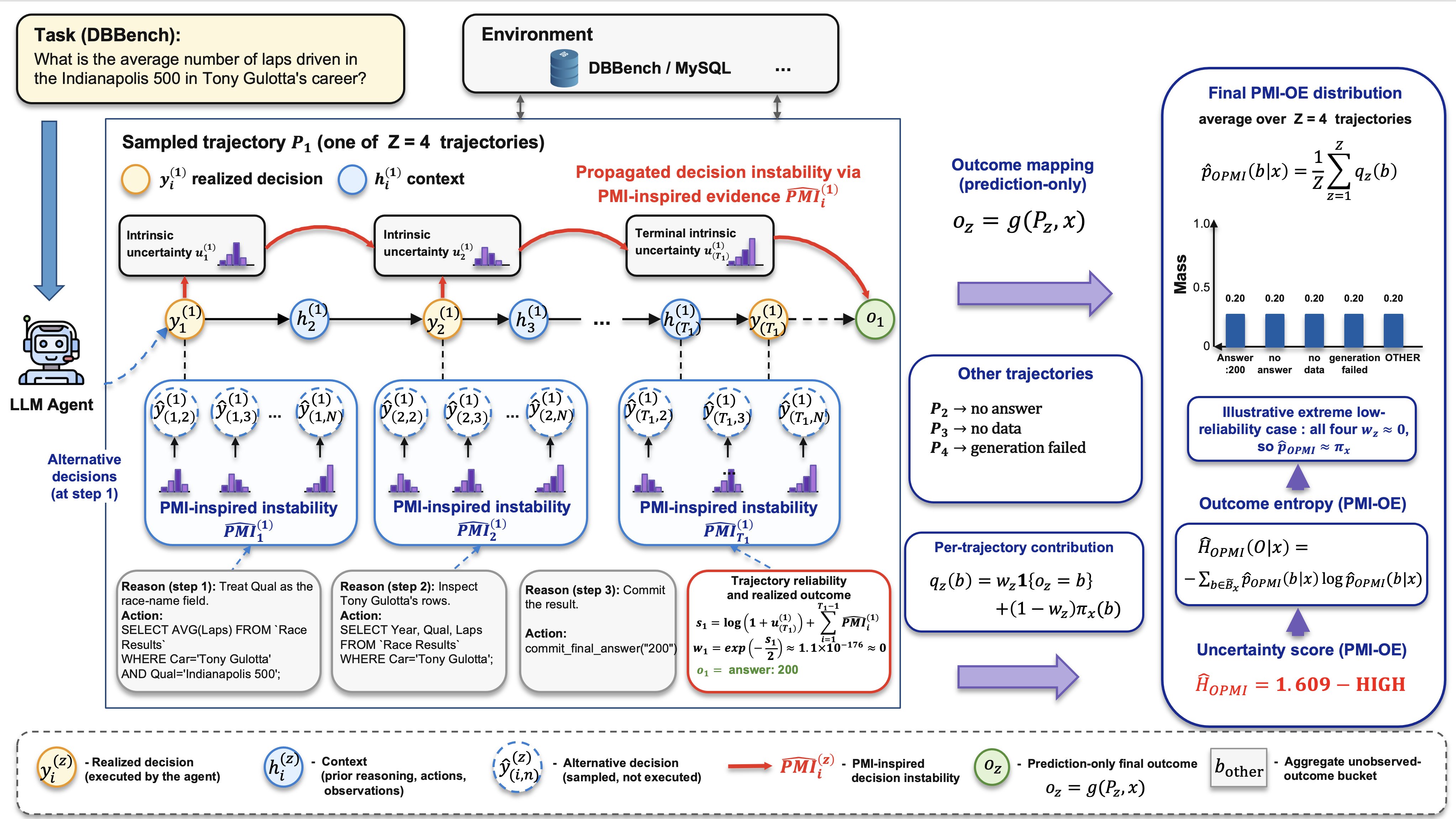}
    \caption{Overview of PMI-OE on a DBBench example. PMI-inspired local
disagreement is accumulated along each realized trajectory and combined with
terminal intrinsic uncertainty to assign confidence. Prediction-only outcome
buckets receive confidence-weighted evidence; residual mass is distributed over
the observed outcomes and OTHER. The low-confidence limit is schematic.}
    \label{fig:overview}
\end{figure*}

Existing methods provide two complementary but incomplete views of agent
uncertainty. First, token-, action-, and trajectory-level methods measure
likelihood, disagreement, or propagated instability within an execution
\citep{malinin2020uncertainty,han2024uala,zhao2025uncertainty,duan2025uprop}. UProp,
for example, decomposes sequential uncertainty into intrinsic uncertainty and
uncertainty propagated from earlier decisions using a PMI-inspired surrogate
\citep{duan2025uprop}. \textcolor{black}{These methods preserve information about how a model
acts or reasons, but assign each trajectory a scalar score without explicitly
modeling final-outcome equivalence. Because many tasks admit multiple valid
solution paths, harmless variation among trajectories that converge to the same
outcome may inflate uncertainty estimates without implying uncertainty about
the final outcome.} Second, outcome-level methods preserve terminal semantics.
Self-consistency aggregates answers from multiple reasoning paths
\citep{wang2023selfconsistency}, while semantic entropy measures uncertainty
over meaning-equivalent response classes
\citep{kuhn2023semantic,farquhar2024detecting}. Applied to multi-step LLM
systems, these methods suggest mapping complete trajectories to task-specific
semantic outcome buckets and computing entropy over their empirical
frequencies.

Taken together, existing methods face three limitations. First, scalar
step- or trajectory-level scores discard terminal semantics and can conflate
harmless variation in decision paths with meaningful outcome disagreement.
Second, empirical outcome distributions assign equal evidential weight to
internally stable and unstable trajectories, even when the latter provide
weaker support for their realized outcomes. Third, finite-sample estimators
place no mass on unobserved outcomes and can therefore interpret fragile
consensus as unwarranted certainty. Existing approaches thus preserve either
decision stability or outcome semantics, but do not use the former to determine
the evidential strength of the latter. Addressing this gap requires an estimator
that (i) represents complete terminal outcomes, (ii) distinguishes stable from
unstable support for an observed outcome, and (iii) avoids treating unstable
finite-sample consensus as definitive.

We introduce \textbf{PMI-OE}, a novel training-free estimator designed around
these requirements. \textcolor{black}{We sample trajectories and use task-specific
adapters to group them into prediction-only outcome buckets according to their
normalized final answers or terminal states, without using correctness labels.}
At each visited step, we sample alternative decisions from the same
conditional policy without executing them. Their agreement with the executed
decision provides a PMI-inspired measure of local instability. We accumulate
this evidence along the realized trajectory and combine it with terminal
intrinsic uncertainty to estimate the confidence with which each trajectory
supports its realized outcome.
Figure~\ref{fig:overview} illustrates the overall workflow.

PMI-OE uses this confidence to modify the outcome-distribution estimator
itself. Each trajectory assigns its confidence mass to its realized outcome and
distributes the remaining mass according to an adaptive uniform reference distribution containing an
unobserved-outcome bucket. The resulting distributions are averaged before
entropy is computed. PMI-OE thus retains terminal semantics while using
decision stability to determine how strongly each trajectory supports its
outcome.

When all trajectories are fully reliable, the estimator
reduces exactly to empirical outcome entropy.

We evaluate PMI-OE on AgentBench-DB, StrategyQA, and HotpotQA using Qwen
3.5 9B, Gemma 3 12B, and GPT-OSS 20B across nine dataset--backbone settings
and three seeds. PMI-OE achieves the best failure-detection AUPR in all nine
settings, outperforming the best external baseline by
\(6.3\)--\(26.4\) AUPR points and \(5.4\)--\(14.7\) AUROC points. Its
macro-average performance is \(66.4\%\) AUPR and \(78.3\%\) AUROC, versus
\(59.6\%\) and \(75.4\%\) for unweighted Monte Carlo outcome entropy.
Controlled studies further show sampling efficiency, complementary benefits
from intrinsic and propagated uncertainty, and stability across a 16-fold
range of kernel sharpness. Our contributions are fourfold:
\begin{itemize}
    \item We formulate the uncertainty quantification of LLM sequential decision as uncertainty over prediction-only terminal
    outcomes and identify the mismatch between outcome disagreement and
    uncertainty along a trajectory.
    \item We propose PMI-OE, a confidence-weighted outcome-distribution
    estimator that uses accumulated local instability to weight
    complete trajectories and reduces to empirical outcome entropy
    when trajectories are fully reliable.
    \item We theoretically characterize PMI-OE as a reliability-weighted
fractional-evidence estimator, rather than a post-hoc penalty added to outcome
entropy. We prove that, under a uniform reference distribution, decreasing
global trajectory confidence cannot reduce estimated outcome entropy when the
relative outcome evidence remains fixed. We further show that empirical Monte
Carlo outcome entropy is recovered exactly when all trajectories are assigned
full confidence.
    \item Across three benchmarks, three backbones, and three seeds, we show
    consistent improvements over token-, semantic-, action-, and
    trajectory-level UQ methods, supported by sampling, component, and
    sensitivity analyses.
\end{itemize}

\section{Related Work}
\label{sec:related_work}

\textbf{Uncertainty quantification for language generation.}
Classical estimators derive uncertainty from model likelihoods or variation
among sampled responses. Perplexity (\textbf{PPL}) and predictive entropy
(\textbf{PE}) use sequence probabilities \citep{malinin2020uncertainty}, while
lexical similarity (\textbf{LS}) measures surface-form agreement
\citep{fomicheva2020unsupervised}. Semantic entropy (\textbf{SE}) instead
clusters meaning-equivalent responses before computing entropy
\citep{kuhn2023semantic,farquhar2024detecting}. Other black-box methods analyze
the geometry of sampled responses: graph degree uncertainty (\textbf{DEG})
measures semantic connectivity \citep{lin2024generating}, semantic density
(\textbf{SD}) measures local concentration in semantic space
\citep{qiu2024semantic}, and sentence-level SAR (\textbf{SentSAR}) combines
likelihood with semantic relevance \citep{duan2024shifting}. These methods were
developed primarily for single-turn generation; aggregating their scores along
an agent trajectory does not reveal whether different decisions ultimately
produce the same outcome.

\textbf{Uncertainty in multi-step agents.}
Uncertainty-aware agents use confidence to control tool invocation
\citep{han2024uala}, and SAUP propagates step uncertainty using
situation-dependent importance weights \citep{zhao2025uncertainty}. Relatedly,
\textbf{UProp} decomposes sequential uncertainty into intrinsic and propagated
components, approximating the latter with a PMI-inspired estimator
\citep{duan2025uprop}. This captures temporal dependence but ultimately reduces
each trajectory to a scalar, potentially penalizing different decision paths
that reach the same outcome. Direct success-probability elicitation and
trajectory calibration provide alternative agent-level confidence estimates
\citep{kadavath2022language,kaddour2026agentic,barkan2025capable,
zhang2026agenticcalib}, but may inherit model overconfidence or require labeled
calibration data.

\textbf{Outcome sampling-based methods.}
Self-consistency aggregates answers from reasoning paths
\citep{wang2023selfconsistency}, while semantic entropy represents uncertainty
over meaning-equivalent response classes
\citep{kuhn2023semantic,farquhar2024detecting}. They motivate our
Monte Carlo outcome-entropy baseline (\textbf{MC-OE}), but they treat sampled
outcomes uniformly and are formulated for answer generation.
Interactive agents pose two additional challenges: terminal outcomes can be structured
environment states rather than text answers, and trajectories reaching an
outcome can differ substantially in internal stability. Both require jointly modeling outcome semantics and trajectory reliability.

PMI-OE addresses both challenges directly. Task-specific, prediction-only
adapters map complete trajectories to buckets representing normalized answers
or structured terminal states. Intrinsic uncertainty and accumulated PMI-inspired local
instability then determine how strongly each trajectory supports its realized
outcome. \textcolor{black}{Relative to step-aggregated methods, PMI-OE preserves terminal
semantics; relative to UProp, it uses intrinsic and propagated uncertainty to
weight realized outcomes against a reference distribution, yielding an outcome
distribution rather than only a scalar trajectory score.} PMI-OE is
training-free, uses no correctness labels during estimation, and reduces
exactly to MC-OE when all sampled trajectories are fully reliable.

\section{Problem Setup}
\label{sec:problem_setup}

\textcolor{black}{Let \(x\) denote a task input and \(\pi_\theta\) a frozen LLM policy.
Executing the policy on \(x\) induces a distribution
\(p_\theta(P\mid x)\) over complete trajectories. We sample \(Z\)
trajectories,
\[
P_z
=
\left(
h_1^{(z)},y_1^{(z)},\ldots,
h_{T_z}^{(z)},y_{T_z}^{(z)}
\right),
\qquad z=1,\ldots,Z,
\]
where \(h_i^{(z)}\) is the context available at step \(i\),
\(y_i^{(z)}\) is the realized decision, and \(T_z\) is the trajectory
length. The context may contain the task input, previous reasoning or
decisions, and, when applicable, tool calls and environment observations.
Trajectory lengths may differ across samples.}

\textcolor{black}{To estimate local decision uncertainty without altering the realized
trajectory, we additionally sample \(N-1\) alternative decisions conditioned
on the same history. Together with the executed decision, they form
\begingroup\small
\begin{equation}
\mathcal{Y}_i^{(z)}
=
\left\{
\widetilde y_{i,1}^{(z)},\ldots,
\widetilde y_{i,N}^{(z)}
\right\},
\qquad
\widetilde y_{i,1}^{(z)}=y_i^{(z)},
\end{equation}
\endgroup
where
\(\widetilde{y}_{i,n}^{(z)}
\sim \pi_\theta(\cdot\mid h_i^{(z)})\).
Only \(y_i^{(z)}\) is retained in the realized trajectory; the remaining
candidates are not used to alter task execution and provide only local
evidence about decision stability.}

\section{Preliminaries: Pointwise Mutual Information}
\label{sec:preliminaries_pmi}

UProp~\cite{duan2025uprop} is a recent approach designed to approximate the following expected trajectory uncertainty:

\[
H_{\pi}(\mathbf{P}\mid x)
=
\mathbb{E}_{P\sim p_\theta(\cdot\mid x)}
\left[
-\sum\nolimits_{i=1}^{T(P)}
\log \pi_\theta(y_i\mid h_i)
\right],
\]
where \(\mathbf{P}\) denotes a random trajectory induced by the frozen
agent policy  (LLM backbone) and task input $x$.

\textcolor{black}{Let \(\mathcal{P}=(Y_1,\ldots,Y_T)\sim p_\theta(\cdot\mid x)\) denote a random
decision trajectory, where \(Y_t\) is the decision at step \(t\) and
\(Y_{1:t-1}=(Y_1,\ldots,Y_{t-1})\) is its preceding decision sequence.} UProp decomposes the uncertainty of a later decision into intrinsic and
extrinsic components. By the chain rule of mutual information,
\begingroup\small
\begin{equation}
\begin{aligned}
H(Y_t\mid x)
&=
\underbrace{
H(Y_t\mid Y_{1:t-1},x)
}_{\mathrm{IU}_t}
+
\underbrace{
I(Y_t;Y_{1:t-1}\mid x)
}_{\mathrm{EU}_t} \\
&=
H(Y_t\mid Y_{1:t-1},x)
+
\sum_{i=1}^{t-1}
I(Y_t;Y_i\mid Y_{i+1:t-1},x).
\end{aligned}\nonumber
\end{equation}
\endgroup
Intrinsic uncertainty \(\mathrm{IU}_t\) is the uncertainty remaining in the
current decision after conditioning on the realized history. Extrinsic
uncertainty \(\mathrm{EU}_t\) captures information contributed by preceding
decisions and propagated to step \(t\).

Each conditional mutual-information term is the expectation of conditional
pointwise mutual information:
\begingroup\small
\begin{equation}
I(Y_t;Y_i\mid Y_{i+1:t-1},x)
=
\mathbb{E}
\left[
\operatorname{PMI}
\left(
Y_t;Y_i\mid Y_{i+1:t-1},x
\right)
\right],\nonumber
\end{equation}
\endgroup
where
\begingroup\small
\begin{equation}
\operatorname{PMI}
\left(
y_t;y_i\mid y_{i+1:t-1},x
\right)
=
\log
\frac{
p(y_t\mid y_i,y_{i+1:t-1},x)
}{
p(y_t\mid y_{i+1:t-1},x)
}.\nonumber
\end{equation}
\endgroup

These conditional probabilities are generally unavailable in interactive
LLM-agent environments. UProp therefore replaces each intractable term with a
sampling-based, PMI-inspired surrogate. Given the executed decision
\(y_i^{(z)}\) and candidate set \(\mathcal{Y}_i^{(z)}\), it defines
$
K_\tau(d)
=
\exp\left(-\frac{\tau d^2}{2}\right),
$
\textcolor{black}{where \(d(a,b)=1-\operatorname{FuzzRatio}(a,b)/100\in[0,1]\) is the normalized
fuzzy-string distance between lowercased decisions, and \(\tau>0\) controls
kernel precision.}

The local instability surrogate at
step \(i\) is
\begingroup\small
\begin{equation}
\widehat{\operatorname{PMI}}_i^{(z)}
=
-\log
\left[
\frac{1}{N}
\sum\nolimits_{n=1}^{N}
K_\tau
\left(
d\left(
y_i^{(z)},
\widetilde y_{i,n}^{(z)}
\right)
\right)
\right].\nonumber
\end{equation}
\endgroup
Agreement between the executed and candidate decisions produces a small value,
whereas local decision instability produces a large value. UProp accumulates
these quantities as
\begingroup\small
\begin{equation}
\widehat{\mathrm{EU}}_t^{(z)}
=
\sum_{i=1}^{t-1}
\widehat{\operatorname{PMI}}_i^{(z)},
\qquad
\widehat H_t^{(z)}
=
\widehat{\mathrm{IU}}_t^{(z)}
+
\widehat{\mathrm{EU}}_t^{(z)}. \nonumber
\end{equation}
\endgroup
The stepwise quantities are subsequently aggregated into a scalar uncertainty
score for the trajectory.

This mechanism captures how instability in earlier decisions propagates
through a trajectory, but it remains agnostic to the trajectory's semantic
final outcome. In particular, it neither consolidates distinct trajectories
that reach the same outcome nor represents probability mass across competing
outcomes. PMI-OE retains UProp's propagated decision evidence but changes
the object of uncertainty estimation from expected trajectory uncertainty ($H_{\pi}(\mathbf{P}\mid x)$) to an explicit distribution over final outcomes.

\section{Our Approach: PMI-OE}
\label{sec:outcome_pmi}

PMI-OE consists of two stages. First, we map sampled agent trajectories to semantic outcome buckets and formulate uncertainty as the entropy of the induced distribution over final outcomes. Second, we use intrinsic and accumulated local decision instability to estimate the reliability of each trajectory and adjust how strongly it supports its realized outcome. This produces a confidence-aware outcome distribution that captures both disagreement among observed outcomes and uncertainty associated with unstable trajectories and outcomes omitted by finite sampling.

\subsection{Outcome-Level Problem Formulation}
\label{sec:outcome_formulation}

A decision trajectory is not itself the object whose uncertainty ultimately
matters. Different trajectories may reach the same semantic outcome, whereas
locally similar trajectories may terminate in different outcomes. We therefore
map each complete trajectory to an outcome bucket using a
task-specific adapter:
\begin{eqnarray}
o_z=g(P_z,x).\nonumber
\end{eqnarray}
The adapter \(g\) uses only the realized trajectory and its final answer or,
when applicable, terminal environment state; it does not access ground-truth
answers, correctness annotations, or success labels. Depending on the task, an outcome bucket may represent
a normalized final answer, a resulting database state, an invalid-action
outcome, or a no-answer outcome. The mapping may be many-to-one, allowing
distinct trajectories to represent the same semantic outcome.

Let
\[
O=g(P,x),
\qquad
P\sim p_\theta(\cdot\mid x),
\]
denote the random final outcome induced by the agent. Its task-conditional
distribution is
\[
p_x(b)
=
\Pr_{P\sim p_\theta(\cdot\mid x)}
\left[g(P,x)=b\right],
\qquad
b\in\mathcal{B}_x,
\]
where \(\mathcal{B}_x\) is the outcome space for task \(x\). The policy-induced
outcome entropy is
\[
H(O\mid x)
=
-\sum\nolimits_{b\in\mathcal{B}_x}
p_x(b)\log p_x(b).
\]
High entropy indicates substantial probability mass across competing outcomes;
low entropy indicates concentration on a particular outcome.

Because \(p_x\) is unknown, a direct Monte Carlo estimator of outcome entropy (\textbf{MC-OE}) uses the sampled
outcome frequencies:
\[
\widehat p_{\mathrm{MC}}(b\mid x)
=
\frac{1}{Z}
\sum\nolimits_{z=1}^{Z}
\mathbf{1}\{o_z=b\}.
\]
Its plug-in entropy is
\[
\widehat H_{\mathrm{MC}}(O\mid x)
=
-\sum_{b\in\mathcal{B}_{\mathrm{obs}}}
\widehat p_{\mathrm{MC}}(b\mid x)
\log \widehat p_{\mathrm{MC}}(b\mid x),
\]
where
\[
\mathcal{B}_{\mathrm{obs}}
=
\{o_z:z=1,\ldots,Z\}
\]
is the empirical outcome support.

This estimator treats every trajectory as equally reliable and assigns zero
mass to outcomes absent from the finite sample. Consequently, two trajectory
sets with identical outcome counts receive the same uncertainty even when
their intermediate decisions exhibit substantially different instability.
When all sampled trajectories reach the same outcome,
\(\widehat H_{\mathrm{MC}}(O\mid x)=0\), regardless of how weakly their decision
processes support that outcome.

\subsection{Reliability-Weighted Outcome Distribution}
\label{sec:pmi_outcome_distribution}

PMI-OE uses accumulated local decision instability to adjust how strongly
each trajectory supports its realized outcome. A stable trajectory should contribute
concentrated evidence to its terminal outcome, whereas an unstable trajectory
should contribute more diffuse evidence.

\paragraph{Trajectory reliability.}
For trajectory \(P_z\), we estimate intrinsic uncertainty at step \(i\)
by averaging the negative log-likelihoods of the sampled decisions:
\[
u_i^{(z)}\equiv\widehat{\mathrm{IU}}_i^{(z)}
=-\frac{1}{N_i^{(z)}}\sum_{n=1}^{N_i^{(z)}}
\log\pi_\theta(\widetilde y_{i,n}^{(z)}\mid h_i^{(z)}),
\]
where each log-likelihood sums over the complete generated output and
\(N_i^{(z)}\) is the number of stored candidate slots (nominally \(N\)).
We retain the implementation's zero fallback for invalid likelihoods.
We accumulate the PMI-inspired instability preceding the terminal step:
\[
\widehat{\mathrm{EU}}_{T_z}^{(z)}
=
\sum\nolimits_{i=1}^{T_z-1}
\widehat{\operatorname{PMI}}_i^{(z)}.
\]
We then define the accumulated trajectory-instability score
\[
s_z
=
\log\left(1+\max(u_{T_z}^{(z)},0)\right)
+
\widehat{\mathrm{EU}}_{T_z}^{(z)}.
\]
The \(\log(1+u)\) transformation preserves the ordering of intrinsic
uncertainty while limiting its scale, preventing large intrinsic values from
dominating the propagated PMI evidence.
We convert instability into a confidence weight:
\[
w_z
=
\exp(- s_z/2),
\qquad
w_z\in(0,1].
\]

Stable trajectories receive \(w_z\approx1\), while unstable
trajectories receive smaller weights.

\paragraph{Reliability-weighted outcome evidence.}
Finite trajectory samples may omit possible outcomes. \textcolor{black}{We therefore augment the
observed support with a distinct aggregate bucket
\(b_{\mathrm{other}}\)}:
\[
\widetilde{\mathcal{B}}_x
=
\mathcal{B}_{\mathrm{obs}}
\cup
\{b_{\mathrm{other}}\}.
\]
Let \(K_x=|\mathcal{B}_{\mathrm{obs}}|\). We define a uniform adaptive reference
distribution

\begingroup\small
\begin{equation}
\pi_x(b)
=
\frac{1}{K_x+1},
\qquad
b\in\widetilde{\mathcal{B}}_x.\nonumber
\end{equation}
\endgroup
The reference adapts to the number of observed outcomes and treats the
aggregate unobserved-outcome bucket as one additional element of the augmented
support.

Each trajectory contributes
\begingroup\small
\begin{eqnarray}
 q_z(b)
=
w_z\,\mathbf{1}\{o_z=b\}
+
(1-w_z)\pi_x(b),
\qquad
b\in\widetilde{\mathcal{B}}_x.\nonumber
\end{eqnarray}
\endgroup
The first term assigns confidence-weighted evidence to the realized outcome.
The second redistributes unsupported confidence across the augmented outcome
support. Hence, reliable trajectories contribute concentrated evidence, while
unstable trajectories express uncertainty over observed and unobserved
outcomes.

The PMI-OE distribution is the average trajectory contribution:

\begingroup\small
\begin{eqnarray}
\widehat p_{\mathrm{OPMI}}(b\mid x)
=
\frac{1}{Z}
\sum\nolimits_{z=1}^{Z}
q_z(b).\nonumber
\end{eqnarray}
\endgroup
Our final uncertainty score is its entropy:
\begingroup\small
\begin{multline*}
\widehat H_{\mathrm{OPMI}}(O\mid x)
=\\
-\sum\nolimits_{b\in\widetilde{\mathcal{B}}_x}
\widehat p_{\mathrm{OPMI}}(b\mid x)
\log
\widehat p_{\mathrm{OPMI}}(b\mid x). 
\end{multline*}
\endgroup

When all trajectories are fully reliable, \(w_z=1\) for every \(z\), and
PMI-OE reduces exactly to empirical outcome entropy:
\begingroup\small
\begin{eqnarray}
\widehat p_{\mathrm{OPMI}}(b\mid x)
=
\widehat p_{\mathrm{MC}}(b\mid x).\nonumber
\end{eqnarray}
\endgroup
PMI-OE is therefore a confidence-aware generalization of empirical outcome
entropy. It distinguishes trajectory sets with identical terminal outcome
counts but different decision stability, while accounting for uncertainty
about outcomes omitted by finite trajectory sampling.
Because trajectories are weighted by their reliability, the resulting entropy
may differ from the policy-induced outcome entropy.

\section{Theoretical Analysis}
\label{sec:theory}

We establish three properties of PMI-OE: a fractional-count Bayesian
interpretation, monotonicity with respect to trajectory confidence, and a
controlled reduction to empirical outcome entropy.
For a task \(x\), let \(\mathcal{B}_x^{+}\) contain the observed outcome
buckets and an additional OTHER bucket, and let
\(M_x=|\mathcal{B}_x^{+}|\). With the uniform reference distribution
\(\pi_x(b)=1/M_x\), PMI-OE estimates
\begingroup\small
\begin{equation}
\label{eq:opmi_theory}
\widehat p_{\mathrm{OPMI}}(b\mid x)
=
\frac{1}{Z}\sum\nolimits_{z=1}^{Z}
\left[
w_z\mathbf{1}\{o_z=b\}
+(1-w_z)\pi_x(b)
\right].
\end{equation}
\endgroup
Thus, \(w_z\) controls how strongly trajectory \(z\) supports its realized
outcome, while \(1-w_z\) determines its contribution to the reference
distribution.

\begin{theorem}[Reliability-weighted Bayesian representation]
\label{thm:fractional_count}
Define the reliability-weighted fractional count and residual uncertainty mass
as
\begingroup\small
\begin{eqnarray}
C_b=\sum\nolimits_{z=1}^{Z}w_z\mathbf{1}\{o_z=b\},
\qquad
A=\sum\nolimits_{z=1}^{Z}(1-w_z),\nonumber
\end{eqnarray}
\endgroup
and let \(\alpha=A/M_x\). Then
\begingroup\small
\begin{eqnarray}
\widehat p_{\mathrm{OPMI}}(b\mid x)
=
\frac{C_b+\alpha}
{\sum_{b'}C_{b'}+M_x\alpha}
=
\frac{C_b+\alpha}{Z}.\nonumber
\end{eqnarray}
\endgroup
Consequently, when \(A>0\), PMI-OE coincides algebraically with the
empirical-Bayes posterior mean of a categorical model with
reliability-weighted fractional observations \(\{C_b\}\) and a symmetric
\(\operatorname{Dirichlet}(\alpha,\ldots,\alpha)\) pseudocount. When \(A=0\),
the result holds in the limit \(\alpha\rightarrow0\).
\end{theorem}

\noindent\textbf{Interpretation.}
A fully confident trajectory contributes one count to its observed outcome.
A trajectory with confidence \(w_z<1\) contributes only \(w_z\) fractional
counts, while its residual mass becomes symmetric pseudocount evidence. Hence,
the effective amount of outcome-specific evidence is
\(\sum_z w_z\), rather than blindly \(Z\).

\begin{theorem}[Confidence--entropy monotonicity]
\label{thm:confidence_entropy}
Let \(\pi\) be uniform over an outcome space of size \(M\), and, for any
distribution \(r\), define
\[
p_c=c\,r+(1-c)\pi,
\qquad c\in[0,1].
\]
For \(0\leq c_1\leq c_2\leq1\),
\[
p_{c_1}\prec p_{c_2}
\quad\text{and}\quad
H(p_{c_1})\geq H(p_{c_2}),
\]
where \(\prec\) denotes majorization. The entropy inequality is strict whenever
\(c_1<c_2\) and \(r\neq\pi\).
\end{theorem}

For PMI-OE, let
\begin{eqnarray}
\overline w=\frac{1}{Z}\sum_z w_z,
\qquad
r(b)=
\frac{\sum_z w_z\mathbf{1}\{o_z=b\}}
{\sum_z w_z}.
\end{eqnarray}
When \(\overline w>0\), Equation~\eqref{eq:opmi_theory} becomes
\[
\widehat p_{\mathrm{OPMI}}
=
\overline w\,r+(1-\overline w)\pi_x.
\]
Theorem~\ref{thm:confidence_entropy} therefore guarantees that, with the
relative outcome evidence \(r\) fixed, decreasing mean trajectory confidence
cannot make PMI-OE more certain. Indeed, if all trajectories unanimously
produce one outcome, the support contains that outcome and OTHER, giving
\begingroup\small
\begin{eqnarray}
H(\widehat p_{\mathrm{OPMI}})
=
h_2\!\left(\frac{1-\overline w}{2}\right).\nonumber
\end{eqnarray}
\endgroup
Unlike empirical outcome entropy, this value remains positive whenever the
unanimous trajectories are not fully reliable.

\begin{proposition}[Reduction to Monte-Carlo Outcome Entropy (MC-OE)]
\label{prop:mc_reduction}
Let
\[
\widehat p_{\mathrm{MC}}(b\mid x)
=
\frac{1}{Z}\sum_z\mathbf{1}\{o_z=b\}
\]
be the empirical outcome distribution. For any reference distribution
\(\pi_x\),
\[
\operatorname{TV}
\left(
\widehat p_{\mathrm{OPMI}},
\widehat p_{\mathrm{MC}}
\right)
\leq 1-\overline w.
\]
In particular, if \(w_z=1\) for every trajectory, then
\[
\widehat p_{\mathrm{OPMI}}
=
\widehat p_{\mathrm{MC}}
\quad\text{and}\quad
H(\widehat p_{\mathrm{OPMI}})
=
H(\widehat p_{\mathrm{MC}}).
\]
Furthermore, for an outcome space of size \(M\), if
\(\epsilon=\operatorname{TV}(\widehat p_{\mathrm{OPMI}},
\widehat p_{\mathrm{MC}})\leq1-1/M\), then
\[
\left|
H(\widehat p_{\mathrm{OPMI}})
-
H(\widehat p_{\mathrm{MC}})
\right|
\leq
\epsilon\log(M-1)+h_2(\epsilon),
\]
where \(h_2\) denotes binary entropy.
\end{proposition}

Together, these results characterize PMI-OE as a reliability-weighted
shrinkage estimator. Holding relative outcome evidence fixed, lower trajectory
confidence cannot reduce estimated outcome entropy. Moreover, PMI-OE remains
close to empirical outcome entropy in the high-confidence regime and reduces
to it exactly when all trajectories are fully reliable. \textbf{Full proofs}
are provided in Appendix~\ref{app:proofs}.

\noindent \textbf{Sampling and execution cost.}
For \(Z\) realized trajectories, MC-OE requires no additional
decision samples and is therefore the least expensive method. UProp and PMI-OE
 sample \(N-1\) alternatives at each visited step to estimate
propagated decision instability, giving them comparable LLM-inference costs.
These alternatives are not executed, so all three methods require the same number of realized task-execution steps
and, when applicable, environment interactions.

\section{Experiments}
\label{sec:experiments}

\subsection{Experimental Setup}

\paragraph{Environments and Benchmarks.}
We evaluate PMI-OE on 300 database-interaction tasks from
\textbf{AgentBench-DB}~\cite{liu2024agentbench}, 687 implicit multi-hop questions
from \textbf{StrategyQA}~\cite{geva2021did}, and 1,000 examples from the
\textbf{HotpotQA} distractor split~\cite{yang2018hotpotqa}.

Benchmark evaluators determine main-trajectory failures, including
invalid actions, missing answers, and incomplete tasks. All methods share failure
labels per task--backbone--seed combination, although score availability may vary.

\begin{figure*}[t]
    \centering
    \includegraphics[width=0.495\textwidth]{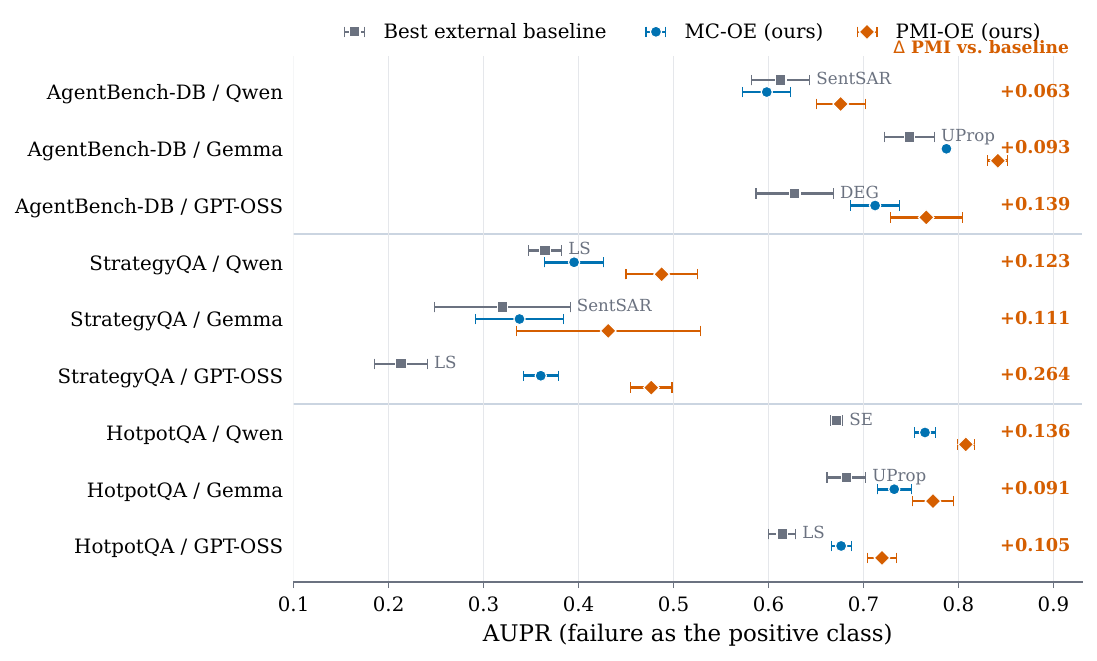}\hfill
    \includegraphics[width=0.495\textwidth]{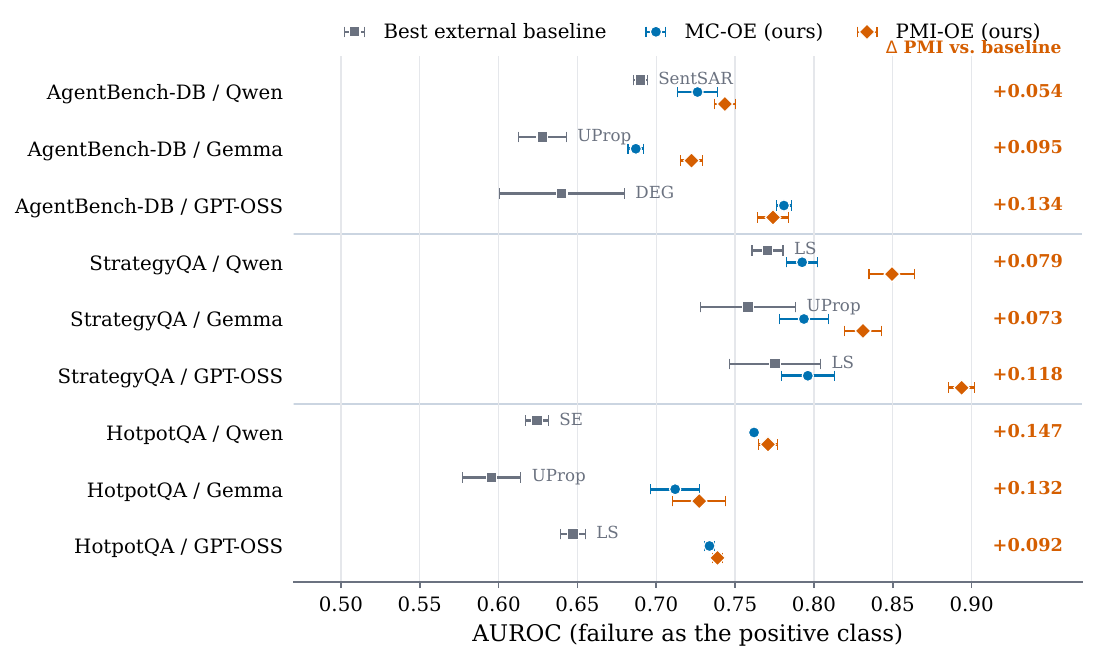}
    \makebox[0.495\textwidth]{\textbf{(a) AUPR}}\hfill
    \makebox[0.495\textwidth]{\textbf{(b) AUROC}}
    \caption{Failure detection across nine dataset--backbone settings
(mean and sample standard deviation; three seeds). Gray, blue, and orange denote
the best external baseline, MC-OE, and PMI-OE, respectively. Rightmost values
indicate PMI-OE's gains over the best external baseline.}

    \label{fig:main_results}
\end{figure*}

\noindent \textbf{LLM Backbones and Sampling.}
Our open-weight backbones are Qwen~3.5~9B, Gemma~3~12B,
and GPT-OSS~20B. By default, UProp, MC-OE, and PMI-OE share \(Z=4\) complete
trajectories; UProp and PMI-OE use \(N=4\) candidates per step.
We use a 2,048-token generation limit and report means and sample
standard deviations over seeds 101, 202, and 303. PMI-OE fixes \(\tau=1\)
and the adaptive uniform reference across datasets and backbones, without test-set tuning.

\noindent \textbf{Baselines.}
We compare PMI-OE with nine baselines introduced earlier:
PPL, LS, PE, SE, DEG, SD, SentSAR, UProp, and MC-OE. Single-trajectory baseline scores are averaged over
trajectory steps.

\noindent
\textbf{Metrics.} With failure as the positive class, we report
area under the precision--recall curve (AUPR) and the receiver-operating
characteristic curve (AUROC). AUPR is primary because failure prevalence varies
across benchmarks.

\subsection{UQ Performance on Benchmarks}
\label{sec:benchmark_results}

Figure~\ref{fig:main_results} and Appendix Table~\ref{tab:main_aupr} report
results across all nine dataset--backbone settings. PMI-OE achieves the best
AUPR in every setting, improving over the best external baseline by
\(0.063\)--\(0.264\) AUPR and \(0.054\)--\(0.147\) AUROC.

Across the nine settings, PMI-OE obtains \(0.664\) AUPR and
\(0.783\) AUROC, versus \(0.596\) and \(0.754\) for MC-OE.
Thus, PMI-OE improves over MC-OE by \(0.068\) AUPR and
\(0.030\) AUROC on average. On StrategyQA/GPT-OSS, PMI-OE reaches
\(0.477\) AUPR versus \(0.213\) for the best external baseline.

\subsection{Sampling Efficiency}
\label{sec:sampling_efficiency}

\begin{figure}[t]
        \centering
        \includegraphics[width=1.0\linewidth]{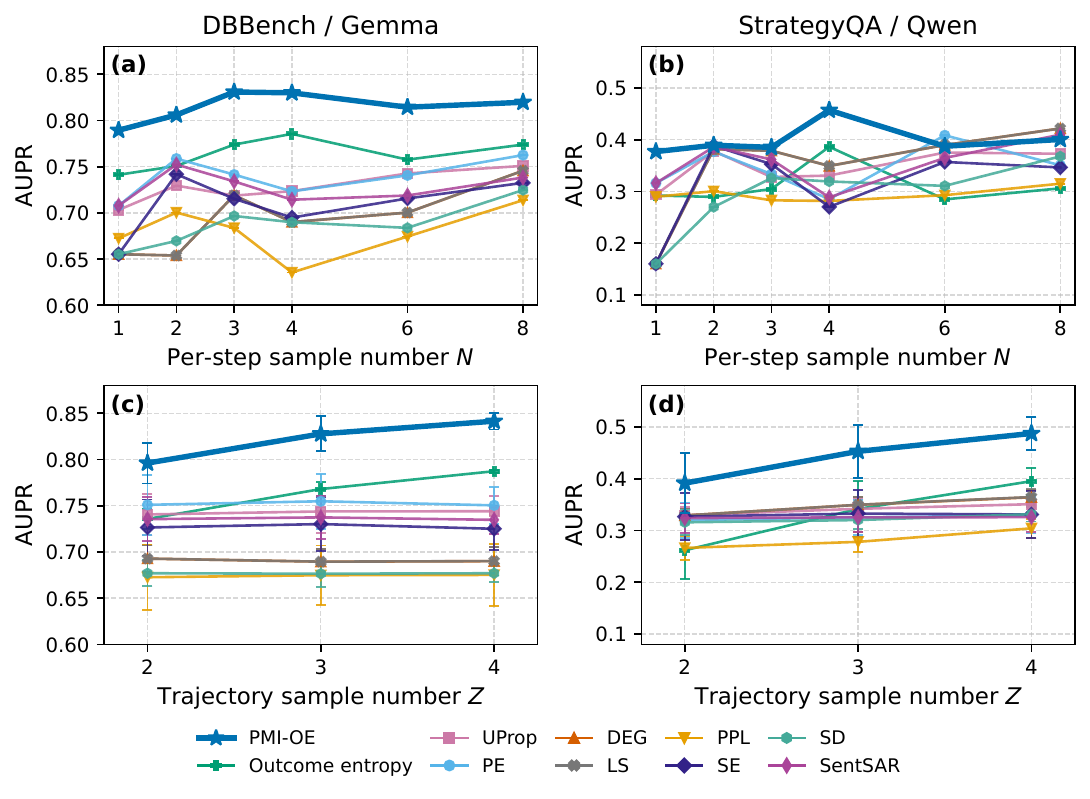}
        \caption{Sampling efficiency of PMI-OE. }

        \label{fig:sampling_efficiency}
    \end{figure}

Figure~\ref{fig:sampling_efficiency} varies the candidate budget
\(N\in\{1,2,3,4,6,8\}\) and trajectory budget \(Z\in\{2,3,4\}\) on
DBBench/Gemma and StrategyQA/Qwen. The \(N\) sweep uses \(Z=4\)
and seed 303; the \(Z\) sweep averages over three seeds
and deterministic trajectory orderings.

PMI-OE remains the strongest method across most evaluated budgets.
Performance is comparatively insensitive to \(N\); increasing
\(Z\) generally yields larger gains through better final-outcome coverage.
\(N=4\) and \(Z=4\) provide a practical default.

\subsection{Ablation Study}
\label{sec:ablation}

\begin{figure}[t]
    \centering
    \includegraphics[width=\columnwidth]{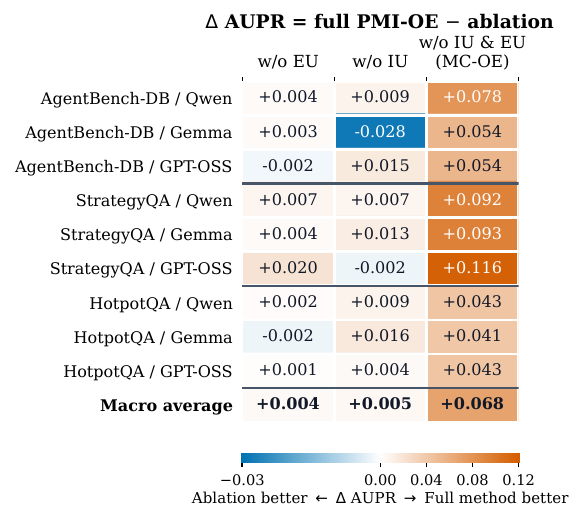}
    \caption{Component ablation of PMI-OE. }

\label{fig:component_ablation}

\end{figure}

\paragraph{IU vs.\ EU vs.\ OE.}
Figure~\ref{fig:component_ablation} reports component ablations.
Removing EU and IU decreases macro-average AUPR by \(0.004\) and \(0.005\),
respectively; the full method outperforms each single-component variant in
seven of nine settings. These modest gains suggest that neither component
alone explains the full improvement. Removing both IU and EU reduces
PMI-OE to MC-OE and lowers AUPR in all nine settings by \(0.068\) on average.

\begin{figure}[!tbp]
        \centering
        \includegraphics[width=0.98\linewidth]{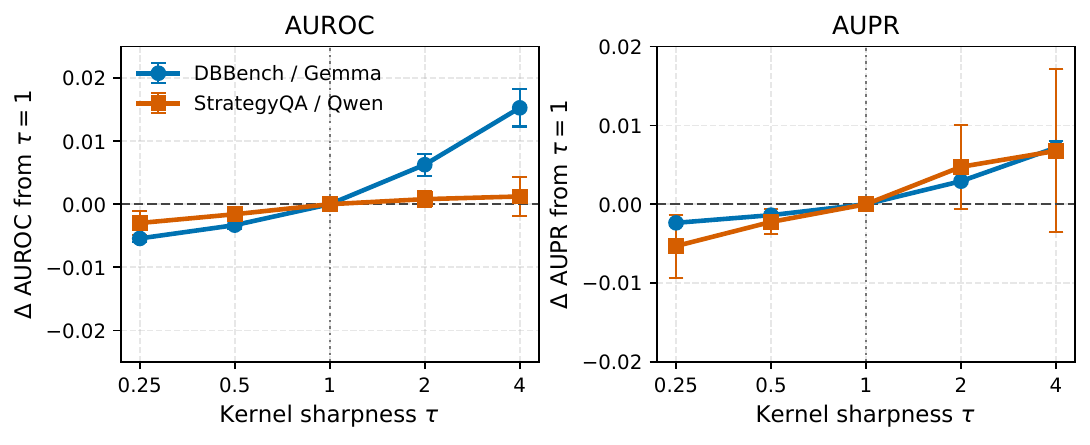}
        \caption{Sensitivity to kernel sharpness \(\tau\). }

        \label{fig:tau_sensitivity}

    \end{figure}

\paragraph{Sensitivity Analysis.}
We vary \(\tau\in\{0.25,0.5,1,2,4\}\), a 16-fold range around
\(\tau=1\). Figure~\ref{fig:tau_sensitivity} reports paired AUROC and AUPR
changes across three seeds: StrategyQA/Qwen is nearly invariant to \(\tau\),
while DBBench/Gemma shows only modest gains for sharper kernels.

\section{Conclusion}
We introduced PMI-OE, a training-free framework for quantifying uncertainty
over the final outcomes of LLM agents. It maps complete trajectories to
prediction-only outcome buckets and uses intrinsic and accumulated local
instability to weight their realized outcomes. The resulting distribution
reduces to empirical outcome entropy for fully reliable trajectories. Across
three benchmarks, backbones, and seeds, PMI-OE consistently improves failure
detection over token-, action-, trajectory-, and outcome-level baselines.
Sampling, ablation, and sensitivity analyses further demonstrate its efficiency
and robustness. Overall, agent uncertainty is most informative when decision
stability is grounded in the distribution of final outcomes.

\section*{Acknowledgments}
\begin{samepage}
This material is based upon work supported by the National Science Foundation under Grant Nos. 2417747, 2220574, and 2107449.\par
\end{samepage}
\FloatBarrier

\clearpage
\appendix
\setcounter{secnumdepth}{2}
\setcounter{equation}{0}
\setcounter{figure}{0}
\setcounter{table}{0}
\renewcommand{\theequation}{A\arabic{equation}}
\renewcommand{\thefigure}{A\arabic{figure}}
\renewcommand{\thetable}{A\arabic{table}}

\section{Overview of the Appendices}

These appendices provide the theoretical details, complete
experimental specifications, and additional analyses supporting the main
paper. Figure~\ref{fig:overview} in the main paper provides an overview of PMI-OE on a DBBench example. Section~\ref{app:proofs} gives full proofs of PMI-OE's
reliability-weighted fractional-evidence interpretation,
confidence--entropy relationship, and reduction to Monte Carlo outcome
entropy. Section~\ref{sec:experimental-setup} describes the benchmarks,
execution and sampling protocols, outcome construction, baselines,
hyperparameters, evaluation metrics, and implementation details.

Table~\ref{tab:main_aupr} summarizes failure-detection AUPR and task success rates.
Section~\ref{sec:full-auroc-aupr} reports complete AUPR and AUROC results,
and Section~\ref{sec:paired-statistical-analysis} presents paired bootstrap
intervals and randomization tests. Sections~\ref{sec:appendix-efficiency}
and~\ref{sec:tau-sensitivity} analyze computational cost and sensitivity to
kernel sharpness. Sections~\ref{sec:appendix-mechanism-ablations}
and~\ref{sec:appendix-selective-prediction} examine the mechanisms underlying
PMI-OE and its use for selective prediction, while
Section~\ref{sec:complete-sampling-efficiency} evaluates the
candidate and trajectory budgets \(N\) and \(Z\).

\paragraph{Main messages.}
The supplementary results show that PMI-OE is a principled
reliability-weighted outcome estimator whose strongest and most consistent
gains occur in failure-detection AUPR. The analyses attribute these gains to
outcome grouping, reliability weighting, and explicit unobserved-outcome mass,
rather than additional environment interaction or substantial postprocessing.
They further show that PMI-OE remains effective under moderate sampling
budgets, is generally robust to kernel sharpness, and improves selective
prediction in most evaluated settings.

\section{Proofs of Theoretical Results}
\label{app:proofs}

\subsection{Proof of Theorem~\ref{thm:fractional_count}}

\begin{restatedTheoremOne}[Reliability-weighted Bayesian representation]
Define the reliability-weighted fractional count and residual uncertainty mass
as
\begin{eqnarray}
C_b=\sum\nolimits_{z=1}^{Z}w_z\mathbf{1}\{o_z=b\},\nonumber\\
A=\sum\nolimits_{z=1}^{Z}(1-w_z),\nonumber 
\end{eqnarray}
and let \(\alpha=A/M_x\). Then
\begin{eqnarray}
\widehat p_{\mathrm{OPMI}}(b\mid x)
=
\frac{C_b+\alpha}
{\sum_{b'}C_{b'}+M_x\alpha}
=
\frac{C_b+\alpha}{Z}.\nonumber 
\end{eqnarray}
Consequently, when \(A>0\), PMI-OE coincides algebraically with the
empirical-Bayes posterior mean of a categorical model with
reliability-weighted fractional observations \(\{C_b\}\) and a symmetric
\(\operatorname{Dirichlet}(\alpha,\ldots,\alpha)\) pseudocount. When \(A=0\),
the result holds in the limit \(\alpha\rightarrow0\).
\end{restatedTheoremOne}

\paragraph{Proof sketch.}
Under the uniform reference distribution, each trajectory assigns \(w_z\)
units of evidence to its realized outcome and distributes its remaining
\(1-w_z\) units equally across all \(M_x\) outcome buckets. Summing these
contributions gives
\[
\widehat p_{\mathrm{OPMI}}(b\mid x)
=
\frac{C_b+A/M_x}{Z}
=
\frac{C_b+\alpha}
{\sum_{b'}C_{b'}+M_x\alpha}.
\]
This has the same form as the posterior mean of a categorical model with
fractional counts \(C_b\) and a symmetric Dirichlet pseudocount \(\alpha\).
The normalization follows because the reliability-weighted evidence and
residual uncertainty sum to
\[
\sum_b C_b+A
=
\sum_z w_z+\sum_z(1-w_z)
=
Z.
\]
Thus, PMI-OE can be viewed algebraically as converting unreliable
trajectory evidence into symmetric prior mass. When every trajectory is fully
reliable, \(A=\alpha=0\), and the estimator reduces to empirical outcome
frequencies. Because \(\alpha\) is inferred from the trajectory confidences,
the interpretation is empirical-Bayesian rather than a fixed-prior Bayesian
model.

\paragraph{Full Proof.}

\begin{proof}
Because the reference distribution is uniform over
\(\mathcal{B}_x^{+}\),
\[
\pi_x(b)=\frac{1}{M_x},
\]
the PMI-OE estimator can be expanded as
\begin{align}
\widehat p_{\mathrm{OPMI}}(b\mid x)
&=
\frac{1}{Z}
\sum_{z=1}^{Z}
\left[
w_z\mathbf{1}\{o_z=b\}
+
\frac{1-w_z}{M_x}
\right] \\
&=
\frac{1}{Z}
\left[\begin{aligned}
&\sum_{z=1}^{Z}w_z\mathbf{1}\{o_z=b\}\\
&+\frac{1}{M_x}\sum_{z=1}^{Z}(1-w_z)
\end{aligned}\right].
\end{align}
Using the definitions
\[
\begin{aligned}
C_b&=\sum_{z=1}^{Z}w_z\mathbf{1}\{o_z=b\},\\
A&=\sum_{z=1}^{Z}(1-w_z),\qquad\alpha=\frac{A}{M_x},
\end{aligned}
\]
we obtain
\[
\widehat p_{\mathrm{OPMI}}(b\mid x)
=
\frac{C_b+\alpha}{Z}.
\]

It remains to verify the normalization in the fractional-count
representation. Summing \(C_b\) over the outcome space gives
\begin{align}
\sum_{b\in\mathcal{B}_x^{+}}C_b
&=
\sum_{b\in\mathcal{B}_x^{+}}
\sum_{z=1}^{Z}
w_z\mathbf{1}\{o_z=b\} \\
&=
\sum_{z=1}^{Z}
w_z
\sum_{b\in\mathcal{B}_x^{+}}
\mathbf{1}\{o_z=b\} \\
&=
\sum_{z=1}^{Z}w_z,
\end{align}
since each trajectory realizes exactly one outcome bucket. Moreover,
\[
M_x\alpha=A=\sum_{z=1}^{Z}(1-w_z).
\]
Consequently,
\begin{align}
\sum_{b\in\mathcal{B}_x^{+}}C_b+M_x\alpha
&=
\sum_{z=1}^{Z}w_z
+
\sum_{z=1}^{Z}(1-w_z) \\
&= Z.
\end{align}
Therefore,
\[
\widehat p_{\mathrm{OPMI}}(b\mid x)
=
\frac{C_b+\alpha}
{\sum_{b'\in\mathcal{B}_x^{+}}C_{b'}+M_x\alpha}
=
\frac{C_b+\alpha}{Z}.
\]

To establish the Bayesian representation, consider a categorical outcome
model with parameter
\[
\boldsymbol{\phi}
=
\{\phi_b\}_{b\in\mathcal{B}_x^{+}}
\]
and a symmetric Dirichlet prior
\[
\boldsymbol{\phi}
\sim
\operatorname{Dirichlet}(\alpha,\ldots,\alpha).
\]
Under reliability-weighted fractional observations with counts
\(\{C_b\}\), the corresponding generalized posterior is
\[
\boldsymbol{\phi}\mid\{C_b\}
\sim
\operatorname{Dirichlet}
\left(
C_{b_1}+\alpha,\ldots,C_{b_{M_x}}+\alpha
\right).
\]
Its posterior mean for outcome \(b\) is
\[
\mathbb{E}[\phi_b\mid\{C_{b'}\}]
=
\frac{C_b+\alpha}
{\sum_{b'}C_{b'}+M_x\alpha},
\]
which is exactly
\(\widehat p_{\mathrm{OPMI}}(b\mid x)\).

When \(A>0\), we have \(\alpha>0\), and the Dirichlet distribution is
proper. Because \(\alpha\) is determined by the inferred residual
uncertainty mass, this is most precisely interpreted as an algebraic
empirical-Bayes representation rather than as a fixed-prior Bayesian model.

When \(A=0\), every \(w_z=1\), since \(w_z\in[0,1]\). Hence
\[
C_b
=
\sum_{z=1}^{Z}\mathbf{1}\{o_z=b\},
\qquad
\alpha=0,
\]
and
\[
\widehat p_{\mathrm{OPMI}}(b\mid x)
=
\frac{C_b}{Z}.
\]
This is the empirical outcome-frequency distribution and is also obtained
as the limiting posterior mean when \(\alpha\to0^{+}\).
\end{proof}

\subsection{Proof of Theorem~\ref{thm:confidence_entropy}}

\begin{restatedTheoremTwo}[Confidence--entropy monotonicity]
Let \(\pi\) be uniform over an outcome space of size \(M\), and, for any
distribution \(r\), define
\[
p_c=c\,r+(1-c)\pi,
\qquad c\in[0,1].
\]
For \(0\leq c_1\leq c_2\leq1\),
\[
p_{c_1}\prec p_{c_2}
\quad\text{and}\quad
H(p_{c_1})\geq H(p_{c_2}),
\]
where \(\prec\) denotes majorization. The entropy inequality is strict whenever
\(c_1<c_2\) and \(r\neq\pi\).
\end{restatedTheoremTwo}

\paragraph{Proof sketch.}
For \(c_1\leq c_2\), the lower-confidence distribution can be expressed as
\[
p_{c_1}
=
\frac{c_1}{c_2}p_{c_2}
+
\left(1-\frac{c_1}{c_2}\right)\pi
\]
when \(c_2>0\). Hence, decreasing confidence moves the distribution toward the
uniform distribution. This transformation is doubly stochastic, so
\(p_{c_1}\) is majorized by \(p_{c_2}\). Shannon entropy is Schur-concave and
therefore cannot decrease under this uniformizing transformation. The
inequality is strict when confidence decreases and the reliability-weighted
outcome distribution is nonuniform. PMI-OE has exactly this mixture form,
\[
\widehat p_{\mathrm{OPMI}}
=
\overline w\,r+(1-\overline w)\pi.
\]
Consequently, for a fixed relative outcome distribution \(r\), weaker average
trajectory confidence necessarily produces greater outcome uncertainty. The
qualification that \(r\) is fixed is essential: changing individual trajectory
weights can also change the relative support assigned to different outcomes.

\paragraph{Full Proof.}
\begin{proof}
Let
\[
p_c=cr+(1-c)\pi,
\]
where \(\pi\) is uniform over an outcome space of cardinality \(M\).

First suppose \(c_2>0\), and define
\[
\lambda=\frac{c_1}{c_2}.
\]
Since \(0\leq c_1\leq c_2\), we have \(\lambda\in[0,1]\). We can then
write
\begin{align}
p_{c_1}
&=
c_1r+(1-c_1)\pi \\
&=
\lambda
\left[
c_2r+(1-c_2)\pi
\right]
+
(1-\lambda)\pi \\
&=
\lambda p_{c_2}+(1-\lambda)\pi.
\end{align}

Let \(\mathbf{J}\in\mathbb{R}^{M\times M}\) be the matrix whose entries
are all \(1/M\). For every probability vector \(p\),
\[
\mathbf{J}p=\pi.
\]
The matrix
\[
\mathbf{D}
=
\lambda\mathbf{I}+(1-\lambda)\mathbf{J}
\]
is doubly stochastic because both \(\mathbf{I}\) and \(\mathbf{J}\) are
doubly stochastic and the set of doubly stochastic matrices is convex.
Furthermore,
\[
p_{c_1}
=
\mathbf{D}p_{c_2}.
\]
By the Hardy--Littlewood--Pólya characterization of majorization~\cite{hardy1952inequalities}, applying
a doubly stochastic matrix can only make a vector more uniform. Therefore,
\[
p_{c_1}\prec p_{c_2}.
\]
If \(c_2=0\), then \(c_1=0\) as well, so
\(p_{c_1}=p_{c_2}=\pi\), and the same relation holds trivially.

Shannon entropy is Schur-concave. It follows immediately that
\[
H(p_{c_1})\geq H(p_{c_2}).
\]

We next establish strictness. Suppose \(c_1<c_2\) and \(r\neq\pi\).
Then \(c_2>0\), and
\[
p_{c_2}-\pi
=
c_2(r-\pi)\neq 0.
\]
Hence,
\[
p_{c_2}\neq\pi.
\]

If \(c_1=0\), then
\[
p_{c_1}=\pi.
\]
Since the uniform distribution uniquely maximizes Shannon entropy and
\(p_{c_2}\neq\pi\), we have
\[
H(p_{c_1})
=
H(\pi)
>
H(p_{c_2}).
\]

Now suppose \(0<c_1<c_2\). Then
\[
\lambda=\frac{c_1}{c_2}\in(0,1).
\]
Since Shannon entropy is strictly concave and \(p_{c_2}\neq\pi\),
\begin{align}
H(p_{c_1})
&=
H\!\left(
\lambda p_{c_2}+(1-\lambda)\pi
\right) \\
&>
\lambda H(p_{c_2})+(1-\lambda)H(\pi).
\end{align}
The uniform distribution uniquely maximizes entropy, so
\[
H(\pi)>H(p_{c_2}).
\]
Consequently,
\begin{align}
H(p_{c_1})
&>
\lambda H(p_{c_2})
+
(1-\lambda)H(\pi) \\
&>
\lambda H(p_{c_2})
+
(1-\lambda)H(p_{c_2}) \\
&=
H(p_{c_2}).
\end{align}

Thus, the entropy inequality is strict whenever
\(c_1<c_2\) and \(r\neq\pi\).

For the PMI-OE specialization, let
\[
W=\sum_{z=1}^{Z}w_z,
\qquad
\overline w=\frac{W}{Z}.
\]
When \(W>0\), define
\[
r(b)
=
\frac{
\sum_{z=1}^{Z}
w_z\mathbf{1}\{o_z=b\}
}{W}.
\]
Starting from the PMI-OE estimator with a uniform reference
distribution,
\begin{align}
\widehat p_{\mathrm{OPMI}}(b\mid x)
&=
\frac{1}{Z}
\sum_{z=1}^{Z}
\left[
w_z\mathbf{1}\{o_z=b\}
+
(1-w_z)\pi(b)
\right] \\
&=
\frac{W}{Z}r(b)
+
\left(
1-\frac{W}{Z}
\right)\pi(b) \\
&=
\overline w\,r(b)
+
(1-\overline w)\pi(b).
\end{align}
Thus, holding \(r\) fixed, the first part of the theorem applies with
\(c=\overline w\). A decrease in mean confidence cannot decrease the
estimated entropy, and the increase is strict whenever \(r\neq\pi\) and
the confidence decreases strictly.

If \(W=0\), then \(\overline w=0\), and the estimator is simply
\[
\widehat p_{\mathrm{OPMI}}=\pi.
\]
Although \(r\) is undefined in this degenerate case, the estimator attains
the maximum possible entropy, consistently with the limiting result as
\(\overline w\to0^{+}\).
\end{proof}

\subsection{Proof of Proposition~\ref{prop:mc_reduction}}

\begin{restatedPropositionOne}[Reduction to Monte-Carlo Outcome Entropy (MC-OE)]
Let
\[
\widehat p_{\mathrm{MC}}(b\mid x)
=
\frac{1}{Z}\sum_z\mathbf{1}\{o_z=b\}
\]
be the empirical outcome distribution. For any reference distribution
\(\pi_x\),
\[
\operatorname{TV}
\left(
\widehat p_{\mathrm{OPMI}},
\widehat p_{\mathrm{MC}}
\right)
\leq 1-\overline w.
\]
In particular, if \(w_z=1\) for every trajectory, then
\[
\widehat p_{\mathrm{OPMI}}
=
\widehat p_{\mathrm{MC}}
\quad\text{and}\quad
H(\widehat p_{\mathrm{OPMI}})
=
H(\widehat p_{\mathrm{MC}}).
\]
Furthermore, for an outcome space of size \(M\), if
\(\epsilon=\operatorname{TV}(\widehat p_{\mathrm{OPMI}},
\widehat p_{\mathrm{MC}})\leq1-1/M\), then
\[
\left|
H(\widehat p_{\mathrm{OPMI}})
-
H(\widehat p_{\mathrm{MC}})
\right|
\leq
\epsilon\log(M-1)+h_2(\epsilon),
\]
where \(h_2\) denotes binary entropy.
\end{restatedPropositionOne}

\paragraph{Proof sketch.}
The contribution of trajectory \(z\) changes from the empirical point mass
\(\delta_{o_z}\) to
\[
w_z\delta_{o_z}+(1-w_z)\pi_x.
\]
Their difference is
\[
(1-w_z)(\pi_x-\delta_{o_z}),
\]
whose total-variation norm is at most \(1-w_z\). Averaging across trajectories
and applying the triangle inequality gives
\[
\operatorname{TV}
\left(
\widehat p_{\mathrm{OPMI}},
\widehat p_{\mathrm{MC}}
\right)
\leq
\frac{1}{Z}\sum_z(1-w_z)
=
1-\overline w.
\]
Thus, PMI-OE can differ from empirical outcome entropy only in proportion
to the average inferred unreliability. If all \(w_z=1\), the distributions are
identical. Finally, applying the standard finite-alphabet continuity bound for
Shannon entropy converts this total-variation guarantee into
\[
\left|
H(\widehat p_{\mathrm{OPMI}})
-
H(\widehat p_{\mathrm{MC}})
\right|
\leq
\epsilon\log(M-1)+h_2(\epsilon).
\]
Therefore, PMI-OE approaches empirical outcome entropy continuously as
trajectory confidence approaches one.

\paragraph{Full Proof.}
\begin{proof}
For each trajectory \(z\), let
\[
\delta_{o_z}(b)=\mathbf{1}\{o_z=b\}
\]
denote the point mass at its realized outcome. The two estimators can be
written as
\[
\widehat p_{\mathrm{MC}}
=
\frac{1}{Z}
\sum_{z=1}^{Z}\delta_{o_z}
\]
and
\[
\widehat p_{\mathrm{OPMI}}
=
\frac{1}{Z}
\sum_{z=1}^{Z}
\left[
w_z\delta_{o_z}+(1-w_z)\pi_x
\right].
\]
Their difference is therefore
\begin{align}
\widehat p_{\mathrm{OPMI}}
-
\widehat p_{\mathrm{MC}}
&=
\frac{1}{Z}
\sum_{z=1}^{Z}
\left[
w_z\delta_{o_z}
+
(1-w_z)\pi_x
-
\delta_{o_z}
\right] \\
&=
\frac{1}{Z}
\sum_{z=1}^{Z}
(1-w_z)
\left(
\pi_x-\delta_{o_z}
\right).
\end{align}

Using the definition
\[
\operatorname{TV}(p,q)
=
\frac{1}{2}\lVert p-q\rVert_1
\]
and the triangle inequality,
\begin{align}
\operatorname{TV}
\left(
\widehat p_{\mathrm{OPMI}},
\widehat p_{\mathrm{MC}}
\right)
&=
\frac{1}{2}
\left\|
\frac{1}{Z}
\sum_{z=1}^{Z}
(1-w_z)
\left(
\pi_x-\delta_{o_z}
\right)
\right\|_1 \\
&\leq
\frac{1}{Z}
\sum_{z=1}^{Z}
(1-w_z)
\operatorname{TV}
\left(
\pi_x,\delta_{o_z}
\right).
\end{align}
The total-variation distance between any two probability distributions is
at most one. Hence,
\begin{align}
\operatorname{TV}
\left(
\widehat p_{\mathrm{OPMI}},
\widehat p_{\mathrm{MC}}
\right)
&\leq
\frac{1}{Z}
\sum_{z=1}^{Z}(1-w_z) \\
&=
1-\frac{1}{Z}\sum_{z=1}^{Z}w_z \\
&=
1-\overline w.
\end{align}

If \(w_z=1\) for every trajectory, then \(\overline w=1\), and the bound
gives
\[
\operatorname{TV}
\left(
\widehat p_{\mathrm{OPMI}},
\widehat p_{\mathrm{MC}}
\right)=0.
\]
Thus,
\[
\widehat p_{\mathrm{OPMI}}
=
\widehat p_{\mathrm{MC}},
\]
which also implies
\[
H\!\left(\widehat p_{\mathrm{OPMI}}\right)
=
H\!\left(\widehat p_{\mathrm{MC}}\right).
\]

For the entropy bound, let
\[
\epsilon
=
\operatorname{TV}
\left(
\widehat p_{\mathrm{OPMI}},
\widehat p_{\mathrm{MC}}
\right).
\]
Both distributions are defined on a common finite space of cardinality
\(M\). The sharp continuity bound~\cite{audenaert2007sharp} for Shannon entropy gives, whenever
\[
0\leq\epsilon\leq1-\frac{1}{M},
\]
that
\[
\left|
H(p)-H(q)
\right|
\leq
\epsilon\log(M-1)+h_2(\epsilon),
\]
where
\[
h_2(\epsilon)
=
-\epsilon\log\epsilon
-
(1-\epsilon)\log(1-\epsilon).
\]
Applying this inequality with
\(p=\widehat p_{\mathrm{OPMI}}\) and
\(q=\widehat p_{\mathrm{MC}}\) yields
\[
\left|
H\!\left(\widehat p_{\mathrm{OPMI}}\right)
-
H\!\left(\widehat p_{\mathrm{MC}}\right)
\right|
\leq
\epsilon\log(M-1)+h_2(\epsilon).
\]
Together with
\[
\epsilon\leq1-\overline w,
\]
this establishes that the PMI-OE distribution and its entropy
approach their empirical-outcome counterparts continuously as the mean
trajectory confidence approaches one.
\end{proof}

\paragraph{Numerical verification of theoretical properties.}
As an implementation-level validation, we evaluated the identities and bounds
established in our theoretical analysis on all \(17{,}883\) task--seed records,
covering three datasets, three backbones, and three seeds.  With an absolute
tolerance of \(10^{-10}\), we observed no violations of the Bayesian
representation, confidence-mixture identity, entropy monotonicity,
majorization relation, reduction to MC-OE, total-variation bound, or
entropy-continuity bound.  The largest numerical discrepancy was
\(2.22\times10^{-16}\), consistent with floating-point precision.  These
checks validate the correspondence between the implementation and the
theoretical formulation; they are not a substitute for the analytical proofs.

\section{Experimental Setup}
\label{sec:experimental-setup}

\paragraph{Benchmarks.}
We evaluate PMI-OE on three public benchmarks that represent distinct forms of
multi-step decision making. \textbf{AgentBench-DB (DBBench)}
~\cite{liu2024agentbench} contains 300 tasks that require an agent to inspect
database schemas, execute SQL queries, and return an answer or modify the
database state. We use the standard task set from 
AgentBench and run the official controller and DBBench worker.
\textbf{StrategyQA}~\cite{geva2021did} contains 687 binary questions that
require implicit multi-hop reasoning. We use all examples in the public test
split. \textbf{HotpotQA}~\cite{yang2018hotpotqa} requires open-ended reasoning
over multiple supporting documents. We sample a fixed set of 1,000 examples
from the distractor validation split using seed 101 and retain at most 10
context paragraphs for each example. The same ordered subset is used for every
backbone and experimental seed. Exact dataset revisions, file checksums, and
the ordered HotpotQA identifiers are provided in the reproducibility package.

\paragraph{Task execution.}
We use fixed zero-shot prompts for all models. For StrategyQA, the agent
produces short reasoning steps and terminates with
\texttt{Finish[Yes/No]}. Search and lookup actions return evidence supplied by
the dataset. For HotpotQA, the agent receives the question and distractor
context, produces evidence-grounded reasoning steps, and terminates with a
short answer. For DBBench, the agent interacts with the AgentBench
function-calling controller under task \texttt{dbbench-std}. We allow at most
64 steps for DBBench and 6 steps for StrategyQA and HotpotQA. A synthetic
action used only to record termination at the step limit is excluded from all
uncertainty calculations. The executors in the reproducibility package specify the complete prompt
templates, action parsers, termination rules, and model-specific output
handling.

\paragraph{Backbones and inference.}
We use three open-weight instruction-tuned models:
\texttt{Qwen3.5-9B}, \texttt{gemma-3-12b-it}, and
\texttt{gpt-oss-20b}. We serve each model through an OpenAI-compatible
vLLM endpoint using bfloat16 precision, tensor parallelism one, and an
8,192-token context window. 
The maximum number of newly generated tokens is
2,048. Exact model snapshots
and the complete software environment are recorded in the reproducibility
package.

\paragraph{Sampling protocol.}
All generations use temperature \(1.0\) and top-\(p=1.0\).  Unless stated otherwise, we sample \(Z=4\) complete trajectories for each task
and \(N=4\) candidate decisions at every visited step. The candidates are
drawn from the same conditional policy. One candidate is retained as the realized decision and, when applicable,
executed in the environment, while the remaining candidates are used only to
estimate local decision instability. Increasing \(N\) therefore adds model inference but no
counterfactual environment interactions. Increasing \(Z\), in contrast,
executes additional complete trajectories. Cache keys include the dataset,
sample identifier, model signature, prompt history, seed, and sampling
configuration. This prevents generations obtained under different conditions
from being combined.

We run every dataset--backbone combination using seeds 101, 202, and 303. The
experimental seed is passed to the model client and used to derive
request-level sampling seeds. Methods within a run use shared task
identifiers; evaluation subsets depend on record and score availability.
Reported values are the arithmetic mean and sample
standard deviation across the three seeds. No setting is selected using the
reported test results.

\paragraph{Generation length.}
The maximum number of newly generated tokens was 
\(2{,}048\) tokens.  These limits apply to output generation rather than the model
context window.  Generation could terminate earlier upon producing an
end-of-sequence token or satisfying the environment-specific stopping
criterion.  The values are taken from the persisted runner provenance used
for the reported experiments.

\paragraph{Labels and failure policy.}
We apply the benchmark evaluator to the realized main trajectory and treat
failure as the positive class. StrategyQA uses normalized exact agreement with
the reference yes/no answer, HotpotQA uses lowercase whitespace-normalized
exact agreement, and DBBench uses the official AgentBench task result.
For the main DBBench PMI-OE--MC-OE comparison, we retain records
marked completed in both the trajectory and main-label files, with four
available trajectories. For each method and seed, evaluation uses the
eligible tasks with available uncertainty scores; missing scores are not
imputed. The mechanism ablations retain usable incomplete records as
described in Appendix~\ref{sec:appendix-mechanism-ablations}.

All methods within a dataset--backbone--seed combination use the same
main-trajectory labels. Score availability may nevertheless differ
across methods.

\paragraph{Outcome construction.}
Outcome buckets are constructed without reference answers, correctness labels,
or evaluator feedback. StrategyQA predictions are mapped to
\texttt{answer:yes} or \texttt{answer:no}. HotpotQA predictions are lowercased,
stripped, and whitespace-normalized. Missing predictions are assigned a
status-specific \texttt{no-answer:*} bucket. For DBBench, the adapter
canonicalizes the predicted answer and observable terminal database state.
Reference answers and success labels are accessed only after all uncertainty
scores have been computed.

\paragraph{PMI-OE configuration.}
For trajectory \(z\), let \(a_{zt}\) denote the realized decision at step \(t\)
and let \(a_{zt}^{(n)}\), \(n=1,\ldots,N\), denote its sampled candidates. We
measure decision distance as
\begin{equation}
  d(a,b)=1-
  \frac{\operatorname{FuzzRatio}
  (\operatorname{lower}(a),\operatorname{lower}(b))}{100},
\end{equation}
and use the kernel
\begin{equation}
  K_{\tau}(d)=\exp\!\left(-\frac{\tau d^2}{2}\right),
  \qquad \tau=1.
\end{equation}
The local instability at step \(t\) is
\begin{equation}
  e_{zt}
  =
  -\log\!\left[
    \frac{1}{N}\sum_{n=1}^{N}
    K_{\tau}\!\left(d(a_{zt},a_{zt}^{(n)})\right)
  \right],
\end{equation}
where the argument of the logarithm is lower-clipped at \(10^{-12}\). Let
\(h_{zt}\) denote the intrinsic uncertainty estimate defined in the main text,
computed by averaging the negative log-likelihoods of the sampled decisions.
Each log-likelihood sums over the complete generated output, and the average
uses the number of stored candidate slots, with a zero fallback for invalid likelihoods.
We apply the fixed intrinsic transformation
\(\widetilde h_{zt}=\log(1+\max(h_{zt},0))\). If \(T_z\) is the final non-synthetic step
of trajectory \(z\), its reliability score and confidence are
\begin{equation}
  s_z=\widetilde h_{zT_z}+\sum_{t<T_z}e_{zt},
  \qquad
  c_z=\exp(-s_z/2).
\end{equation}
The confidence scale \(1/2\) is fixed throughout and is not treated as a
tunable parameter.

Let \(o_z\) be the prediction-only outcome of trajectory \(z\), and let
\(\mathcal{O}\) contain the \(M\) distinct observed outcomes. We add one
\texttt{OTHER} outcome and use a uniform reference distribution \(\pi\) over
\(\mathcal{O}\cup\{\texttt{OTHER}\}\). The resulting outcome distribution is
\begin{equation}
  q(o)
  =
  \frac{1}{Z}\sum_{z=1}^{Z}
  \left[
    c_z\,\mathbb{I}(o=o_z)+(1-c_z)\pi(o)
  \right].
\end{equation}
PMI-OE is the natural-log Shannon entropy of this distribution:
\begin{equation}
  U_{\mathrm{PMI\text{-}OE}}=-\sum_o q(o)\log q(o).
\end{equation}
These settings are fixed across datasets and backbones. Our sensitivity study
varies only the kernel sharpness over
\(\tau\in\{0.25,0.5,1,2,4\}\), with the prespecified default \(\tau=1\).

\paragraph{Baselines.}
We compare PMI-OE with token-, semantic-, trajectory-, and outcome-level uncertainty estimators. \textbf{PPL} and \textbf{PE} are sequence-likelihood and predictive-entropy baselines, respectively~\cite{malinin2020uncertainty}. \textbf{LS} measures lexical disagreement among sampled decisions~\cite{fomicheva2020unsupervised}. \textbf{SE} computes entropy after grouping semantically equivalent decisions~\cite{kuhn2023semantic,farquhar2024detecting}. \textbf{DEG} measures graph-degree uncertainty based on pairwise semantic dissimilarity~\cite{lin2024generating}, whereas \textbf{SD} measures the local semantic density around the realized decision~\cite{qiu2024semantic}. \textbf{SentSAR} combines sequence likelihood with sentence-level semantic relevance~\cite{duan2024shifting}. \textbf{UProp} propagates PMI-inspired decision instability into a scalar trajectory-level uncertainty score without explicitly constructing a distribution over final outcomes~\cite{duan2025uprop}. \textbf{MC-OE} is the entropy of the unweighted empirical frequencies of the prediction-only outcomes. It follows the outcome-grouping principle used in self-consistency and semantic-entropy methods~\cite{wang2023selfconsistency,kuhn2023semantic}, thereby isolating the effect of outcome representation from PMI-based reliability weighting.

For a fair comparison, all methods are evaluated using the same trajectory samples. Each step-level baseline first computes its native uncertainty score at every visited non-synthetic step. The resulting scores are aggregated within each trajectory using the arithmetic mean, and the trajectory-level scores are then averaged to obtain task-level uncertainty. UProp, MC-OE, and PMI-OE use the same \(Z=4\) trajectories, while UProp and PMI-OE additionally use the same \(N=4\) candidates at each visited step.

All text-similarity-based methods use the lowercased fuzzy-ratio distance defined above. SE forms connected components using a similarity threshold of $0.85$, and SentSAR uses a temperature of $10^{-3}$. Methods requiring token log probabilities use the sequence-level sums returned by the inference endpoint. If a token log probability is missing or invalid, we apply the frozen fallback value of zero and record the event in the output metadata.

We adapted the published implementations of PPL, LS, PE, SE, DEG, SD, and SentSAR. We implemented UProp according to the definitions in its paper, with UProp and PMI-OE sharing the same underlying PMI implementation. The implementation tests include numerical checks for each estimator and verify the correctness of the corresponding aggregation procedures.

\paragraph{Hyperparameters.}
We fix all hyperparameters across datasets and backbones. Methods that require sampled decisions use \(N=4\) candidates per step, while outcome-level methods use \(Z=4\) complete trajectories; step-level scores are aggregated using the arithmetic mean. PPL and PE use the model probabilities without additional method-specific parameters. LS and DEG use the lowercased fuzzy-ratio distance, and SD uses the corresponding density kernel \(1-d^2\). SE forms connected components using a similarity threshold of \(0.85\), while SentSAR uses temperature \(10^{-3}\). UProp uses kernel sharpness \(\tau=1\), ratio floor \(10^{-6}\), ratio cap \(10\), and no intrinsic-uncertainty cap. MC-OE has no method-specific hyperparameters. PMI-OE uses \(\tau=1\), the fixed intrinsic transformation \(\log(1+\max(h,0))\), confidence \(c=\exp(-s/2)\), and an adaptive uniform reference distribution over the observed outcomes and one aggregate \texttt{OTHER} outcome. We use the same fixed configuration in every reported
dataset--backbone setting; no dataset- or backbone-specific tuning is performed.  

\paragraph{Evaluation metrics.}
We report area under the precision--recall curve (AUPR) and area under the
receiver-operating-characteristic curve (AUROC). We treat failure as the positive class and use AUPR as our primary metric because it is particularly informative when failures are rare, as observed on StrategyQA. We also report AUROC as a complementary threshold-independent measure of ranking performance.
Each metric is first
computed on the tasks with available scores for each method and seed
and then summarized across the three seeds. We perform no threshold tuning or score
calibration.

\paragraph{Statistical analysis.}
We compare PMI-OE with each baseline using paired task-level analyses. The
reported effect is the mean across seeds of the paired metric difference. We
construct 95\% percentile intervals from 10,000 task-cluster bootstrap
samples. A sampled task carries all available seed observations,
labels, both methods' scores, and their missingness indicators, thereby preserving the paired design and cross-seed
dependence.

We also perform two-sided randomization tests. Scores are first mapped to
within-seed midrank percentiles, which leaves AUROC and AUPR unchanged while
removing arbitrary differences in score scale. The complete three-seed score
vectors are then swapped between methods independently by task with
probability \(1/2\). We use 10,000 permutations, the \(+1\) correction for
Monte Carlo \(p\)-values, and Holm's step-down correction across the nine
dataset--backbone combinations for each baseline and metric. All resampling
procedures use the master seed 2701.

\paragraph{Implementation.}
Generation is performed on eight NVIDIA A100 80GB PCIe GPUs on a host with an
Intel Xeon Platinum 8558P processor, 192 logical CPUs, and approximately 1 TiB
of memory. Metric computation, cached ablations, statistical tests, and
plotting are performed on CPU. The recorded environment uses Python 3.13.13,
PyTorch 2.11.0, Transformers 5.5.0, NumPy 2.4.4, SciPy 1.17.1,
scikit-learn 1.8.0, TheFuzz 0.22.1, and Matplotlib 3.10.9. The reproducibility
package provides exact revisions and checksums, the environment manifest,
dataset loaders, prompts, executors, outcome adapters, uncertainty estimators,
and analysis scripts used to produce the reported tables and figures.

\section{Full AUROC and AUPR Tables}
\label{sec:full-auroc-aupr}

\begin{table*}[t]
\centering
\small
\setlength{\tabcolsep}{0.6mm}
\renewcommand{\arraystretch}{1.03}

\begin{tabular}{@{}ll*{11}{c}@{}}
\toprule
Dataset & LLM Backbone &
\shortstack{Success\\Rate} &
PPL & LS & PE & SE & DEG & SD & SentSAR & UProp &
\shortstack{MC-OE\\(ours)} &
\shortstack{PMI-OE\\(ours)} \\
\midrule

\multirow{4}{*}{DBBench}
& Qwen 3.5 9B
& 0.625 & 0.516 & 0.568 & 0.491 & 0.535 & 0.534 & 0.489 & 0.613 & 0.522 & 0.598 & \textbf{0.676} \\
& Gemma 3 12B
& 0.341 & 0.675 & 0.690 & 0.729 & 0.725 & 0.690 & 0.677 & 0.735 & 0.749 & 0.787 & \textbf{0.841} \\
& GPT-OSS 20B
& 0.568 & 0.433 & 0.628 & 0.528 & 0.586 & 0.628 & 0.526 & 0.557 & 0.541 & 0.712 & \textbf{0.766} \\
& \textbf{Macro Avg.}
& 0.511 & 0.541 & 0.628 & 0.583 & 0.615 & 0.617 & 0.564 & 0.635 & 0.604 & 0.699 & \textbf{0.761} \\

\midrule
\multirow{4}{*}{StrategyQA}
& Qwen 3.5 9B
& 0.843 & 0.304 & 0.365 & 0.312 & 0.331 & 0.353 & 0.332 & 0.327 & 0.329 & 0.395 & \textbf{0.487} \\
& Gemma 3 12B
& 0.916 & 0.128 & 0.126 & 0.211 & 0.295 & 0.116 & 0.137 & 0.320 & 0.310 & 0.338 & \textbf{0.431} \\
& GPT-OSS 20B
& 0.914 & 0.184 & 0.213 & 0.206 & 0.195 & 0.212 & 0.175 & 0.149 & 0.184 & 0.360 & \textbf{0.477} \\
& \textbf{Macro Avg.}
& 0.891 & 0.206 & 0.235 & 0.243 & 0.273 & 0.227 & 0.215 & 0.265 & 0.275 & 0.364 & \textbf{0.465} \\

\midrule
\multirow{4}{*}{HotpotQA}
& Qwen 3.5 9B
& 0.429 & 0.625 & 0.622 & 0.641 & 0.672 & 0.622 & 0.589 & 0.648 & 0.646 & 0.765 & \textbf{0.808} \\
& Gemma 3 12B
& 0.430 & 0.592 & 0.569 & 0.676 & 0.669 & 0.574 & 0.553 & 0.670 & 0.682 & 0.732 & \textbf{0.773} \\
& GPT-OSS 20B
& 0.535 & 0.515 & 0.614 & 0.551 & 0.580 & 0.614 & 0.564 & 0.538 & 0.555 & 0.676 & \textbf{0.719} \\
& \textbf{Macro Avg.}
& 0.465 & 0.577 & 0.602 & 0.623 & 0.640 & 0.603 & 0.569 & 0.618 & 0.628 & 0.725 & \textbf{0.767} \\

\bottomrule
\end{tabular}
\caption{Mean failure-detection AUPR and task success rate over three random
seeds. Figure~\ref{fig:main_results} reports \textbf{sample-standard-deviation error bars};
complete statistics are provided in Tables~\ref{tab:full-aupr}
and~\ref{tab:full-auroc}. Best AUPR results are
bold.}

\label{tab:main_aupr}
\end{table*}

\begin{table*}[t]
\centering
\small
\setlength{\tabcolsep}{1mm}
\begin{tabular}{llcccccc}
\multicolumn{8}{c}{\textbf{(a) Success rate and baseline methods (Part I)}} \\
\toprule
Dataset & Backbone & Success & PPL & LS & PE & SE & DEG \\
\midrule
\multirow{4}{*}{DBBench}
& Qwen
& \(.625{\pm}.011\) & \(.516{\pm}.026\) & \(.568{\pm}.024\)
& \(.491{\pm}.088\) & \(.535{\pm}.036\) & \(.534{\pm}.056\)
\\
& Gemma
& \(.341{\pm}.009\) & \(.675{\pm}.039\) & \(.690{\pm}.018\)
& \(.729{\pm}.023\) & \(.725{\pm}.027\) & \(.690{\pm}.018\)
\\
& GPT-OSS
& \(.568{\pm}.016\) & \(.433{\pm}.012\) & \(.628{\pm}.041\)
& \(.528{\pm}.035\) & \(.586{\pm}.028\) & \(.628{\pm}.041\)
\\
& \textbf{Macro Avg.}
& \(.511{\pm}.007\) & \(.541{\pm}.017\) & \(.628{\pm}.010\)
& \(.583{\pm}.049\) & \(.615{\pm}.030\) & \(.617{\pm}.011\)
\\
\midrule
\multirow{4}{*}{StrategyQA}
& Qwen
& \(.843{\pm}.006\) & \(.304{\pm}.021\) & \(.365{\pm}.018\)
& \(.312{\pm}.044\) & \(.331{\pm}.054\) & \(.353{\pm}.028\)
\\
& Gemma
& \(.916{\pm}.008\) & \(.128{\pm}.037\) & \(.126{\pm}.039\)
& \(.211{\pm}.072\) & \(.295{\pm}.047\) & \(.116{\pm}.047\)
\\
& GPT-OSS
& \(.914{\pm}.003\) & \(.184{\pm}.009\) & \(.213{\pm}.028\)
& \(.206{\pm}.025\) & \(.195{\pm}.024\) & \(.212{\pm}.026\)
\\
& \textbf{Macro Avg.}
& \(.891{\pm}.004\) & \(.206{\pm}.005\) & \(.235{\pm}.009\)
& \(.243{\pm}.016\) & \(.273{\pm}.011\) & \(.227{\pm}.012\)
\\
\midrule
\multirow{4}{*}{HotpotQA}
& Qwen
& \(.429{\pm}.024\) & \(.625{\pm}.017\) & \(.622{\pm}.008\)
& \(.641{\pm}.019\) & \(.672{\pm}.006\) & \(.622{\pm}.008\)
\\
& Gemma
& \(.430{\pm}.009\) & \(.592{\pm}.013\) & \(.569{\pm}.019\)
& \(.676{\pm}.019\) & \(.669{\pm}.015\) & \(.574{\pm}.014\)
\\
& GPT-OSS
& \(.535{\pm}.012\) & \(.515{\pm}.030\) & \(.614{\pm}.014\)
& \(.551{\pm}.027\) & \(.580{\pm}.029\) & \(.614{\pm}.014\)
\\
& \textbf{Macro Avg.}
& \(.465{\pm}.014\) & \(.577{\pm}.018\) & \(.602{\pm}.011\)
& \(.623{\pm}.017\) & \(.640{\pm}.015\) & \(.603{\pm}.010\)
\\
\bottomrule
\end{tabular}
\par
\begin{tabular}{llccccc}
\multicolumn{7}{c}{\textbf{(b) Baseline and outcome-level methods (Part II)}} \\
\toprule
Dataset & Backbone & SD & SentSAR & UProp & MC-OE & PMI-OE \\
\midrule
\multirow{4}{*}{DBBench}
& Qwen & \(.489{\pm}.024\) & \(.613{\pm}.031\) & \(.522{\pm}.073\)
& \(.598{\pm}.025\) & \(\mathbf{.676{\pm}.026}\) \\
& Gemma & \(.677{\pm}.012\) & \(.735{\pm}.018\) & \(.749{\pm}.026\)
& \(.787{\pm}.002\) & \(\mathbf{.841{\pm}.011}\) \\
& GPT-OSS & \(.526{\pm}.015\) & \(.557{\pm}.063\) & \(.541{\pm}.049\)
& \(.712{\pm}.026\) & \(\mathbf{.766{\pm}.038}\) \\
& \textbf{Macro Avg.} & \(.564{\pm}.007\) & \(.635{\pm}.017\)
& \(.604{\pm}.049\) & \(.699{\pm}.012\)
& \(\mathbf{.761{\pm}.021}\) \\
\midrule
\multirow{4}{*}{StrategyQA}
& Qwen & \(.332{\pm}.016\) & \(.327{\pm}.031\) & \(.329{\pm}.041\)
& \(.395{\pm}.031\) & \(\mathbf{.487{\pm}.038}\) \\
& Gemma & \(.137{\pm}.046\) & \(.320{\pm}.071\) & \(.310{\pm}.055\)
& \(.338{\pm}.046\) & \(\mathbf{.431{\pm}.097}\) \\
& GPT-OSS & \(.175{\pm}.043\) & \(.149{\pm}.016\) & \(.184{\pm}.023\)
& \(.360{\pm}.018\) & \(\mathbf{.477{\pm}.022}\) \\
& \textbf{Macro Avg.} & \(.215{\pm}.012\) & \(.265{\pm}.018\)
& \(.275{\pm}.011\) & \(.364{\pm}.022\)
& \(\mathbf{.465{\pm}.034}\) \\
\midrule
\multirow{4}{*}{HotpotQA}
& Qwen & \(.589{\pm}.016\) & \(.648{\pm}.014\) & \(.646{\pm}.013\)
& \(.765{\pm}.011\) & \(\mathbf{.808{\pm}.009}\) \\
& Gemma & \(.553{\pm}.011\) & \(.670{\pm}.008\) & \(.682{\pm}.020\)
& \(.732{\pm}.018\) & \(\mathbf{.773{\pm}.021}\) \\
& GPT-OSS & \(.564{\pm}.020\) & \(.538{\pm}.026\) & \(.555{\pm}.035\)
& \(.676{\pm}.011\) & \(\mathbf{.719{\pm}.015}\) \\
& \textbf{Macro Avg.} & \(.569{\pm}.011\) & \(.618{\pm}.012\)
& \(.628{\pm}.020\) & \(.725{\pm}.013\)
& \(\mathbf{.767{\pm}.014}\) \\
\bottomrule
\end{tabular}
\caption{Full AUPR results for failure detection. Values are the mean
\(\pm\) sample standard deviation over seeds 101, 202, and 303. Higher is
better. The best AUPR in each row, considering both panels, is shown in
bold.}
\label{tab:full-aupr}
\end{table*}

\begin{table*}[t]
\centering
\small
\setlength{\tabcolsep}{1mm}
\begin{tabular}{llcccccc}
\multicolumn{8}{c}{\textbf{(a) Success rate and baseline methods (Part I)}} \\
\toprule
Dataset & Backbone & Success & PPL & LS & PE & SE & DEG \\
\midrule
\multirow{4}{*}{DBBench}
& Qwen
& \(.625{\pm}.011\) & \(.644{\pm}.015\) & \(.645{\pm}.018\)
& \(.644{\pm}.062\) & \(.657{\pm}.041\) & \(.633{\pm}.028\)
\\
& Gemma
& \(.341{\pm}.009\) & \(.517{\pm}.057\) & \(.528{\pm}.012\)
& \(.607{\pm}.010\) & \(.584{\pm}.020\) & \(.528{\pm}.012\)
\\
& GPT-OSS
& \(.568{\pm}.016\) & \(.500{\pm}.008\) & \(.640{\pm}.040\)
& \(.587{\pm}.031\) & \(.624{\pm}.023\) & \(.640{\pm}.040\)
\\
& \textbf{Macro Avg.}
& \(.511{\pm}.007\) & \(.554{\pm}.025\) & \(.604{\pm}.009\)
& \(.612{\pm}.032\) & \(.622{\pm}.026\) & \(.601{\pm}.002\)
\\
\midrule
\multirow{4}{*}{StrategyQA}
& Qwen
& \(.843{\pm}.006\) & \(.711{\pm}.010\) & \(.771{\pm}.010\)
& \(.715{\pm}.022\) & \(.760{\pm}.032\) & \(.767{\pm}.014\)
\\
& Gemma
& \(.916{\pm}.008\) & \(.556{\pm}.043\) & \(.642{\pm}.046\)
& \(.699{\pm}.042\) & \(.758{\pm}.028\) & \(.662{\pm}.051\)
\\
& GPT-OSS
& \(.914{\pm}.003\) & \(.734{\pm}.022\) & \(.775{\pm}.029\)
& \(.751{\pm}.017\) & \(.753{\pm}.029\) & \(.775{\pm}.027\)
\\
& \textbf{Macro Avg.}
& \(.891{\pm}.004\) & \(.667{\pm}.016\) & \(.729{\pm}.008\)
& \(.722{\pm}.017\) & \(.757{\pm}.010\) & \(.734{\pm}.010\)
\\
\midrule
\multirow{4}{*}{HotpotQA}
& Qwen
& \(.429{\pm}.024\) & \(.566{\pm}.019\) & \(.570{\pm}.003\)
& \(.592{\pm}.012\) & \(.624{\pm}.007\) & \(.570{\pm}.003\)
\\
& Gemma
& \(.430{\pm}.009\) & \(.489{\pm}.011\) & \(.492{\pm}.014\)
& \(.590{\pm}.017\) & \(.583{\pm}.015\) & \(.499{\pm}.008\)
\\
& GPT-OSS
& \(.535{\pm}.012\) & \(.553{\pm}.015\) & \(.647{\pm}.008\)
& \(.582{\pm}.020\) & \(.616{\pm}.004\) & \(.647{\pm}.008\)
\\
& \textbf{Macro Avg.}
& \(.465{\pm}.014\) & \(.536{\pm}.005\) & \(.570{\pm}.006\)
& \(.588{\pm}.006\) & \(.608{\pm}.003\) & \(.572{\pm}.004\)
\\
\bottomrule
\end{tabular}
\par
\begin{tabular}{llccccc}
\multicolumn{7}{c}{\textbf{(b) Baseline and outcome-level methods (Part II)}} \\
\toprule
Dataset & Backbone & SD & SentSAR & UProp & MC-OE & PMI-OE \\
\midrule
\multirow{4}{*}{DBBench}
& Qwen & \(.632{\pm}.018\) & \(.690{\pm}.004\) & \(.651{\pm}.048\)
& \(.726{\pm}.013\) & \(\mathbf{.744{\pm}.007}\) \\
& Gemma & \(.552{\pm}.013\) & \(.606{\pm}.015\) & \(.628{\pm}.015\)
& \(.687{\pm}.005\) & \(\mathbf{.722{\pm}.007}\) \\
& GPT-OSS & \(.611{\pm}.025\) & \(.600{\pm}.039\) & \(.594{\pm}.041\)
& \(\mathbf{.781{\pm}.005}\) & \(.774{\pm}.010\) \\
& \textbf{Macro Avg.} & \(.598{\pm}.009\) & \(.632{\pm}.019\)
& \(.624{\pm}.034\) & \(.731{\pm}.003\)
& \(\mathbf{.747{\pm}.005}\) \\
\midrule
\multirow{4}{*}{StrategyQA}
& Qwen & \(.757{\pm}.014\) & \(.718{\pm}.023\) & \(.723{\pm}.020\)
& \(.793{\pm}.010\) & \(\mathbf{.849{\pm}.015}\) \\
& Gemma & \(.671{\pm}.048\) & \(.740{\pm}.032\) & \(.758{\pm}.030\)
& \(.794{\pm}.016\) & \(\mathbf{.831{\pm}.012}\) \\
& GPT-OSS & \(.744{\pm}.038\) & \(.650{\pm}.025\) & \(.742{\pm}.024\)
& \(.796{\pm}.017\) & \(\mathbf{.894{\pm}.008}\) \\
& \textbf{Macro Avg.} & \(.724{\pm}.013\) & \(.703{\pm}.016\)
& \(.741{\pm}.013\) & \(.794{\pm}.002\)
& \(\mathbf{.858{\pm}.009}\) \\
\midrule
\multirow{4}{*}{HotpotQA}
& Qwen & \(.545{\pm}.010\) & \(.592{\pm}.007\) & \(.599{\pm}.013\)
& \(.762{\pm}.001\) & \(\mathbf{.771{\pm}.006}\) \\
& Gemma & \(.486{\pm}.019\) & \(.584{\pm}.006\) & \(.596{\pm}.018\)
& \(.712{\pm}.015\) & \(\mathbf{.727{\pm}.017}\) \\
& GPT-OSS & \(.630{\pm}.016\) & \(.561{\pm}.006\) & \(.583{\pm}.016\)
& \(.734{\pm}.003\) & \(\mathbf{.739{\pm}.003}\) \\
& \textbf{Macro Avg.} & \(.554{\pm}.006\) & \(.579{\pm}.004\)
& \(.592{\pm}.006\) & \(.736{\pm}.005\)
& \(\mathbf{.746{\pm}.006}\) \\
\bottomrule
\end{tabular}
\caption{Full AUROC results for failure detection. Values are the mean
\(\pm\) sample standard deviation over seeds 101, 202, and 303. Higher is
better. The best AUROC in each row, considering both panels, is shown in
bold.}
\label{tab:full-auroc}
\end{table*}

This section reports the complete failure-detection results underlying
Figure~\ref{fig:main_results} and Table~\ref{tab:main_aupr}. We evaluate all methods on the same
three random seeds, 101, 202, and 303, and report the cross-seed mean and
sample standard deviation. Failure is treated as the positive class. AUPR is
our primary metric because the failure prevalence differs across datasets and
backbones, while AUROC provides a complementary threshold-independent
evaluation. The Success column reports the task success rate and provides context on task difficulty.

For trajectory-level baselines, step-level uncertainty scores are averaged
over the executed trajectory. UProp, Monte Carlo outcome entropy (MC-OE), and
PMI-OE use the same \(Z=4\) sampled complete trajectories. UProp and PMI-OE
additionally use \(N=4\) candidate decisions per trajectory step. This setup ensures that all three methods requiring complete-trajectory sampling are compared under the same trajectory-sampling budget. The rows labeled ``Macro Avg.'' are computed
by first averaging the three backbone results within each seed and then
reporting the mean and sample standard deviation across seeds.

\paragraph{Summary of results.}
PMI-OE achieves the highest AUPR in all nine dataset--backbone settings.
Averaged across the nine settings, its AUPR is \(0.664\),
compared with \(0.502\) for UProp and \(0.596\) for MC-OE. \textcolor{black}{The corresponding \(0.068\) improvement over MC-OE shows that the full
reliability-weighted outcome estimator provides information beyond unweighted
empirical outcome frequencies.}

The AUROC results exhibit the same overall pattern. PMI-OE is best in eight
of the nine settings and achieves the highest mean AUROC of \(0.783\),
compared with \(0.653\) for UProp and \(0.754\) for MC-OE. The sole exception
is DBBench with GPT-OSS, where MC-OE obtains \(0.781\) and PMI-OE obtains
\(0.774\); PMI-OE nevertheless substantially improves AUPR in that setting,
from \(0.712\) to \(0.766\). Improvements are especially pronounced on
StrategyQA, where PMI-OE consistently increases both AUROC and AUPR across
all three backbones. \textcolor{black}{The broadly similar rankings under AUPR and AUROC indicate that the result is
not specific to a single evaluation metric.} The reported standard deviations describe variation
across the three random seeds; inferential paired comparisons are reported
separately in the statistical-analysis section.

\begin{table*}[t]
  \centering
  \small
  \begin{tabular}{lrr@{\hspace{1.5em}}rr}
    \toprule
    & \multicolumn{2}{c}{AUROC}
    & \multicolumn{2}{c}{AUPR} \\
    \cmidrule(lr){2-3}\cmidrule(lr){4-5}
    Baseline & W/T/L & Mean \(\Delta\)
             & W/T/L & Mean \(\Delta\) \\
    \midrule
    MC-OE   & \(2/7/0\) & \(+0.0297\) & \(9/0/0\) & \(+0.0683\) \\
    UProp   & \(9/0/0\) & \(+0.1309\) & \(9/0/0\) & \(+0.1624\) \\
    PE      & \(9/0/0\) & \(+0.1427\) & \(9/0/0\) & \(+0.1815\) \\
    DEG     & \(9/0/0\) & \(+0.1478\) & \(9/0/0\) & \(+0.1819\) \\
    LS      & \(9/0/0\) & \(+0.1490\) & \(9/0/0\) & \(+0.1762\) \\
    PPL     & \(9/0/0\) & \(+0.1979\) & \(9/0/0\) & \(+0.2230\) \\
    SE      & \(9/0/0\) & \(+0.1212\) & \(9/0/0\) & \(+0.1547\) \\
    SD      & \(9/0/0\) & \(+0.1582\) & \(9/0/0\) & \(+0.2152\) \\
    SentSAR & \(9/0/0\) & \(+0.1455\) & \(8/1/0\) & \(+0.1583\) \\
    \bottomrule
  \end{tabular}
  \caption{Summary of paired task-cluster tests over the nine
  dataset--backbone settings.  W/T/L counts Holm-significant wins,
  nonsignificant ties, and Holm-significant losses for PMI-OE.  Mean
  differences are PMI-OE minus the named baseline.}
  \label{tab:paired-test-summary}
\end{table*}

\begin{table*}[t]
  \centering
  \small
  \begin{tabular}{llrr}
    \toprule
    Dataset & Backbone
    & \(\Delta\)AUPR \([95\%\ \mathrm{CI}]\), \(p_{\mathrm{H}}\)
    & \(\Delta\)AUROC \([95\%\ \mathrm{CI}]\), \(p_{\mathrm{H}}\) \\
    \midrule
    DBBench    & Qwen
      & \(+0.078\ [ +0.060,+0.096],\ 0.0009\)
      & \(+0.017\ [ -0.006,+0.041],\ 0.6779\) \\
    DBBench    & Gemma
      & \(+0.054\ [ +0.040,+0.070],\ 0.0009\)
      & \(+0.035\ [ +0.006,+0.065],\ 0.3135\) \\
    DBBench    & GPT-OSS
      & \(+0.054\ [ +0.039,+0.072],\ 0.0009\)
      & \(-0.007\ [ -0.028,+0.013],\ 0.6779\) \\
    StrategyQA & Qwen
      & \(+0.092\ [ +0.066,+0.125],\ 0.0009\)
      & \(+0.057\ [ +0.037,+0.077],\ 0.0009\) \\
    StrategyQA & Gemma
      & \(+0.093\ [ +0.056,+0.138],\ 0.0009\)
      & \(+0.037\ [ +0.002,+0.073],\ 0.3448\) \\
    StrategyQA & GPT-OSS
      & \(+0.116\ [ +0.083,+0.153],\ 0.0009\)
      & \(+0.098\ [ +0.064,+0.132],\ 0.0016\) \\
    HotpotQA   & Qwen
      & \(+0.043\ [ +0.036,+0.050],\ 0.0009\)
      & \(+0.009\ [ +0.003,+0.014],\ 0.0931\) \\
    HotpotQA   & Gemma
      & \(+0.041\ [ +0.033,+0.050],\ 0.0009\)
      & \(+0.015\ [ +0.006,+0.025],\ 0.0931\) \\
    HotpotQA   & GPT-OSS
      & \(+0.043\ [ +0.034,+0.053],\ 0.0009\)
      & \(+0.005\ [ -0.002,+0.012],\ 0.6779\) \\
    \bottomrule
  \end{tabular}
  \caption{Paired inference for PMI-OE relative to unweighted
  Monte Carlo outcome entropy (MC-OE) using the fixed evaluation cohorts used in the main paper.  Brackets contain \(95\%\) paired task-cluster bootstrap intervals;
  \(p_{\mathrm{H}}\) denotes the Holm-adjusted two-sided randomization
  \(p\)-value.}
  \label{tab:paired-mcoe-tests}
\end{table*}

\section{Statistical Analysis on AUROC and AUPR}
\label{sec:paired-statistical-analysis}

\paragraph{Motivation.}
We evaluate whether the observed performance differences between PMI-OE and
each baseline are larger than would be expected from variation across
benchmark tasks.  A test based only on the three random-seed aggregates would
have very low resolution: a two-sided exact Wilcoxon signed-rank test with
three nonzero pairs cannot attain a \(p\)-value below \(0.05\).  It would also
discard the task-level dependence shared by the two methods.  We therefore use
a paired task-cluster procedure that exactly preserves the task availability
used in Table~\ref{tab:full-aupr}, keeps all available seed realizations of a task together, and
recomputes the nonlinear AUROC and AUPR statistics after every resample.

\paragraph{Notation and estimand.}
For a fixed dataset--backbone setting, let \(t\in\{1,\ldots,T\}\) index tasks
and \(s\in\{1,2,3\}\) index seeds \(101\), \(202\), and \(303\).  Let
\(y_{ts}\in\{0,1\}\) be the shared main-trajectory failure label, where failure
is the positive class, and let \(u^{A}_{ts}\) and \(u^{B}_{ts}\) denote the
uncertainty scores from PMI-OE and baseline \(B\), respectively.  Let
\(\mathcal{I}^{A}_{s}\) and \(\mathcal{I}^{B}_{s}\) denote the task identifiers
with available scores for the two methods in seed \(s\).  These sets preserve
the method-specific task availability used to calculate Table~\ref{tab:full-aupr}; no missing score
is imputed. For metric
\(M\in\{\mathrm{AUROC},\mathrm{AUPR}\}\), the reported paired difference is
\begin{equation}
  \widehat{\Delta}_{M}(A,B)
  =
  \frac{1}{3}\sum_{s=1}^{3}
  \left[\begin{aligned}
    &M\!\left(\mathbf{y}_{\mathcal{I}^{A}_{s},s},
             \mathbf{u}^{A}_{\mathcal{I}^{A}_{s},s}\right)\\
    &-M\!\left(\mathbf{y}_{\mathcal{I}^{B}_{s},s},
             \mathbf{u}^{B}_{\mathcal{I}^{B}_{s},s}\right)
  \end{aligned}\right].
  \label{eq:paired-metric-difference}
\end{equation}
Thus, positive values favor PMI-OE.  The task universes contain \(T=300\)
DBBench, \(T=687\) StrategyQA, and \(T=1000\) HotpotQA identifiers; the
available subsets can be smaller and can differ by method and seed.
All differences are computed from the unrounded seed-level statistics
underlying Table~\ref{tab:full-aupr}.  Consequently, subtracting two values displayed to three
decimal places in Table~\ref{tab:full-aupr} can differ from a reported difference by at most
the final rounding digit.

\paragraph{Paired task-cluster bootstrap intervals.}
We construct uncertainty intervals for
\(\widehat{\Delta}_{M}\) using \(10{,}000\) paired cluster-bootstrap
resamples.  In each resample, we draw \(T\) task identifiers with replacement.
Whenever task \(t\) is selected, its labels, available scores, and missingness
indicators for all three seeds and both methods are selected together. We then
recompute Eq.~\eqref{eq:paired-metric-difference}, with each method evaluated
on its resampled available subset.  The \(2.5\)th and \(97.5\)th percentiles of
the resulting empirical distribution form the reported \(95\%\) interval.
These intervals quantify task-level sampling variation conditional on the
three evaluated seeds; seed-to-seed variation is reported separately as the
sample standard deviation in the primary result tables.

\paragraph{Paired randomization test.}
AUROC and AUPR depend only on the ordering of uncertainty scores, whereas raw
uncertainty scales differ across methods.  Directly swapping raw scores would
therefore create arbitrary mixtures of incomparable units.  Before
randomization, we map each method's scores within each seed to midrank
percentiles,
\begin{equation}
  r^{A}_{ts}
  =
  \frac{\operatorname{midrank}_{t\in\mathcal{I}^{A}_{s}}(u^{A}_{ts})}
       {|\mathcal{I}^{A}_{s}|},
  \qquad
  r^{B}_{ts}
  =
  \frac{\operatorname{midrank}_{t\in\mathcal{I}^{B}_{s}}(u^{B}_{ts})}
       {|\mathcal{I}^{B}_{s}|}.
  \label{eq:percentile-rank-transform}
\end{equation}
This monotone transformation preserves the AUROC and AUPR of each method,
including tied-score behavior.  For randomization replicate \(r\), we draw
one independent swap indicator \(q^{(r)}_{t}\sim\operatorname{Bernoulli}(1/2)\)
for every task.  If \(q^{(r)}_{t}=1\), we exchange the complete three-seed
score-and-availability vectors for methods \(A\) and \(B\); otherwise they
remain unchanged.  Labels are fixed.  This preserves the observed
method-specific missingness mechanism under exchange of the two method labels.
We recompute
\(\widehat{\Delta}^{(r)}_{M}\) from the permuted scores and use the
two-sided Monte Carlo \(p\)-value
\begin{equation}
  p_M
  =
  \frac{
    1+\sum_{r=1}^{R}
    \mathbb{I}\!\left[
      \left|\widehat{\Delta}^{(r)}_{M}\right|
      \geq
      \left|\widehat{\Delta}_{M}\right|
    \right]
  }{R+1},
  \qquad R=10{,}000.
  \label{eq:paired-randomization-p}
\end{equation}
The task-level swap tests the null that the two methods are exchangeable for a
task while preserving dependence among the three seed realizations of that
task.  The \(+1\) correction prevents zero Monte Carlo \(p\)-values.

\paragraph{Multiplicity control.}
We prespecified comparisons against nine baselines:
MC-OE, UProp, PE, DEG, LS, PPL, SE, SD, and SentSAR.  For each baseline and
metric separately, we apply Holm's step-down correction across the nine
dataset--backbone settings.  This defines \(18\) correction families of nine
hypotheses each, covering \(81\) method comparisons and \(162\) metric-level
tests.  We call a result a win or loss only when its Holm-adjusted
\(p<0.05\) and the observed difference has the corresponding sign; all other
results are reported as statistical ties.  The randomization and bootstrap
generators use a fixed master seed of \(2701\), with deterministic
comparison-specific seeds.

\begin{table*}[h]
  \centering
  \small
  \begin{tabular}{llcc}
    \toprule
    Dataset & Backbone & AUROC range & AUPR range \\
    \midrule
    DBBench    & Qwen    & 0.008 & 0.009 \\
    DBBench    & Gemma   & 0.020 & 0.009 \\
    DBBench    & GPT-OSS & 0.003 & 0.003 \\
    \midrule
    StrategyQA & Qwen    & 0.004 & 0.012 \\
    StrategyQA & Gemma   & 0.016 & 0.011 \\
    StrategyQA & GPT-OSS & 0.016 & 0.035 \\
    \midrule
    HotpotQA   & Qwen    & 0.003 & 0.002 \\
    HotpotQA   & Gemma   & 0.006 & 0.006 \\
    HotpotQA   & GPT-OSS & 0.001 & 0.001 \\
    \bottomrule
  \end{tabular}
  \caption{Sensitivity of PMI-OE to kernel sharpness
  \(\tau\in\{0.25,0.5,1,2,4\}\).  Each entry is the range, defined as the
  maximum minus minimum cross-seed mean over the sweep.  Lower values indicate
  greater robustness.  The frozen default is \(\tau=1\).}
  \label{tab:tau-sensitivity}
\end{table*}

\paragraph{Our key observations.}
The paired analysis provides the strongest evidence for the primary failure-
detection metric.  Relative to MC-OE, PMI-OE improves AUPR significantly in
all nine settings after Holm correction, with a mean improvement of
\(0.0683\).  \textcolor{black}{This demonstrates that the complete reliability-weighted outcome estimator
improves upon unweighted empirical outcome frequencies; the comparison does
not attribute the gain to any single component.}  The
corresponding mean AUROC improvement is \(0.0297\), but only
StrategyQA/Qwen and StrategyQA/GPT-OSS remain significant after multiplicity
correction; the other seven comparisons are statistical ties.  Against
UProp, PE, DEG, LS, PPL, SE, and SD, PMI-OE records significant improvements
in all nine settings for both metrics.  Against SentSAR, it wins in all nine
settings for AUROC and in eight settings for AUPR, with one AUPR tie.  \textcolor{black}{Across the nine evaluated settings, PMI-OE yields Holm-significant AUPR gains
over MC-OE in all nine and no Holm-significant loss against any baseline. Its
AUROC improvement over MC-OE is setting-dependent.}

\section{Computational Efficiency}
\label{sec:appendix-efficiency}

We analyze the computational cost of PMI-OE by separating three resources:
LLM decision generation, environment execution, and score postprocessing. This
separation is important for agentic tasks because sampling an alternative
decision requires an LLM completion but does not require executing that
decision in the environment. We compare PMI-OE with MC-OE and UProp because
these methods admit a directly matched accounting. MC-OE uses the realized
decision at each step, whereas UProp and PMI-OE use the same \(N=4\) candidate
decisions, including the one retained as the realized decision. Consequently, UProp and
PMI-OE have identical generation and environment-interaction requirements.
Other baselines reuse different subsets of the shared trajectory artifacts, so
their marginal standalone generation costs are not directly comparable; their
predictive performance is reported in the full AUROC and AUPR tables.

\begin{figure*}[h]
    \centering
    \includegraphics[width=0.85\textwidth]
    {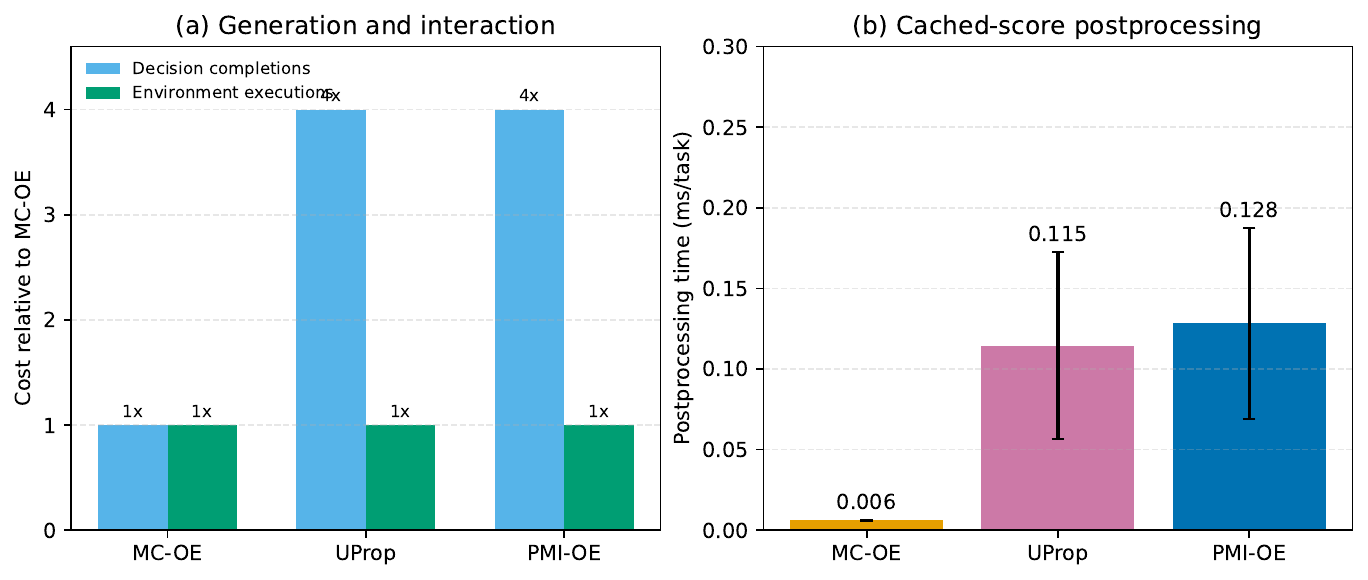}
    \caption{\textbf{Resource accounting for outcome-level uncertainty
    methods.}
    (a) Decision completions and environment executions relative to MC-OE.
    At \(N=4\), UProp and PMI-OE require approximately four times as many
    decision completions, but only one candidate is retained as the realized decision and, when
applicable, executed in the environment; hence, the
    number of environment interactions is unchanged. (b) Cached-score CPU
    postprocessing time. Values are means across the 27
    dataset--backbone--seed settings, with error bars denoting sample standard
    deviations. All postprocessing costs remain below one millisecond per
    task.}
    \label{fig:efficiency-resources}
\end{figure*}

\paragraph{Measurement protocol.}
Generation cost is measured from the persisted artifacts for all nine
dataset--backbone settings and seeds 101, 202, and 303. We count decision
completions, observed generated tokens, and executed environment steps.
Token-length metadata is available for more than $99.99\%$ of candidate completions. The reported token totals are lower bounds that exclude unrecorded token lengths; missing token metadata does not affect method outputs or evaluation results. Postprocessing is measured
after all LLM outputs have been cached and therefore excludes model inference,
data loading, and environment latency. For each dataset--backbone--seed
setting, we repeat score computation five times and record the median wall time
per task. The bars in Figure~\ref{fig:efficiency-resources}(b) show the mean of
these 27 setting-level medians, and the error bars show their sample standard
deviation. The performance comparisons report the AUPR values
summarized in Table~\ref{tab:main_aupr}.

\begin{figure}[h]
    \centering
    \includegraphics[width=\columnwidth]
    {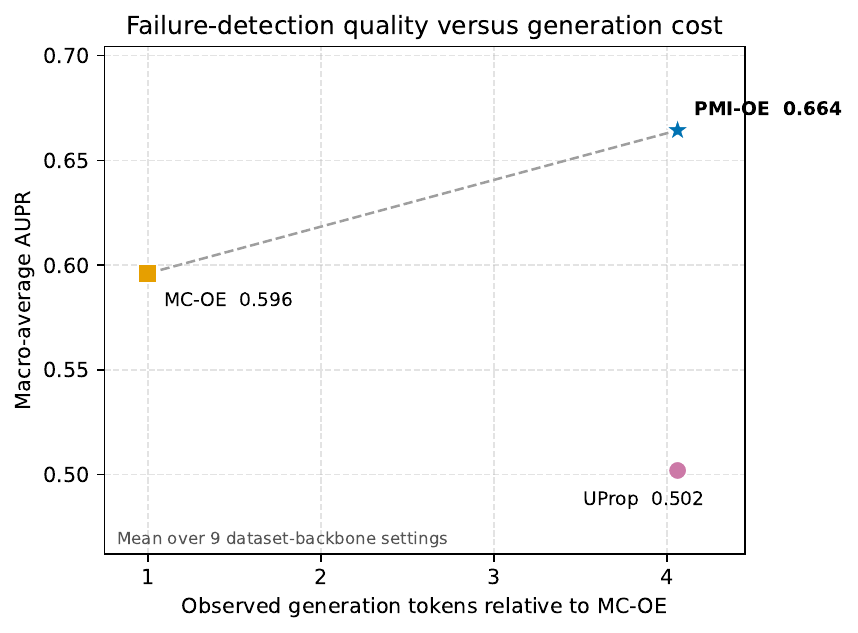}
    \caption{\textbf{Failure-detection quality versus generation cost.}
    The horizontal axis is the total number of observed generated tokens
    relative to MC-OE, and the vertical axis is macro-average AUPR over the
    nine dataset--backbone settings. PMI-OE and UProp consume the same cached
    \(Z=4,N=4\) samples. PMI-OE improves over the less expensive MC-OE while
    largely outperforming UProp at matched generation cost.}
    \label{fig:efficiency-pareto}
\end{figure}

\begin{figure}[h]
    \centering
    \includegraphics[width=\columnwidth]
    {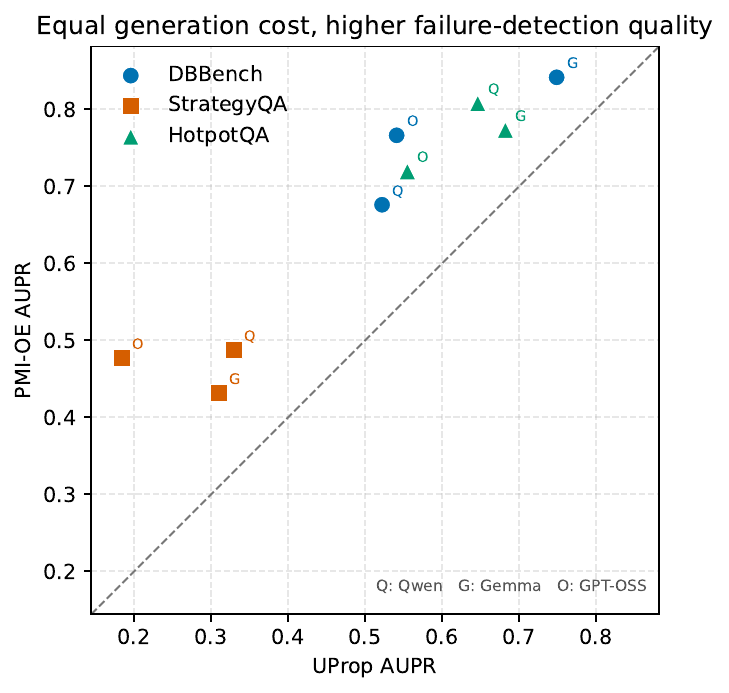}
    \caption{\textbf{AUPR at matched generation cost.}
    Each point represents the three-seed mean for one dataset--backbone
    setting. PMI-OE and UProp use exactly the same complete trajectories,
    candidate decisions, generated tokens, and environment executions.
    Points above the diagonal favor PMI-OE. The letters identify Qwen
    (\(\mathrm{Q}\)), Gemma (\(\mathrm{G}\)), and GPT-OSS
    (\(\mathrm{O}\)).}
    \label{fig:efficiency-paired}
\end{figure}

\paragraph{Generation and interaction cost.}
Across all settings, MC-OE accounts for 23.39 million observed generated
tokens. UProp and PMI-OE each account for 94.98 million tokens, or
\(4.06\times\) the MC-OE total. The small deviation from the nominal
\(4\times\) completion ratio is caused by variation in completion length.
Of the PMI-OE tokens, 71.59 million, or \(75.4\%\), belong to alternative
decisions that are scored but not executed. As shown in
Figure~\ref{fig:efficiency-resources}(a), the number of environment executions
is therefore identical for all three methods. PMI-OE increases model-inference
work relative to MC-OE, but it does not increase environment interaction.
Moreover, it introduces no generation overhead relative to UProp.

\paragraph{Quality--cost tradeoff.}
Figure~\ref{fig:efficiency-pareto} shows that the additional decision samples
used by PMI-OE improve failure-detection quality: its macro-average AUPR is
\(0.664\), compared with \(0.596\) for MC-OE. UProp uses the same
\(4.06\times\) token budget as PMI-OE but obtains a macro-average AUPR of only
\(0.502\). The paired comparison in
Figure~\ref{fig:efficiency-paired} further shows that PMI-OE outperforms UProp
in AUPR across all nine dataset--backbone settings at identical generation
cost. The setting-level gains range from \(0.091\) to \(0.293\), isolating the
benefit of converting shared decision-instability evidence into an outcome
distribution rather than collecting additional samples.

\paragraph{Postprocessing overhead.}
Once candidate outputs are cached, MC-OE, UProp, and PMI-OE require
\(0.006\), \(0.115\), and \(0.128\) milliseconds per task on average,
respectively. PMI-OE therefore adds only \(0.013\) milliseconds per task over
UProp. Even for the largest evaluated cohort, its complete cached-score
postprocessing takes at most approximately \(0.125\) seconds. Thus, LLM
generation dominates the computational cost; outcome canonicalization,
reliability weighting, and entropy computation contribute negligible
additional latency.

\paragraph{Interpretation.}
PMI-OE is not intended to be cost-free relative to an \(N=1\) estimator:
estimating local decision instability requires additional candidate
completions, and this cost scales approximately linearly with \(N\). Its
efficiency advantage is instead twofold. First, alternative candidates do not
increase environment execution. Second, compared with UProp, PMI-OE enables
substantially better failure detection using exactly the same generated
evidence and only negligible additional CPU processing. Actual end-to-end
latency will depend on model serving, batching, and hardware; the completion,
token, and environment counts reported here provide the hardware-independent
accounting.

\section{Sensitivity to Kernel Sharpness}
\label{sec:tau-sensitivity}

PMI-OE uses a kernel precision parameter \(\tau\) to control how rapidly the
similarity between candidate decisions decreases with their distance.  
We evaluate
\(\tau\in\{0.25,0.5,1,2,4\}\) for all nine dataset--backbone settings and
all three seeds, \(101\), \(202\), and \(303\), while holding all other
settings fixed.  We use the globally frozen default \(\tau=1\) in every
reported primary experiment; it was not selected separately for any dataset,
backbone, or test result.
All values in this analysis are computed from the
existing complete-cohort source artifacts.  Within each dataset--backbone
setting, every value of \(\tau\) is evaluated on the same tasks and seeds.

For a metric \(M\), we summarize sensitivity using the range of the cross-seed
mean:
\begin{equation}
  R_M
  =
  \max_{\tau\in\{0.25,0.5,1,2,4\}}
  \overline{M}(\tau)
  -
  \min_{\tau\in\{0.25,0.5,1,2,4\}}
  \overline{M}(\tau),
  \label{eq:tau-sensitivity-range}
\end{equation}
where \(\overline{M}(\tau)\) is the mean over seeds \(101\), \(202\), and
\(303\).  A smaller value of \(R_M\) indicates that performance is less
sensitive to the kernel sharpness.

Table~\ref{tab:tau-sensitivity} shows that PMI-OE is generally insensitive to
kernel sharpness over a 16-fold range of \(\tau\).  The AUROC range is at most
\(0.008\) in six of the nine settings and never exceeds \(0.020\).  AUPR is
similarly stable: eight of the nine settings have a range no greater than
\(0.012\).  The largest observed variation is an AUPR range of \(0.035\) for
StrategyQA with GPT-OSS, indicating modestly greater sensitivity in this
setting, although the overall ordering remains substantially more stable than
would be expected from extensive parameter tuning.

Robustness is particularly strong on HotpotQA, where the ranges are at most
\(0.006\) for both metrics across all three backbones.  DBBench/Gemma exhibits
the largest AUROC range, \(0.020\), but its AUPR range remains only \(0.009\).
These results indicate that the effectiveness of PMI-OE does not depend on a
narrowly optimized kernel precision. We therefore use
\(\tau=1\) as the global default across datasets and backbones,
without selecting it using the reported evaluation results.

\section{Mechanism Ablations}
\label{sec:appendix-mechanism-ablations}

\begin{figure*}[h]
    \centering
    \includegraphics[width=0.75\textwidth]
    {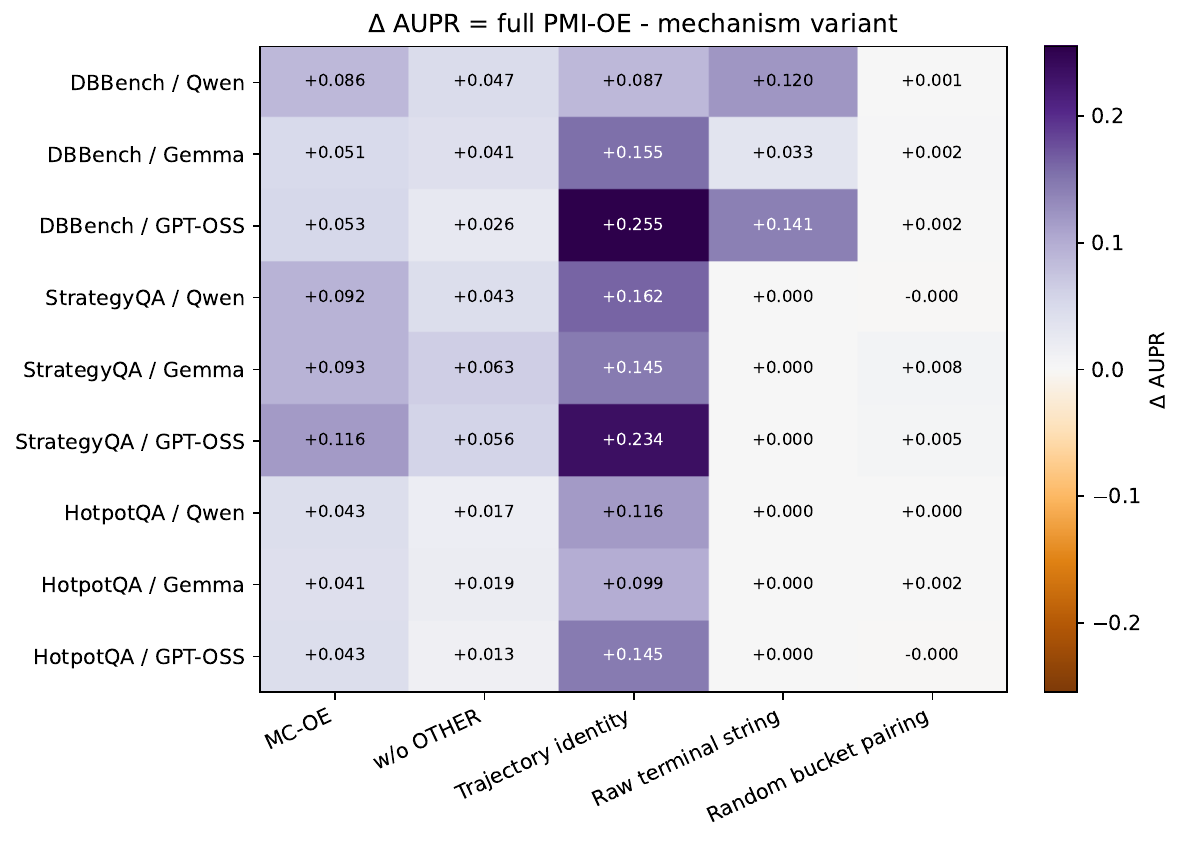}
    \caption{\textbf{Mechanism ablations for PMI-OE.}
    Each entry is the three-seed mean AUPR of the full method minus that of the
    indicated variant. Positive values favor PMI-OE. \textcolor{black}{MC-OE replaces the calibrated outcome distribution with unweighted empirical
frequencies over the observed outcome buckets}; \emph{w/o OTHER} removes the
    aggregate unobserved-outcome bucket; \emph{trajectory identity} treats
    every sampled trajectory as a distinct outcome; and \emph{raw terminal
    string} replaces prediction canonicalization with the unprocessed terminal
    output. \emph{Random bucket pairing} randomly permutes the association
    between trajectory confidence scores and outcome buckets while preserving
    their task-level multisets; values are averaged over 100 deterministic
    matched permutations per seed.}
    \label{fig:mechanism-ablation-aupr}
\end{figure*}

We conduct additional ablations to determine which parts of PMI-OE account for
its failure-detection performance. All variants are evaluated on
the same usable task records, each with four trajectories, and share the
realized main-trajectory labels. Failure is the positive class. This analysis
retains incomplete DBBench records when the required trajectory data are
available, without the completed-record filter used for the primary
PMI-OE--MC-OE comparison. We compute AUPR independently for seeds 101, 202, and 303 and
report the mean across the three seeds. Figure~\ref{fig:mechanism-ablation-aupr}
shows
\(\Delta\mathrm{AUPR}
=\mathrm{AUPR}_{\mathrm{PMI\text{-}OE}
}-\mathrm{AUPR}_{\mathrm{variant}}\);
thus, a positive value indicates that the full method performs better.

\paragraph{Reliability weighting and unobserved outcomes.}
Replacing PMI-OE with unweighted Monte Carlo outcome entropy (MC-OE) reduces
AUPR in all nine dataset--backbone settings. The reduction ranges from
\(0.041\) to \(0.116\), with a macro-average of \(0.069\). \textcolor{black}{Thus, unweighted outcome frequencies do not fully explain PMI-OE's
performance; the complete confidence-calibration mechanism improves AUPR in
all nine evaluated settings.} \textcolor{black}{Removing the aggregate OTHER bucket decreases AUPR in all nine settings, by
\(0.013\) to \(0.063\), with a macro-average reduction of \(0.036\), indicating
that this smoothing component contributes to failure-detection performance.}

\paragraph{Outcome equivalence and canonicalization.}
The largest degradation occurs when each trajectory is treated as a unique
outcome. This variant lowers AUPR by \(0.087\) to \(0.255\) across the nine
settings and by \(0.155\) on average. \textcolor{black}{These substantial and consistent losses are consistent with the importance of
grouping trajectories by their prediction-level outcomes.} Thus, PMI-OE benefits not only from capturing diverse trajectories, but also from consolidating behaviorally distinct trajectories that lead to the same prediction-level outcome.

Using raw terminal strings instead of canonical outcome buckets has a
dataset-dependent effect. It does not change AUPR on StrategyQA or HotpotQA,
where the evaluated terminal answers already induce the same buckets after
normalization. On DBBench, however, it reduces AUPR by \(0.120\), \(0.033\),
and \(0.141\) for Qwen, Gemma, and GPT-OSS, respectively, with an average
reduction of \(0.098\).
\textcolor{black}{Canonicalization is particularly important on DBBench and may also matter in
other interactive environments where equivalent terminal states have different
surface forms.}

\paragraph{Confidence--outcome association.}
Randomly pairing the fixed trajectory confidence scores with the observed
outcome buckets shifts AUPR by only \(0.002\) on average. This result provides
little evidence that the fine-grained association between an individual
trajectory's confidence and its particular outcome is a major source of
performance under the evaluated sampling budget. \textcolor{black}{The largest observed degradations are associated with prediction-level outcome
grouping, aggregate confidence calibration, and the OTHER bucket.} We include this near-null result to distinguish these
supported mechanisms from a stronger trajectory-specific alignment claim.

\section{Selective Prediction}
\label{sec:appendix-selective-prediction}

We evaluate whether uncertainty estimates can support selective prediction,
where a system abstains on high-uncertainty tasks and retains only its most
confident predictions. For each dataset, backbone, seed, and method, we rank
tasks in ascending order of uncertainty. At coverage \(c\), we retain the
lowest-uncertainty fraction \(c\) of the complete task cohort and define the
risk \(R(c)\) as the failure rate among those retained tasks. \textcolor{black}{A better uncertainty estimator yields lower retained-set risk at the same
coverage.}

The rankings are evaluated independently for seeds 101, 202, and 303. The
curves below report the cross-seed mean, and the shaded regions show one sample
standard deviation. We use all 300 DBBench tasks, all 687 StrategyQA examples,
and the fixed 1,000-example HotpotQA subset for every seed and method.
Incomplete DBBench trajectories are retained and labeled as failures. All methods are evaluated
against the same realized main-trajectory labels. We summarize each curve by
the area under the risk--coverage curve,
\begin{equation}
    \mathrm{AURC}=\int_0^1 R(c)\,dc,
    \qquad
    \mathrm{AUARC}=1-\mathrm{AURC},
\end{equation}
where lower AURC, or equivalently higher AUARC, is better.

\begin{figure*}[t]
    \centering
    \begin{minipage}[t]{0.48\textwidth}
        \centering
        \includegraphics[width=\linewidth]
        {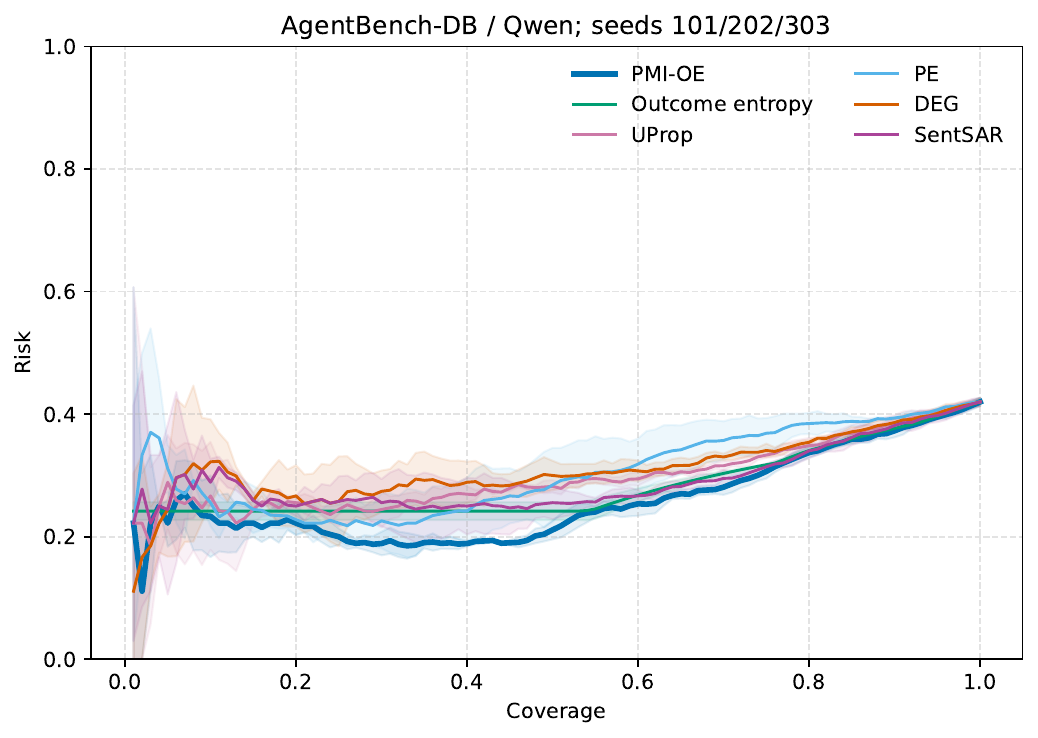}
        \centerline{\small (a) Qwen}
    \end{minipage}
    \hfill
    \begin{minipage}[t]{0.48\textwidth}
        \centering
        \includegraphics[width=\linewidth]
        {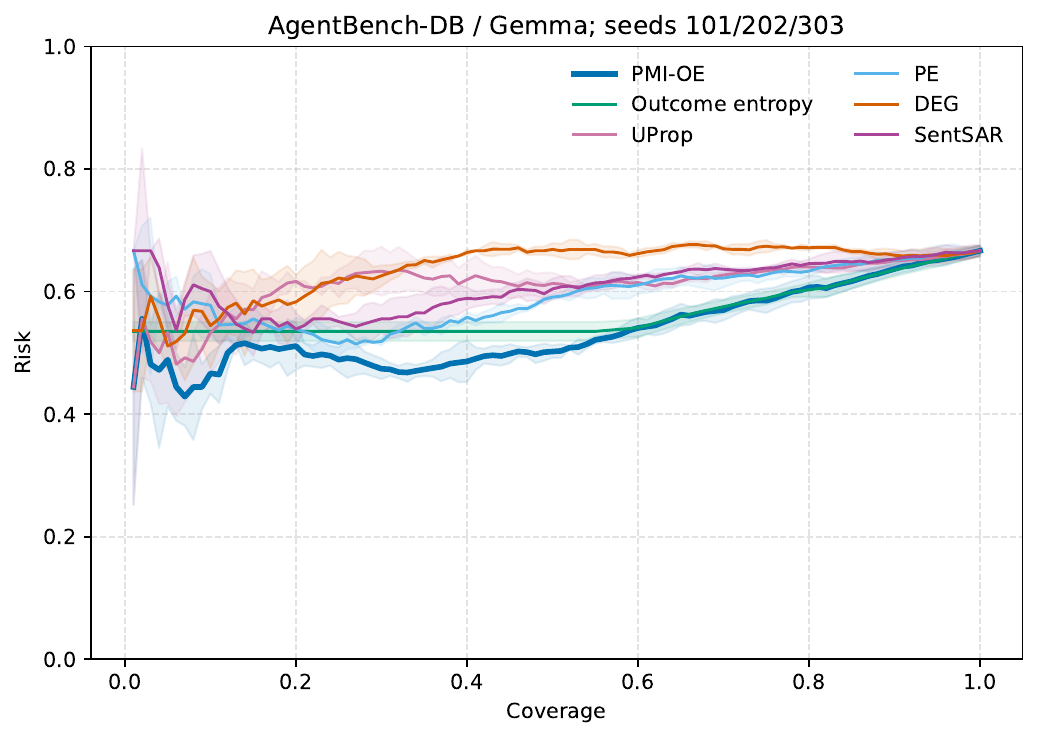}
        \centerline{\small (b) Gemma}
    \end{minipage}
    \par\medskip
    \begin{minipage}[t]{0.48\textwidth}
        \centering
        \includegraphics[width=\linewidth]
        {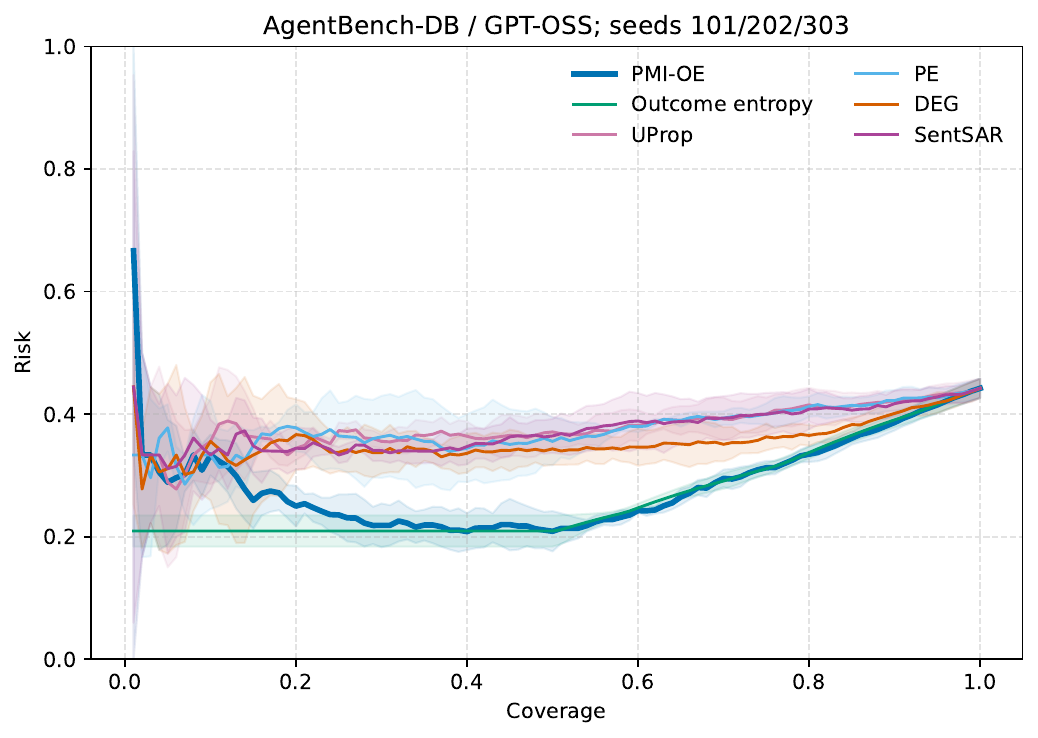}
        \centerline{\small (c) GPT-OSS}
    \end{minipage}
    \caption{\textbf{Selective prediction on DBBench.}
    Risk is the failure rate among retained tasks after ranking the complete
    300-task cohort by uncertainty. Curves and shaded regions denote the mean
    and sample standard deviation over seeds 101, 202, and 303, respectively.
    Lower is better. Incomplete trajectories remain in the cohort as
    failures.}
    \label{fig:selective-prediction-dbbench}
\end{figure*}

\begin{figure*}[t]
    \centering
    \begin{minipage}[t]{0.48\textwidth}
        \centering
        \includegraphics[width=\linewidth]
        {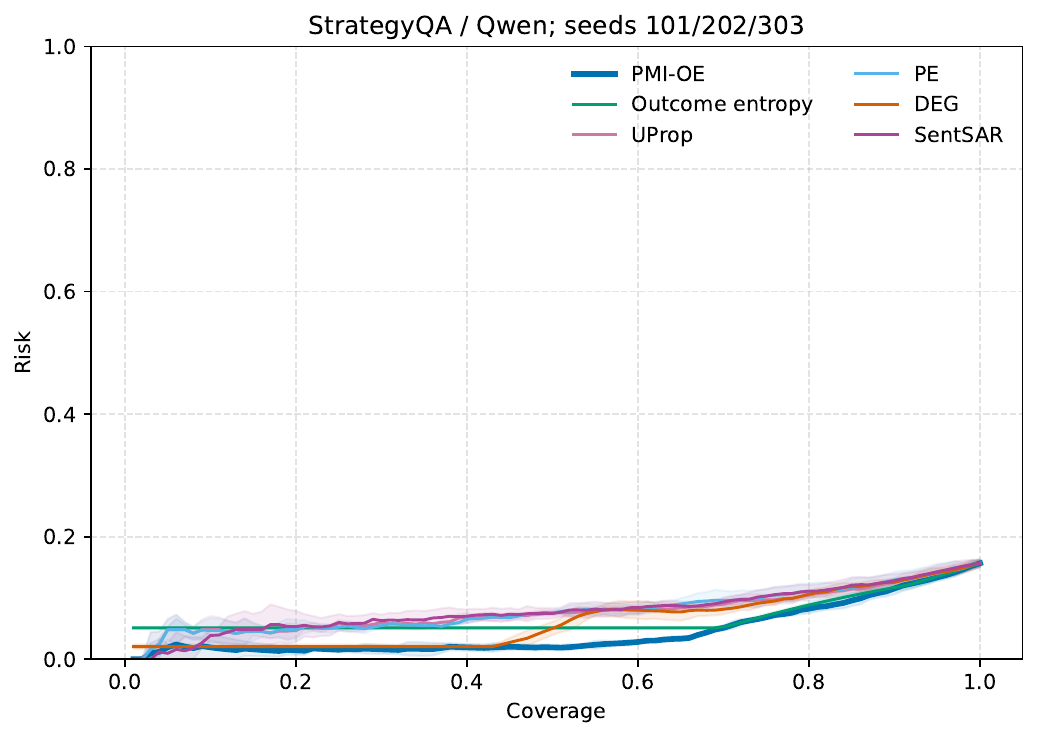}
        \centerline{\small (a) Qwen}
    \end{minipage}
    \hfill
    \begin{minipage}[t]{0.48\textwidth}
        \centering
        \includegraphics[width=\linewidth]
        {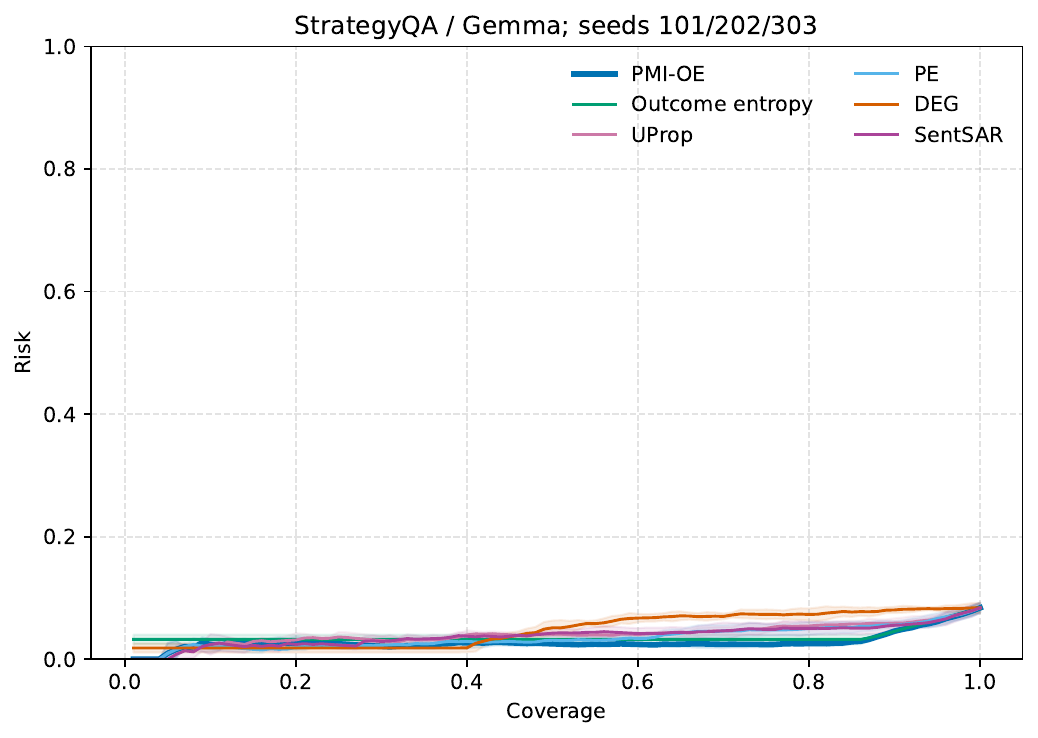}
        \centerline{\small (b) Gemma}
    \end{minipage}
    \par\medskip
    \begin{minipage}[t]{0.48\textwidth}
        \centering
        \includegraphics[width=\linewidth]
        {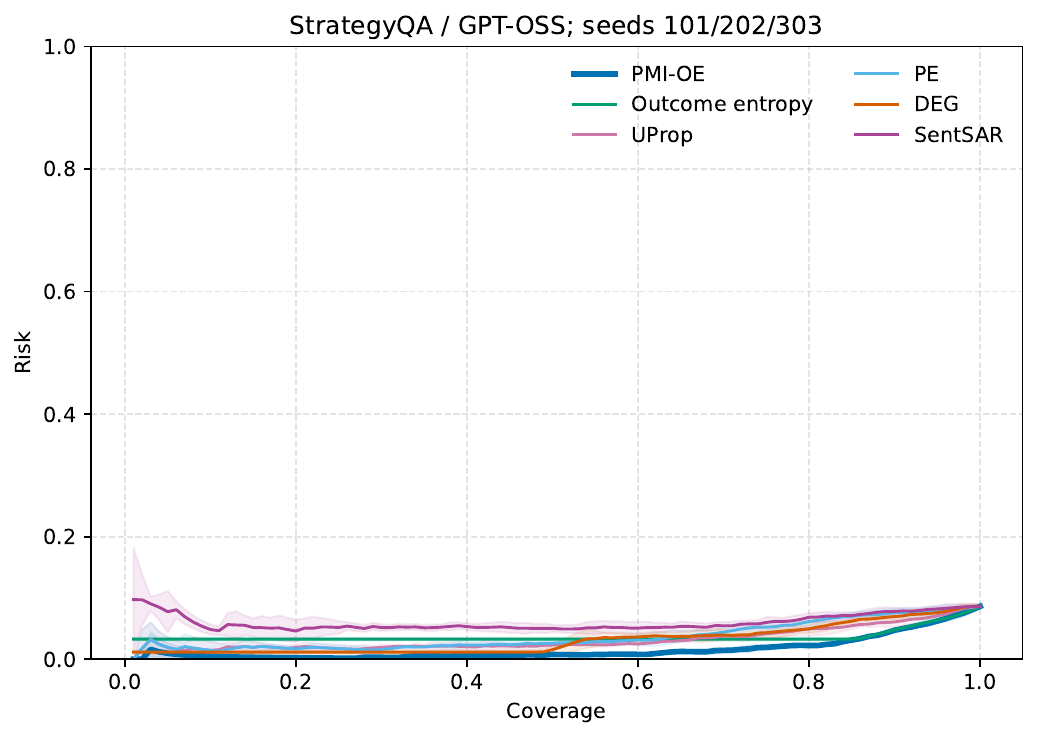}
        \centerline{\small (c) GPT-OSS}
    \end{minipage}
    \caption{\textbf{Selective prediction on StrategyQA.}
    Risk--coverage curves are computed over all 687 examples. Curves and
    shaded regions denote the mean and sample standard deviation over the
    three seeds. Lower is better.}
    \label{fig:selective-prediction-strategyqa}
\end{figure*}

\begin{figure*}[t]
    \centering
    \begin{minipage}[t]{0.48\textwidth}
        \centering
        \includegraphics[width=\linewidth]
        {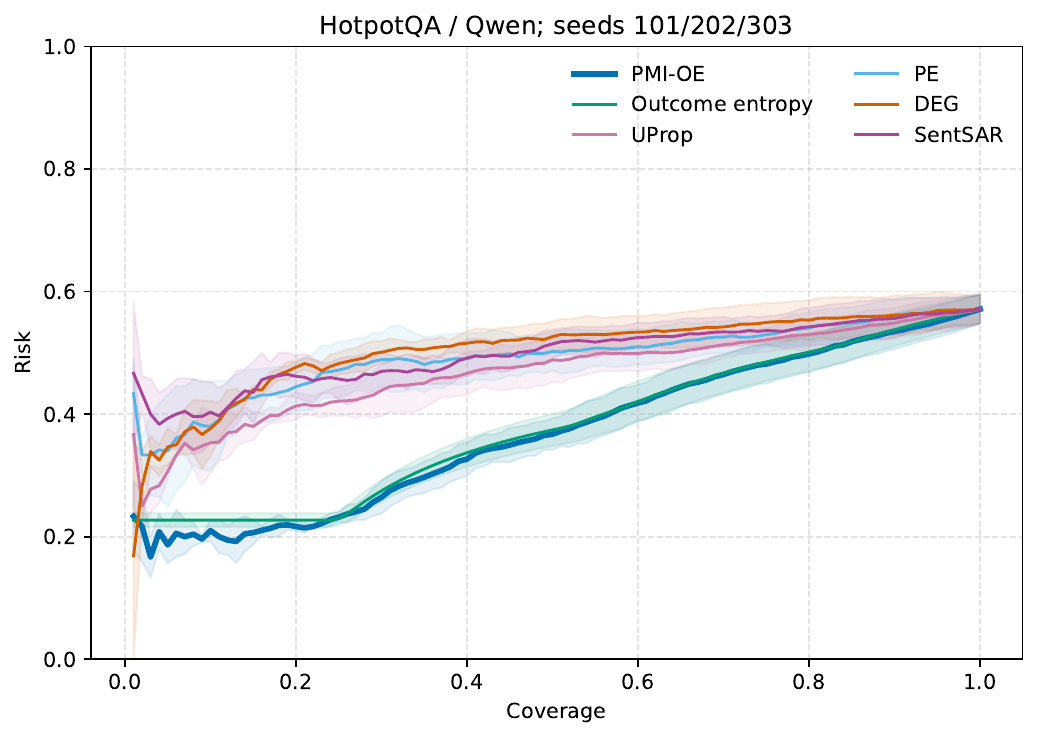}
        \centerline{\small (a) Qwen}
    \end{minipage}
    \hfill
    \begin{minipage}[t]{0.48\textwidth}
        \centering
        \includegraphics[width=\linewidth]
        {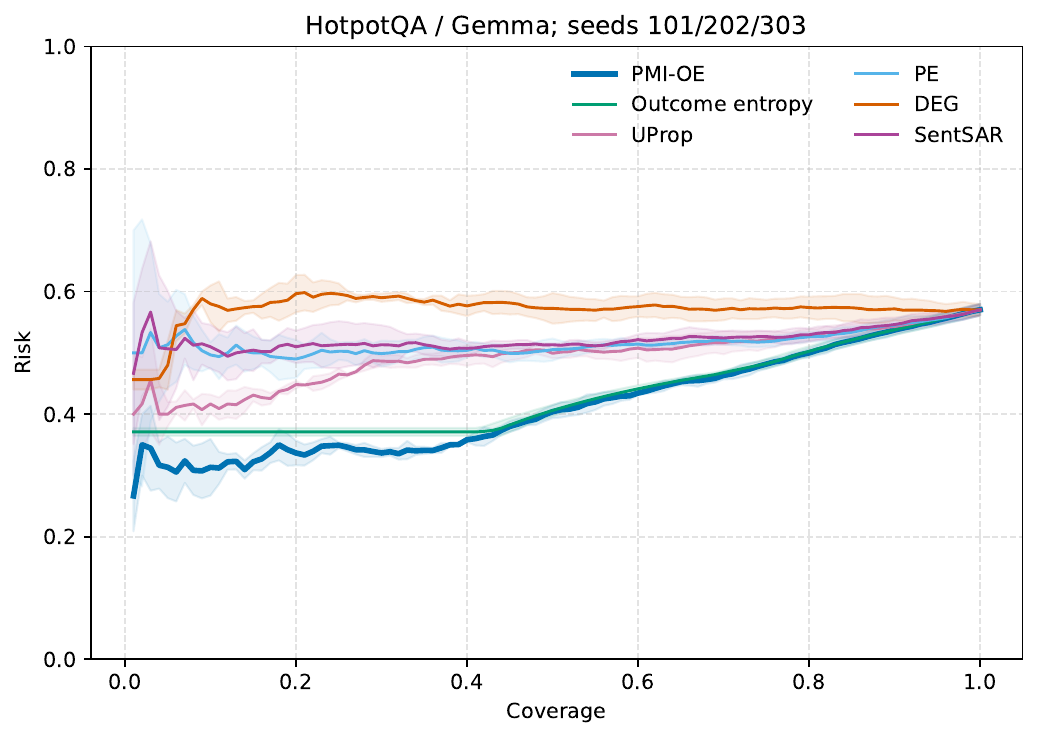}
        \centerline{\small (b) Gemma}
    \end{minipage}
    \par\medskip
    \begin{minipage}[t]{0.48\textwidth}
        \centering
        \includegraphics[width=\linewidth]
        {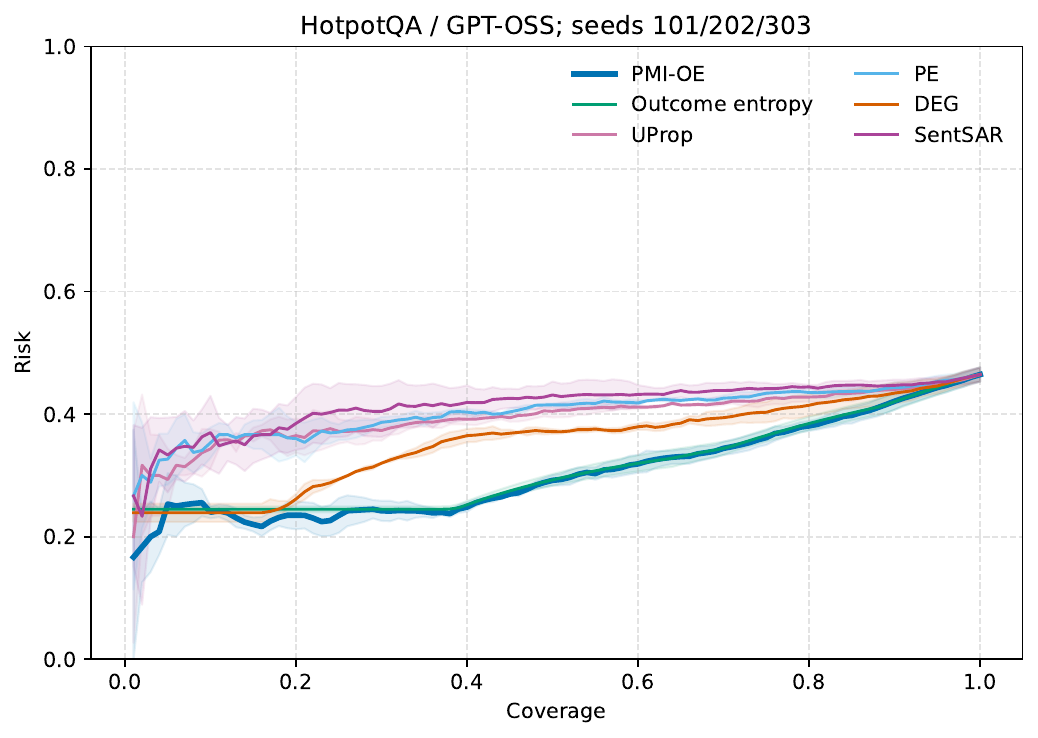}
        \centerline{\small (c) GPT-OSS}
    \end{minipage}
    \caption{\textbf{Selective prediction on HotpotQA.}
    Risk--coverage curves are computed over the fixed 1,000-example subset.
    Curves and shaded regions denote the mean and sample standard deviation
    over the three seeds. Lower is better.}
    \label{fig:selective-prediction-hotpotqa}
\end{figure*}

\paragraph{Overall performance.}
PMI-OE obtains the lowest mean AURC in eight of the nine
dataset--backbone settings. \textcolor{black}{Averaged across all nine settings, PMI-OE obtains an AURC of \(0.251\),
compared with \(0.263\) for outcome entropy, the strongest baseline evaluated
in this selective-prediction analysis.}  The corresponding macro-average AUARC values are \(0.749\) and
\(0.737\). \textcolor{black}{These results show that the failure-detection improvements also yield lower
retained-set risk across most evaluated coverage levels.}

\paragraph{DBBench.}
As shown in Figure~\ref{fig:selective-prediction-dbbench}, PMI-OE achieves the
lowest AURC for Qwen and Gemma, with values of \(0.259\) and \(0.536\),
respectively. The best competing values, both from outcome entropy, are
\(0.282\) and \(0.563\). At \(50\%\) coverage, PMI-OE reduces the mean retained
risk from \(0.242\) to \(0.211\) for Qwen and from \(0.535\) to \(0.502\) for
Gemma. DBBench with GPT-OSS is the single exception to the overall pattern:
outcome entropy obtains an AURC of \(0.264\), compared with \(0.288\) for
PMI-OE. \textcolor{black}{This exception shows that PMI-OE does not improve selective-prediction ranking
in every evaluated setting.}

\paragraph{StrategyQA.}
\textcolor{black}{PMI-OE improves AURC across all three StrategyQA backbones, with particularly
large relative reductions because the competing AURCs are already low.} PMI-OE obtains AURC values
of \(0.044\), \(0.028\), and \(0.016\) for Qwen, Gemma, and GPT-OSS,
respectively, corresponding to AUARC values of \(0.956\), \(0.972\), and
\(0.984\). The best baseline AURCs are \(0.062\), \(0.035\), and \(0.031\).
Thus, PMI-OE consistently concentrates failures among the examples rejected
first, while preserving a low-risk retained set across all three backbones.

\paragraph{HotpotQA.}
PMI-OE also achieves the lowest AURC for all three HotpotQA backbones
(Figure~\ref{fig:selective-prediction-hotpotqa}), with values of \(0.369\),
\(0.414\), and \(0.305\) for Qwen, Gemma, and GPT-OSS. Outcome entropy is the
closest baseline, with corresponding values of \(0.376\), \(0.431\), and
\(0.310\). The margins are smaller than on StrategyQA, but their consistency
across the three backbones supports the conclusion that PMI-OE improves
selective prediction beyond unweighted outcome frequencies.

\section{Complete Sampling-Efficiency Results}
\label{sec:complete-sampling-efficiency}

The main paper reports representative sampling-efficiency results for
DBBench/Gemma and StrategyQA/Qwen. Here, we report results for all nine
dataset--backbone combinations. We study the two sampling budgets separately:
\(N\), the number of candidate decisions sampled at each visited step, and
\(Z\), the number of complete trajectories used to construct the outcome
distribution. To improve readability, we report the \(N\)- and \(Z\)-sweep
results in separate figures for each benchmark.

\paragraph{Evaluation protocol.}
For the \(N\) sweep, we fix \(Z=4\) and use seed \(303\). DBBench/Gemma and StrategyQA/Qwen use
\(N\in\{1,2,3,4,6,8\}\), while the remaining seven settings use
\(N\in\{1,2,4,6\}\). Each point reports failure-detection
performance at the indicated candidate budget.
Because this analysis uses one seed, it is intended as a sampling-budget
diagnostic rather than a cross-seed significance analysis.

For the \(Z\) sweep, we fix \(N=4\) and evaluate
\(Z\in\{2,3,4\}\). Each point aggregates seeds \(101\), \(202\), and \(303\)
and five deterministic trajectory orderings per seed, yielding \(15\)
evaluations for each budget. The curves report the mean, and the error bars
report the sample standard deviation over these evaluations. Prefixes from the
same independently realized trajectory pools are used across values of \(Z\),
so this sweep isolates the effect of observing additional complete outcomes.

\begin{figure*}[t]
  \centering

  \includegraphics[width=0.82\textwidth]
    {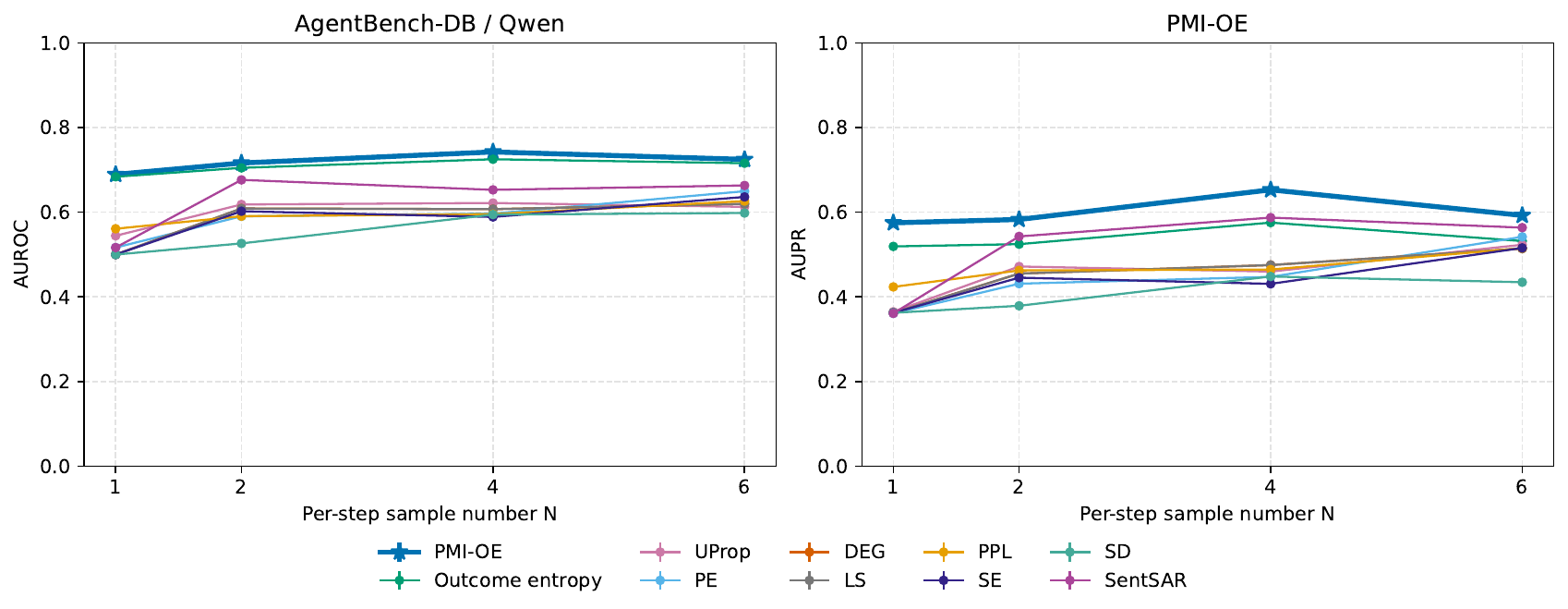}

  \par\medskip

  \includegraphics[width=0.82\textwidth]
    {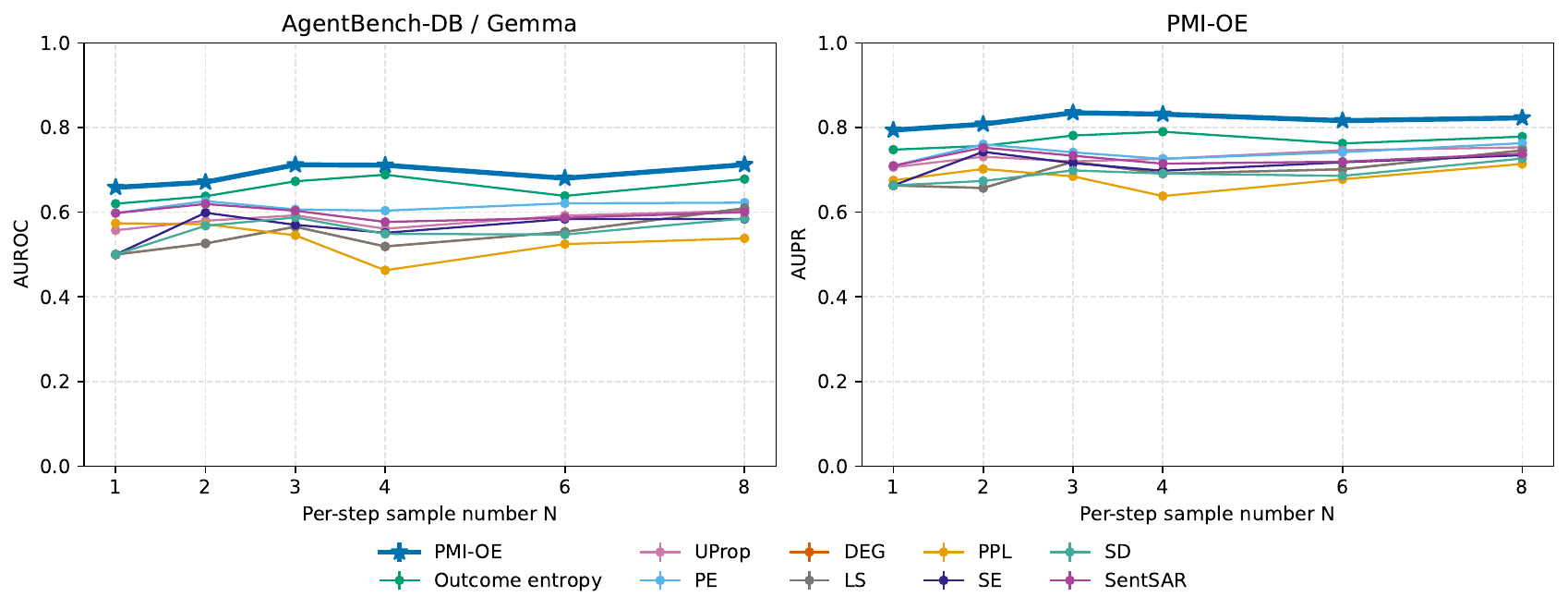}

  \par\medskip

  \includegraphics[width=0.82\textwidth]
    {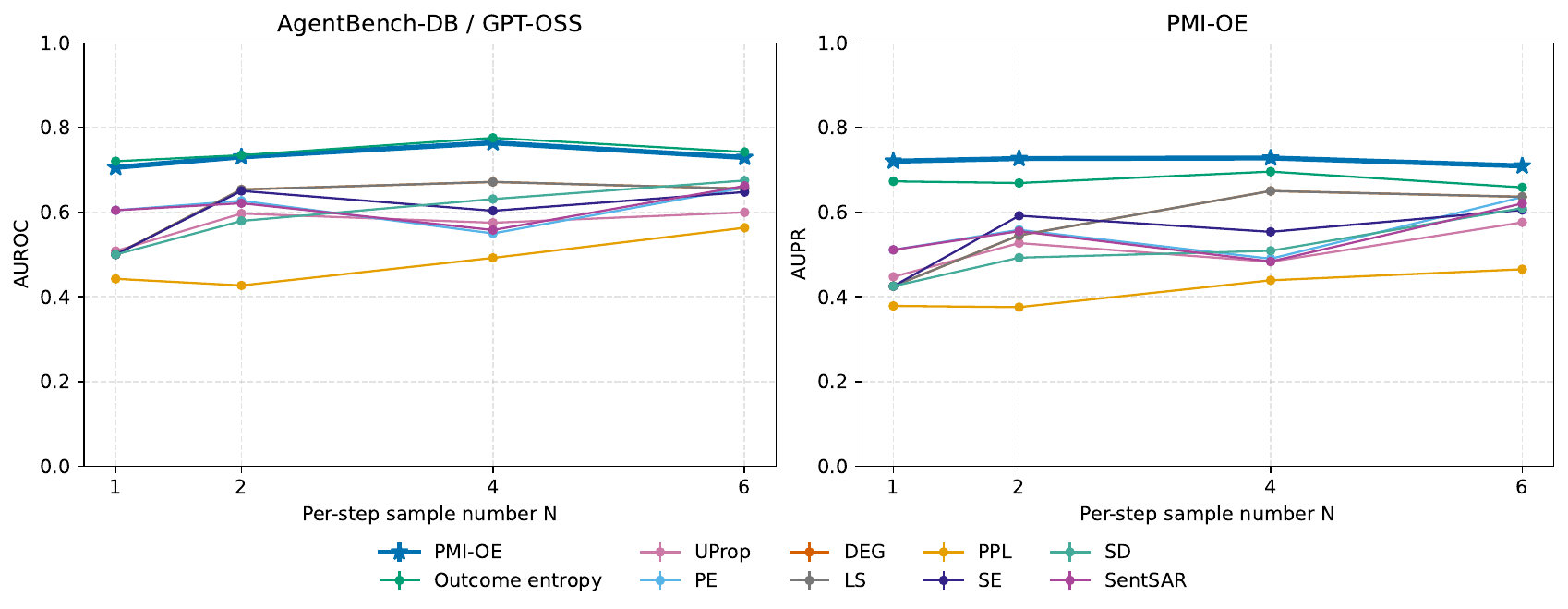}

  \caption{\textbf{Sampling efficiency with respect to the per-step candidate
  budget \(N\) on DBBench.}
  From top to bottom, the rows correspond to Qwen, Gemma, and GPT-OSS.
  Each row reports AUROC and AUPR as \(N\) varies, with the trajectory
  budget fixed at \(Z=4\).}
  \label{fig:sampling-efficiency-dbbench-n}
\end{figure*}

\begin{figure*}[t]
  \centering

  \includegraphics[width=0.82\textwidth]
    {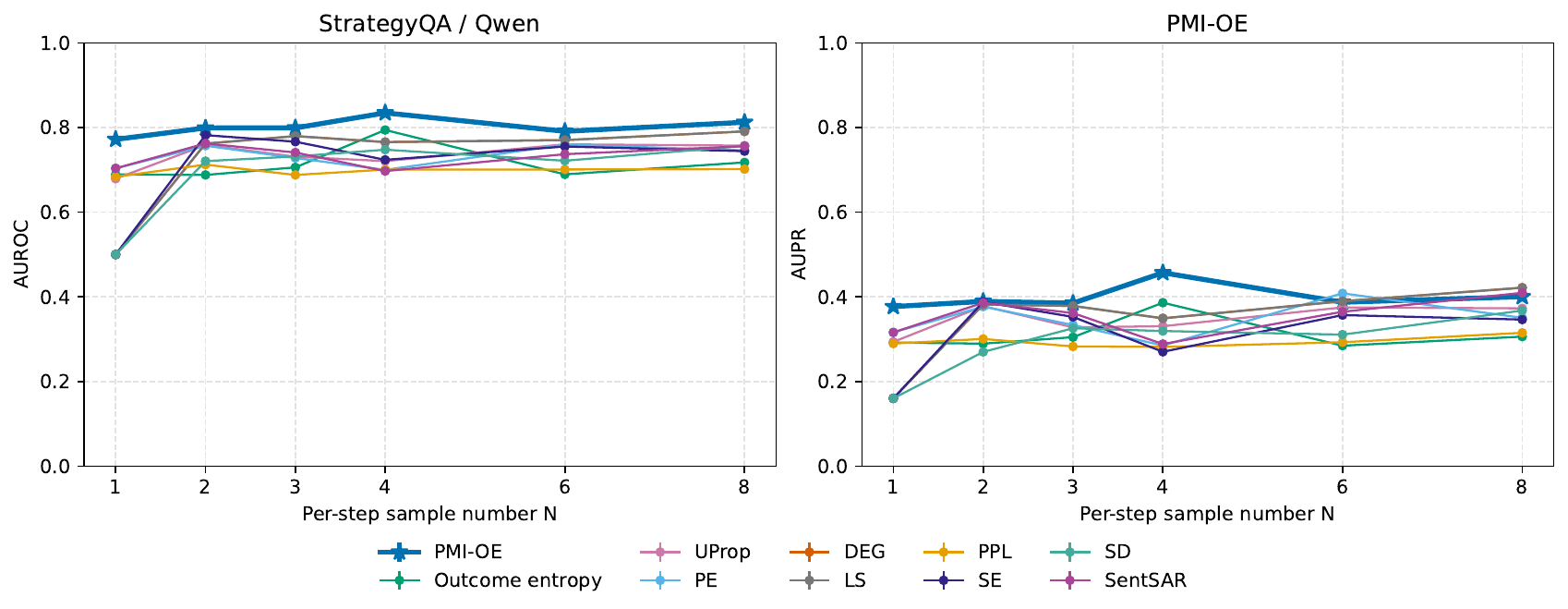}

  \par\medskip

  \includegraphics[width=0.82\textwidth]
    {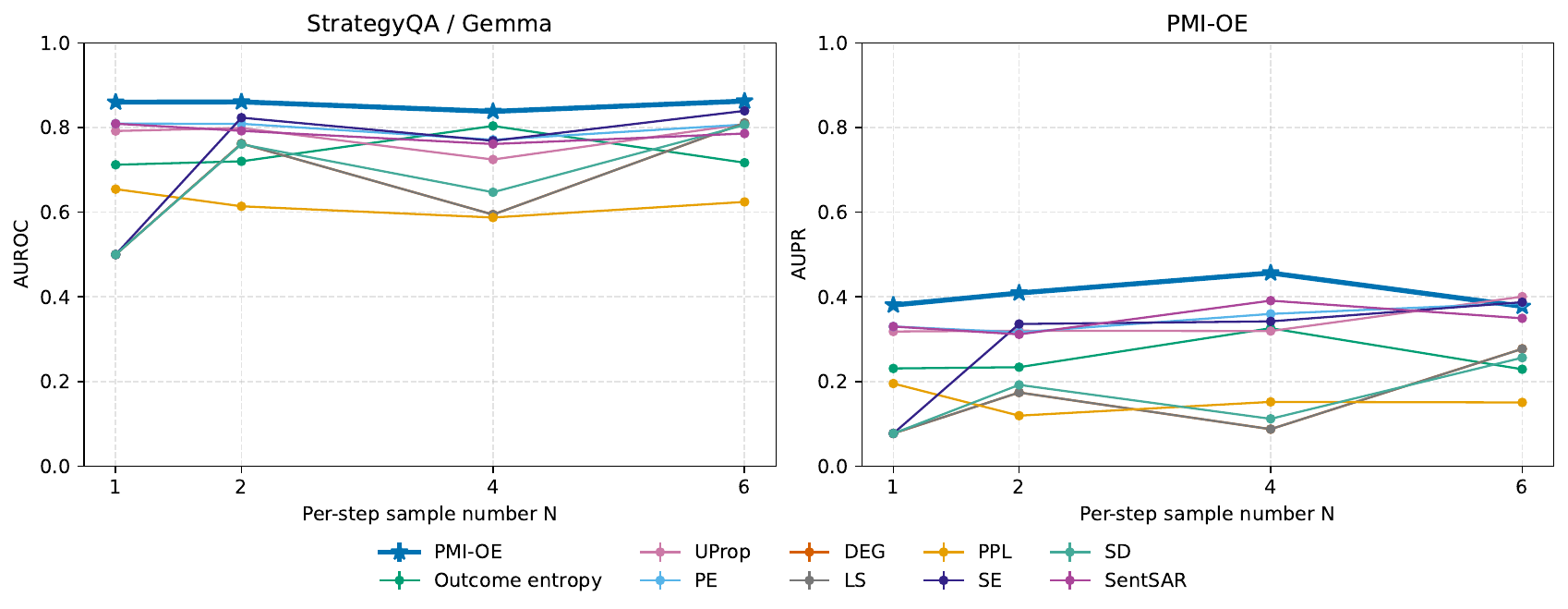}

  \par\medskip

  \includegraphics[width=0.82\textwidth]
    {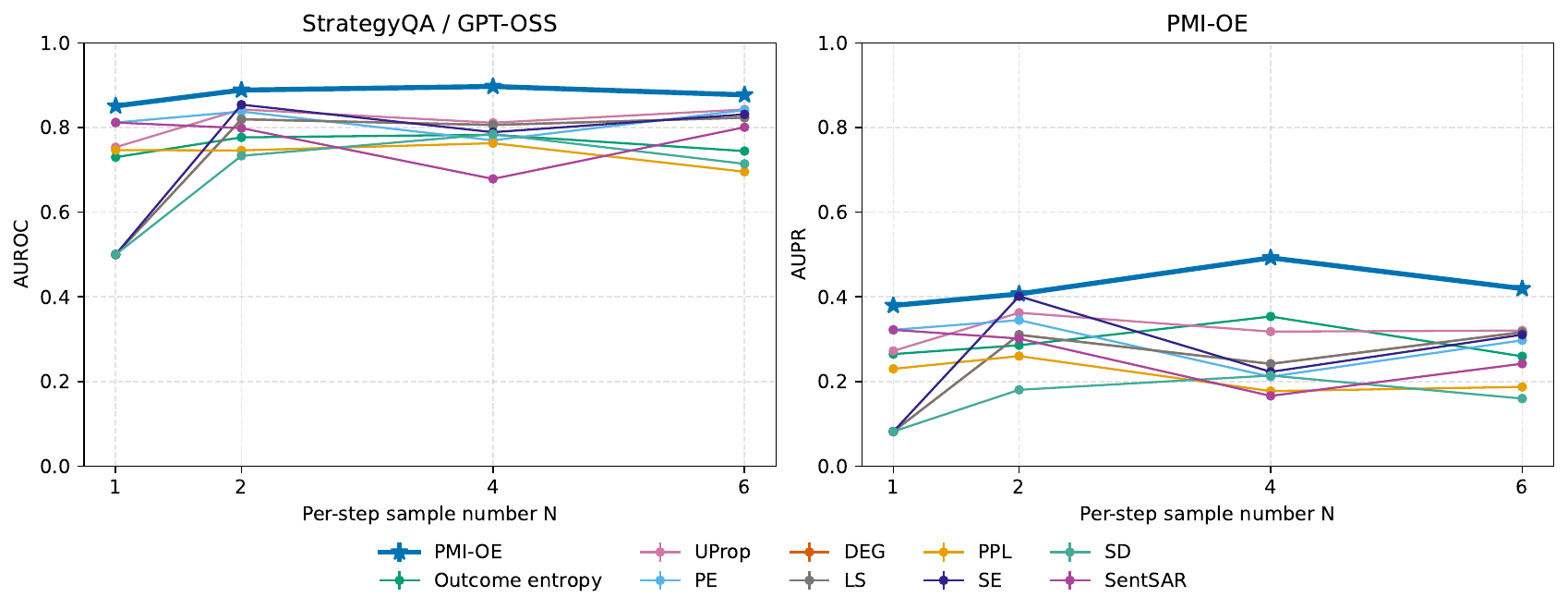}

  \caption{\textbf{Sampling efficiency with respect to the per-step candidate
  budget \(N\) on StrategyQA.}
  From top to bottom, the rows correspond to Qwen, Gemma, and GPT-OSS.
  Each row reports AUROC and AUPR as \(N\) varies, with the trajectory
  budget fixed at \(Z=4\).}
  \label{fig:sampling-efficiency-strategyqa-n}
\end{figure*}

\begin{figure*}[t]
  \centering

  \includegraphics[width=0.82\textwidth]
    {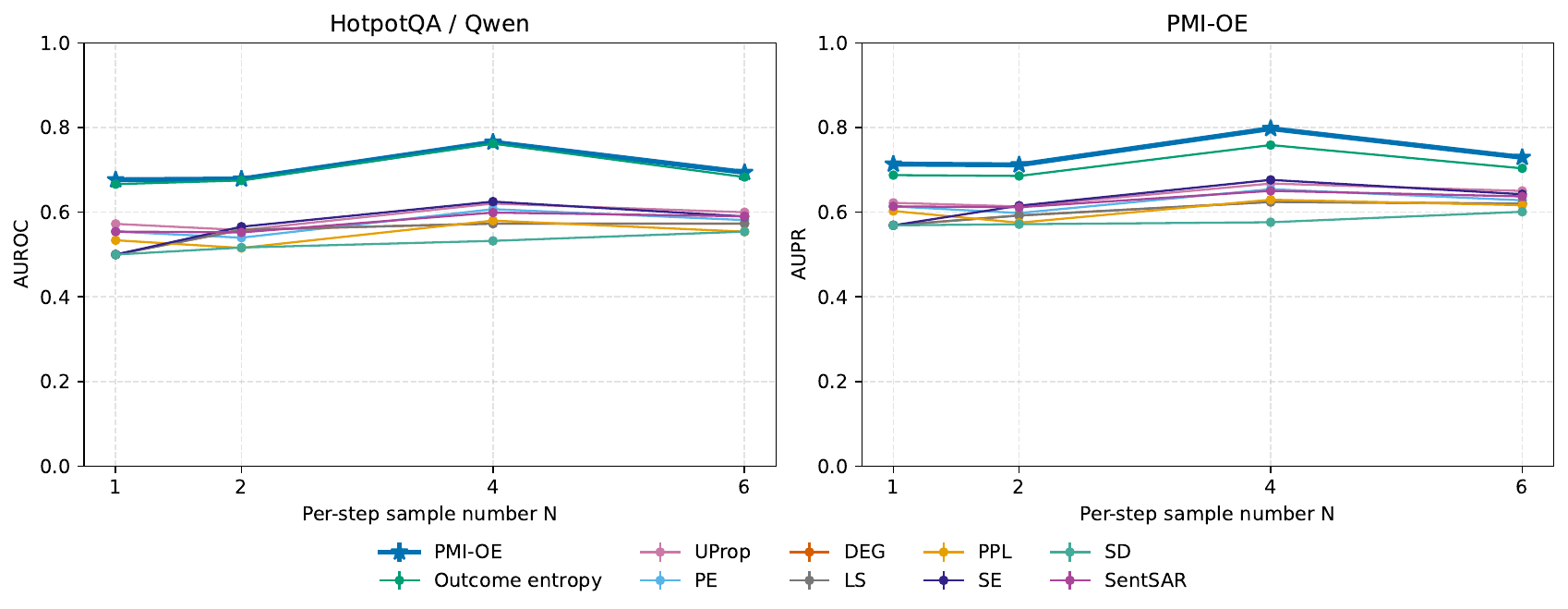}

  \par\medskip

  \includegraphics[width=0.82\textwidth]
    {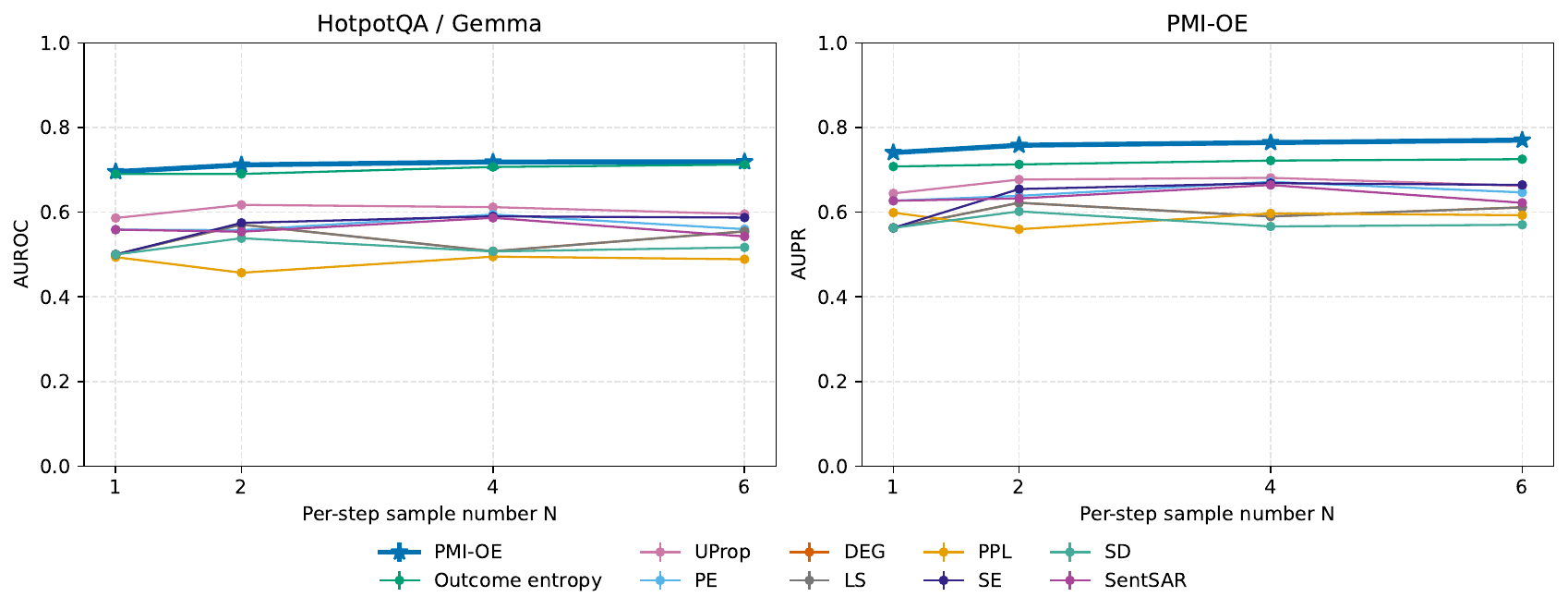}

  \par\medskip

  \includegraphics[width=0.82\textwidth]
    {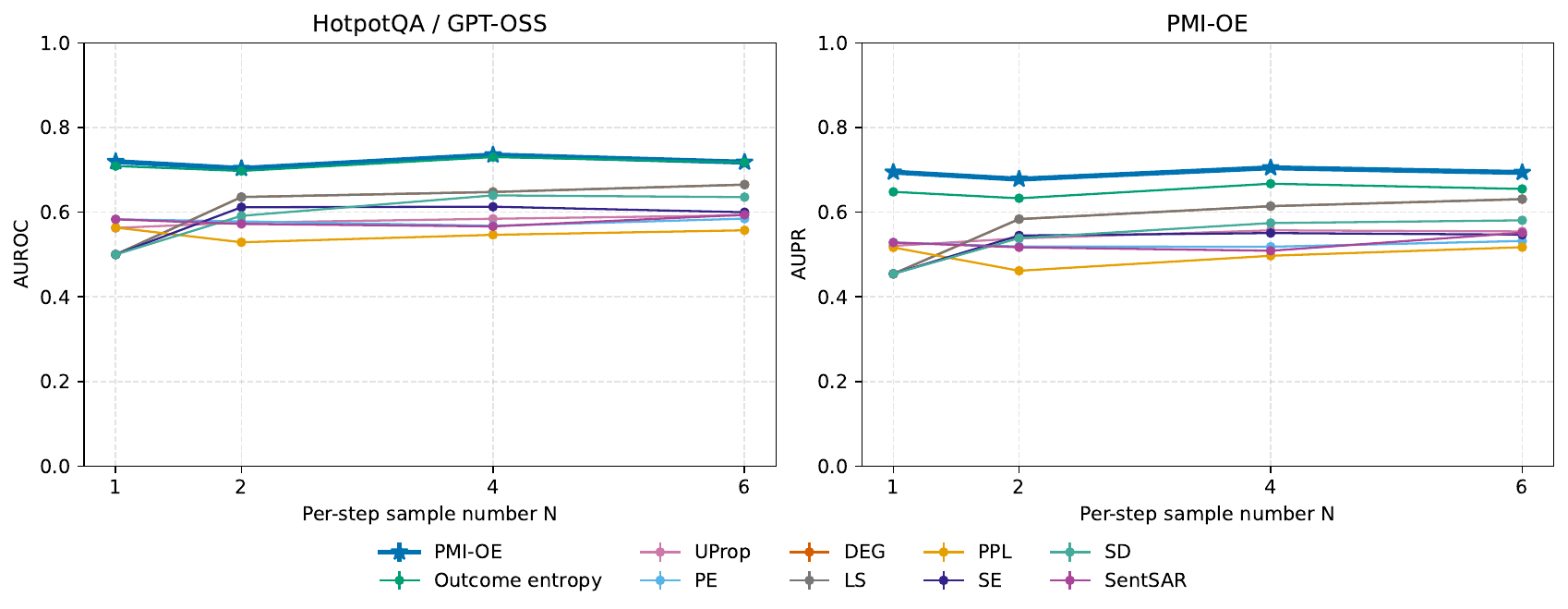}

  \caption{\textbf{Sampling efficiency with respect to the per-step candidate
  budget \(N\) on HotpotQA.}
  From top to bottom, the rows correspond to Qwen, Gemma, and GPT-OSS.
  Each row reports AUROC and AUPR as \(N\) varies, with the trajectory
  budget fixed at \(Z=4\).}
  \label{fig:sampling-efficiency-hotpotqa-n}
\end{figure*}

\paragraph{Effect of the per-step candidate budget.}
Figures~\ref{fig:sampling-efficiency-dbbench-n},
\ref{fig:sampling-efficiency-strategyqa-n}, and
\ref{fig:sampling-efficiency-hotpotqa-n} report the complete candidate-budget
results for DBBench, StrategyQA, and HotpotQA, respectively.

Across the candidate-budget results, PMI-OE obtains the highest AUPR in \(37\) of
the \(40\) evaluated dataset--backbone--budget cells and the highest AUROC in
\(36\) of \(40\). At the primary configuration \(N=4\), PMI-OE achieves the
highest AUPR in all nine dataset--backbone combinations and the highest AUROC
in eight. The only AUROC exception is DBBench/GPT-OSS, where MC-OE performs
slightly better.

Increasing \(N\) beyond four does not produce uniform improvements. Several
settings attain their strongest performance at \(N=4\), whereas
HotpotQA/Gemma continues to improve modestly through \(N=6\). The
overall results indicate that aggressively increasing the local candidate
budget is not consistently beneficial. A moderate budget of \(N=4\) already
provides sufficient local evidence to estimate useful decision instability
and becomes the strong and economical choice.

\begin{figure*}[t]
  \centering

  \includegraphics[width=0.82\textwidth]
    {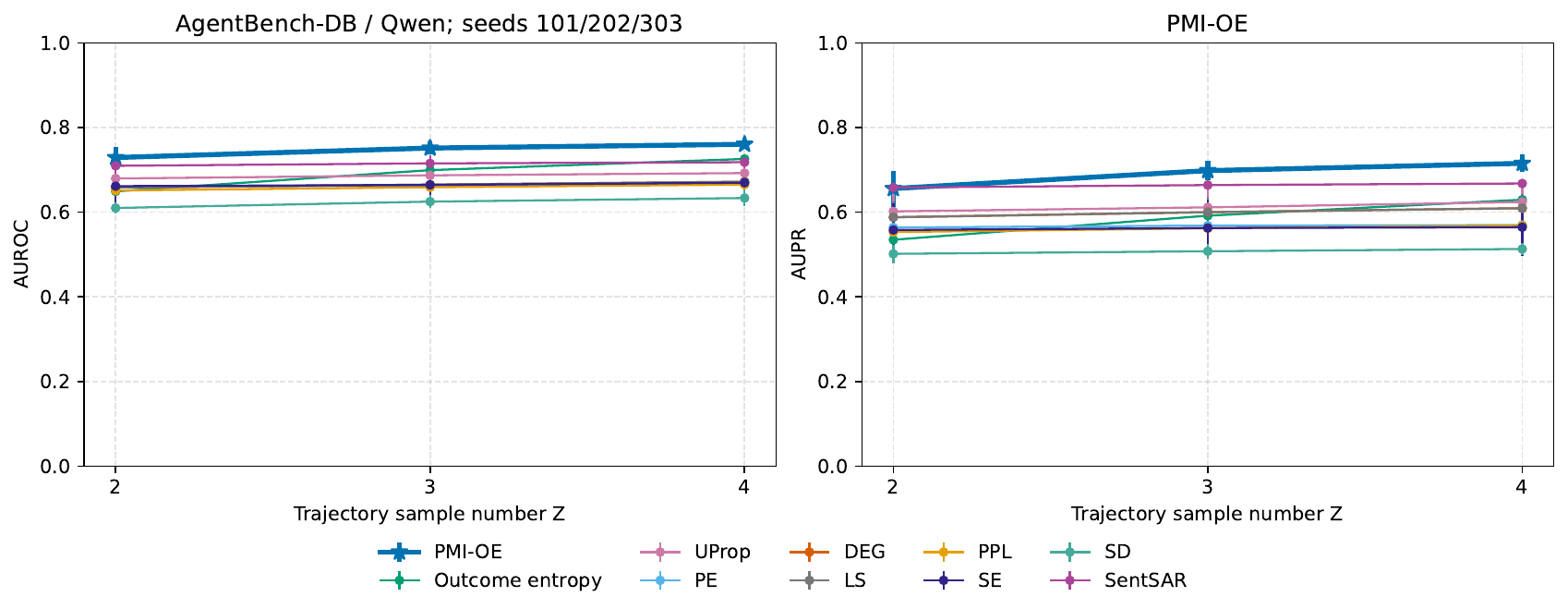}

  \par\medskip

  \includegraphics[width=0.82\textwidth]
    {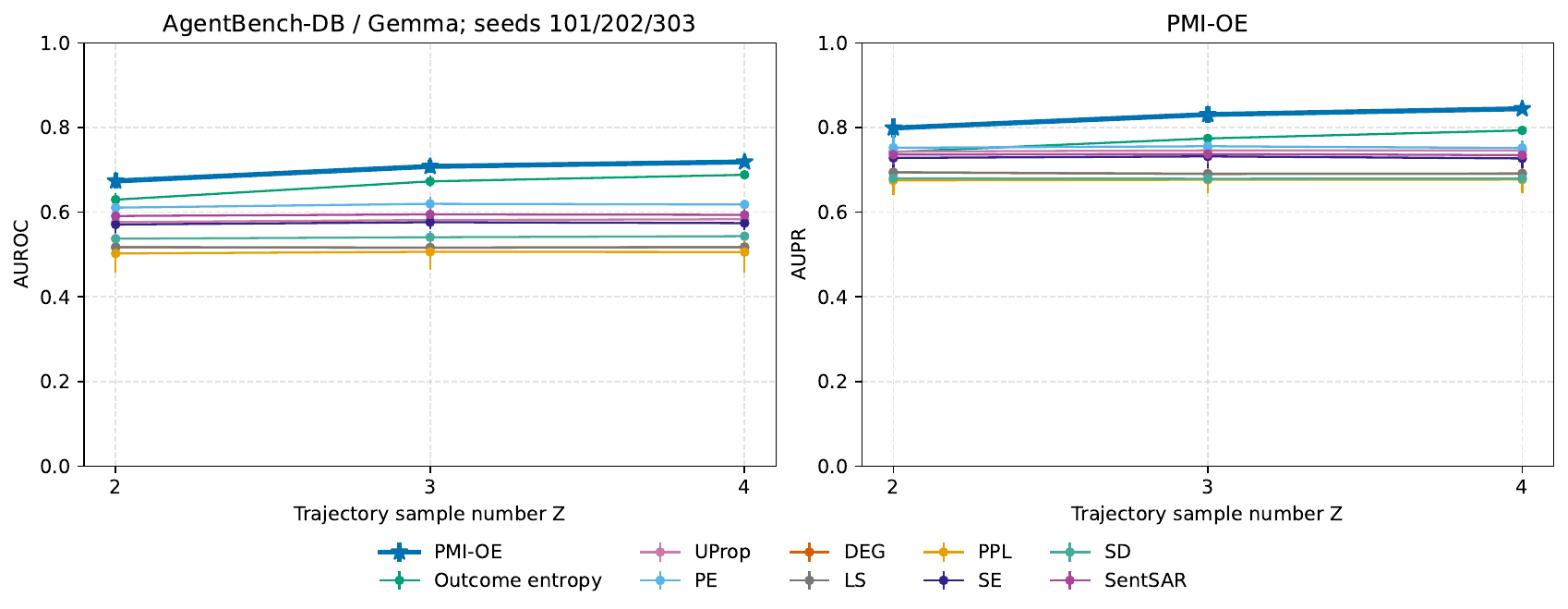}

  \par\medskip

  \includegraphics[width=0.82\textwidth]
    {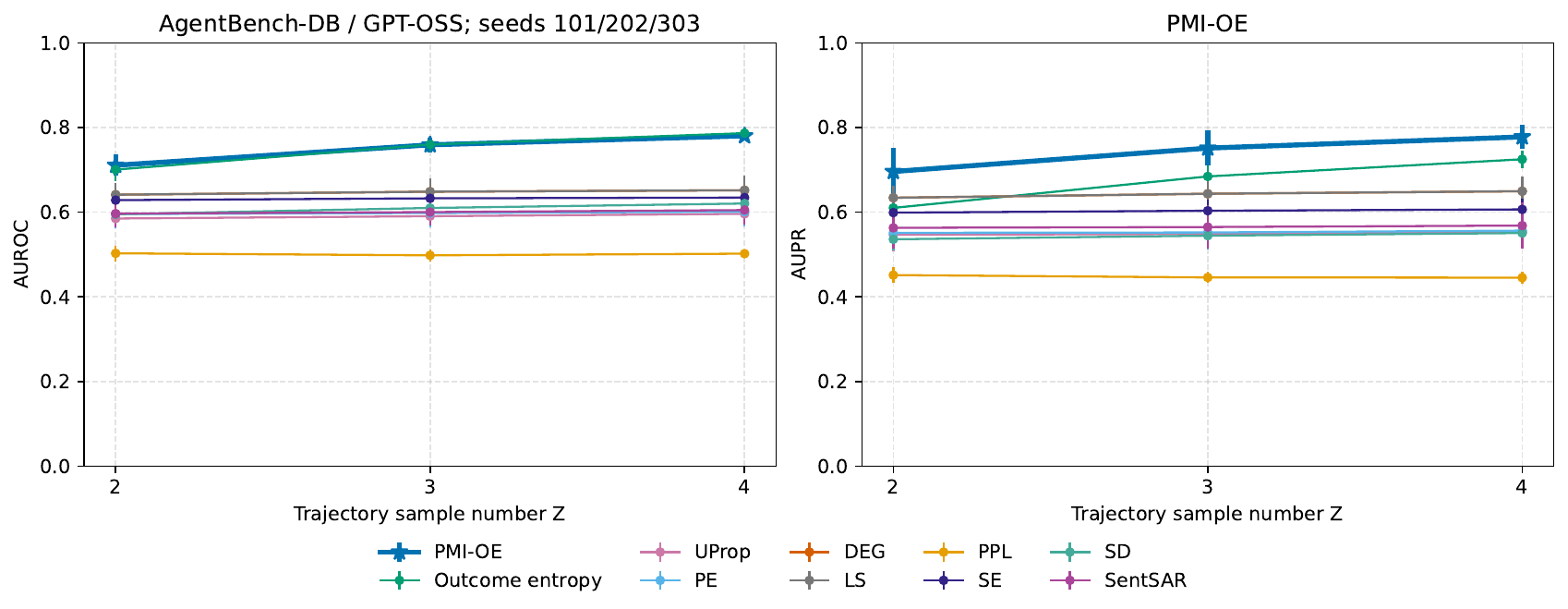}

  \caption{\textbf{Sampling efficiency with respect to the trajectory budget
  \(Z\) on DBBench.}
  From top to bottom, the rows correspond to Qwen, Gemma, and GPT-OSS.
  Each row reports AUROC and AUPR as \(Z\) varies, with the per-step
  candidate budget fixed at \(N=4\).}
  \label{fig:sampling-efficiency-dbbench-z}
\end{figure*}

\begin{figure*}[t]
  \centering

  \includegraphics[width=0.82\textwidth]
    {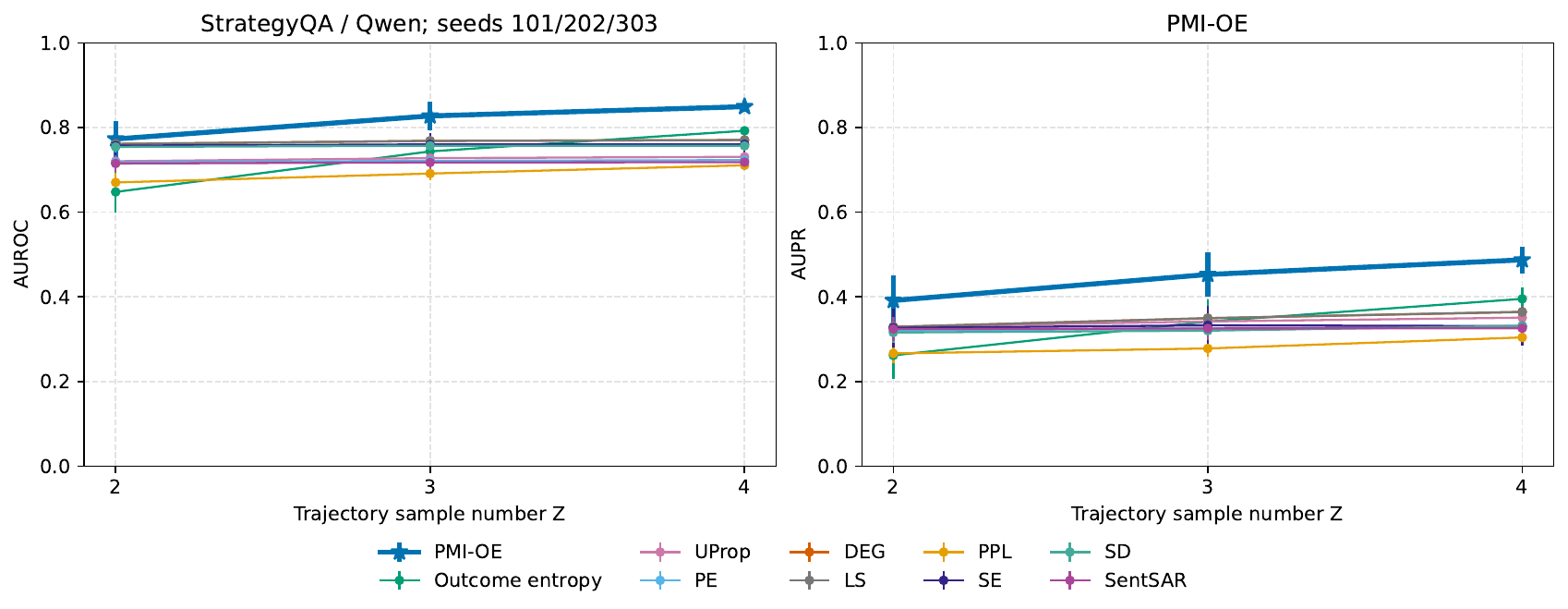}

  \par\medskip

  \includegraphics[width=0.82\textwidth]
    {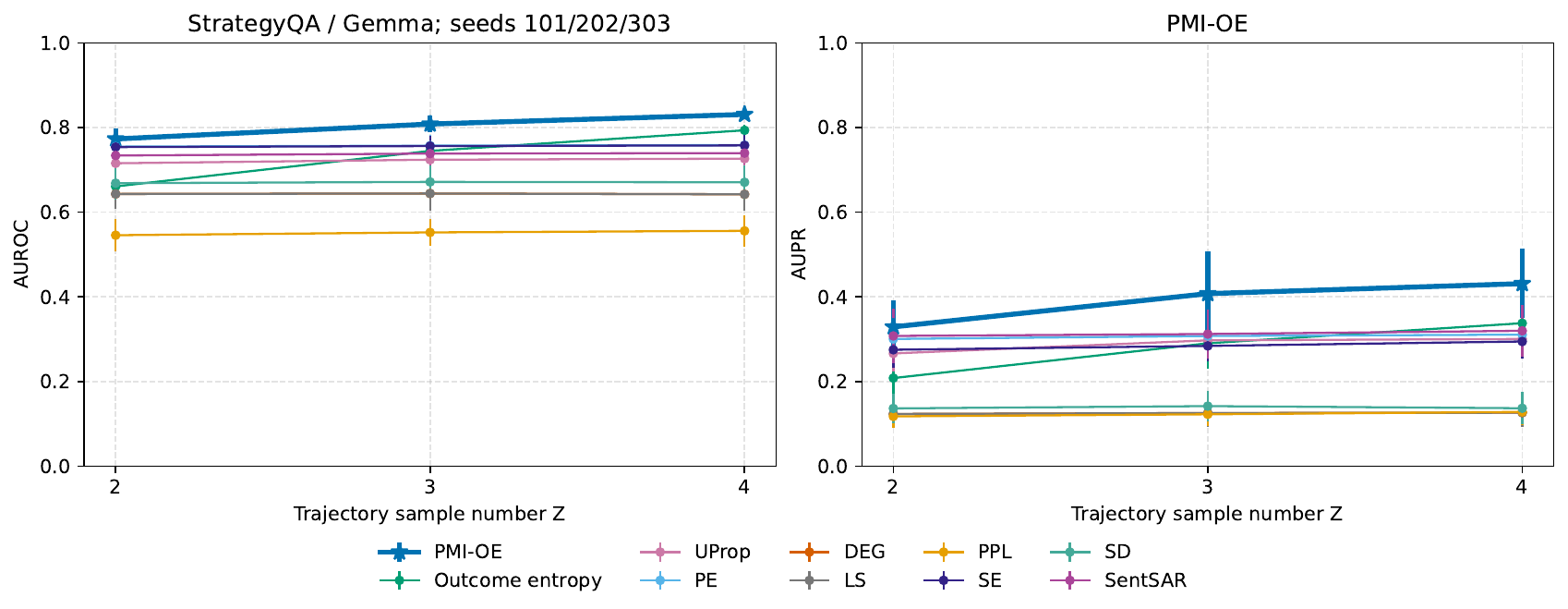}

  \par\medskip

  \includegraphics[width=0.82\textwidth]
    {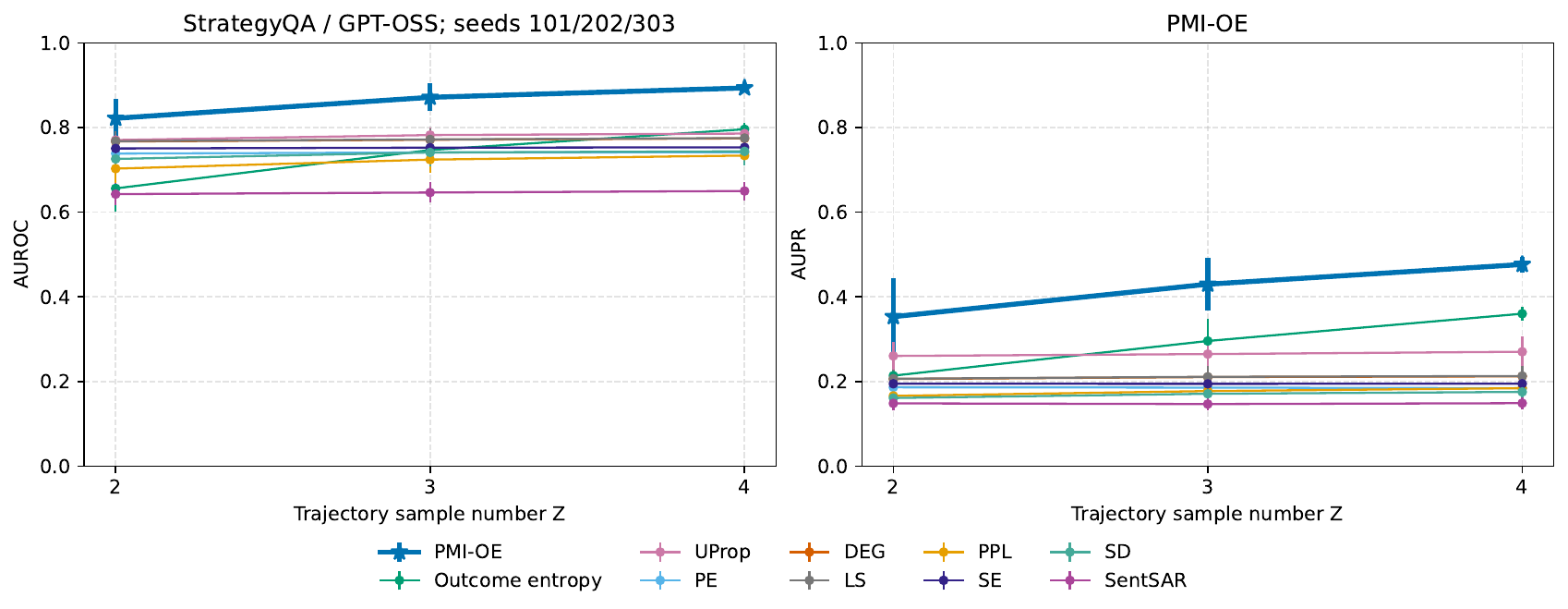}

  \caption{\textbf{Sampling efficiency with respect to the trajectory budget
  \(Z\) on StrategyQA.}
  From top to bottom, the rows correspond to Qwen, Gemma, and GPT-OSS.
  Each row reports AUROC and AUPR as \(Z\) varies, with the per-step
  candidate budget fixed at \(N=4\).}
  \label{fig:sampling-efficiency-strategyqa-z}
\end{figure*}

\begin{figure*}[t]
  \centering

  \includegraphics[width=0.82\textwidth]
    {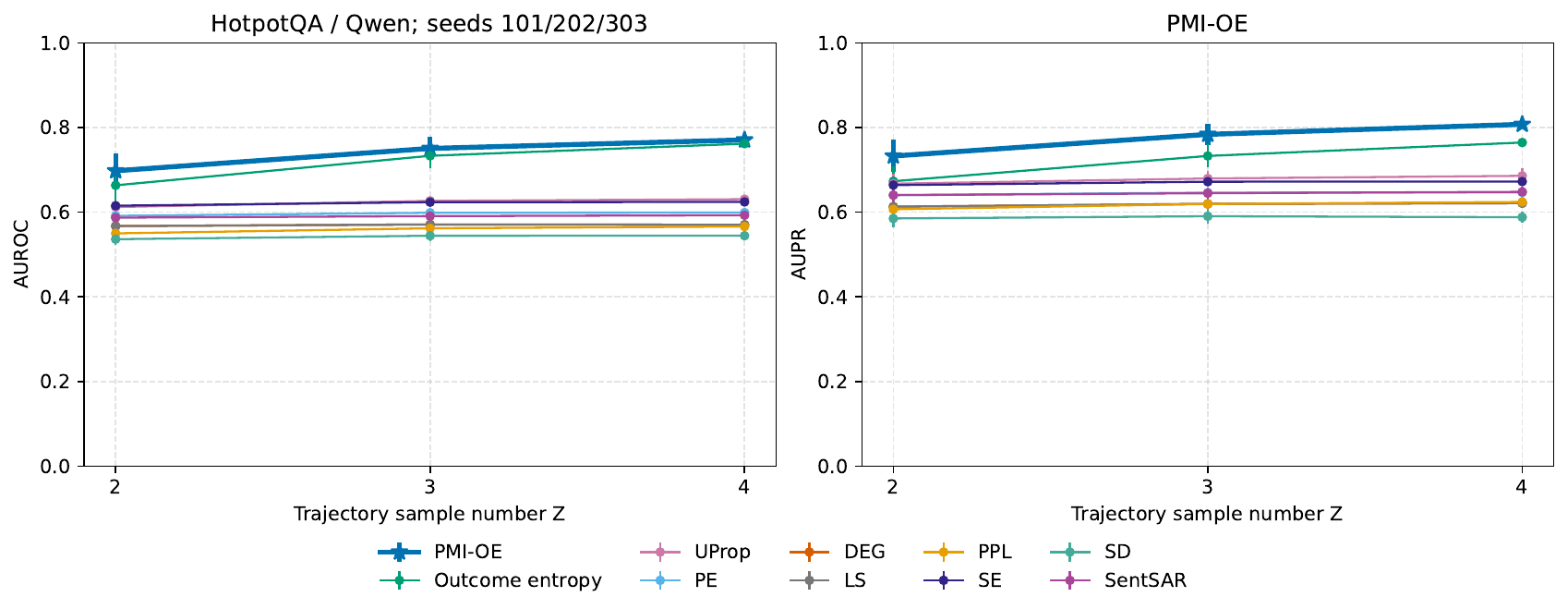}

  \par\medskip

  \includegraphics[width=0.82\textwidth]
    {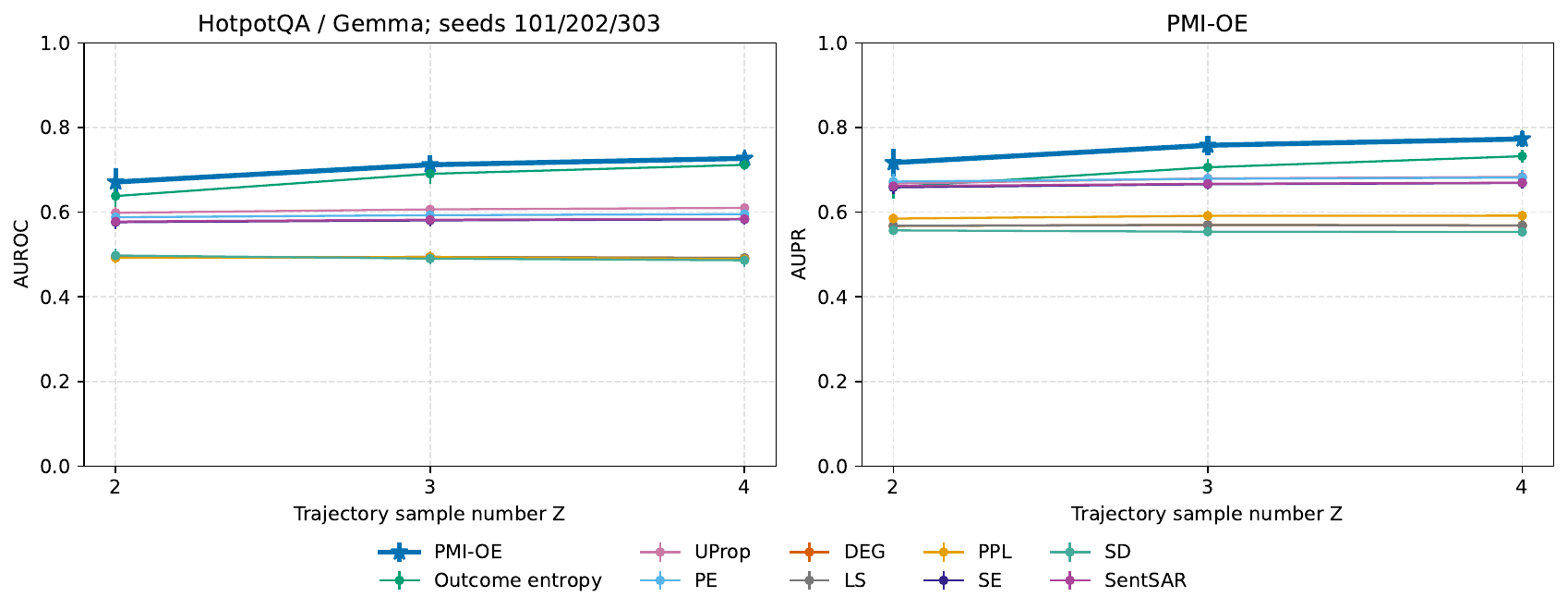}

  \par\medskip

  \includegraphics[width=0.82\textwidth]
    {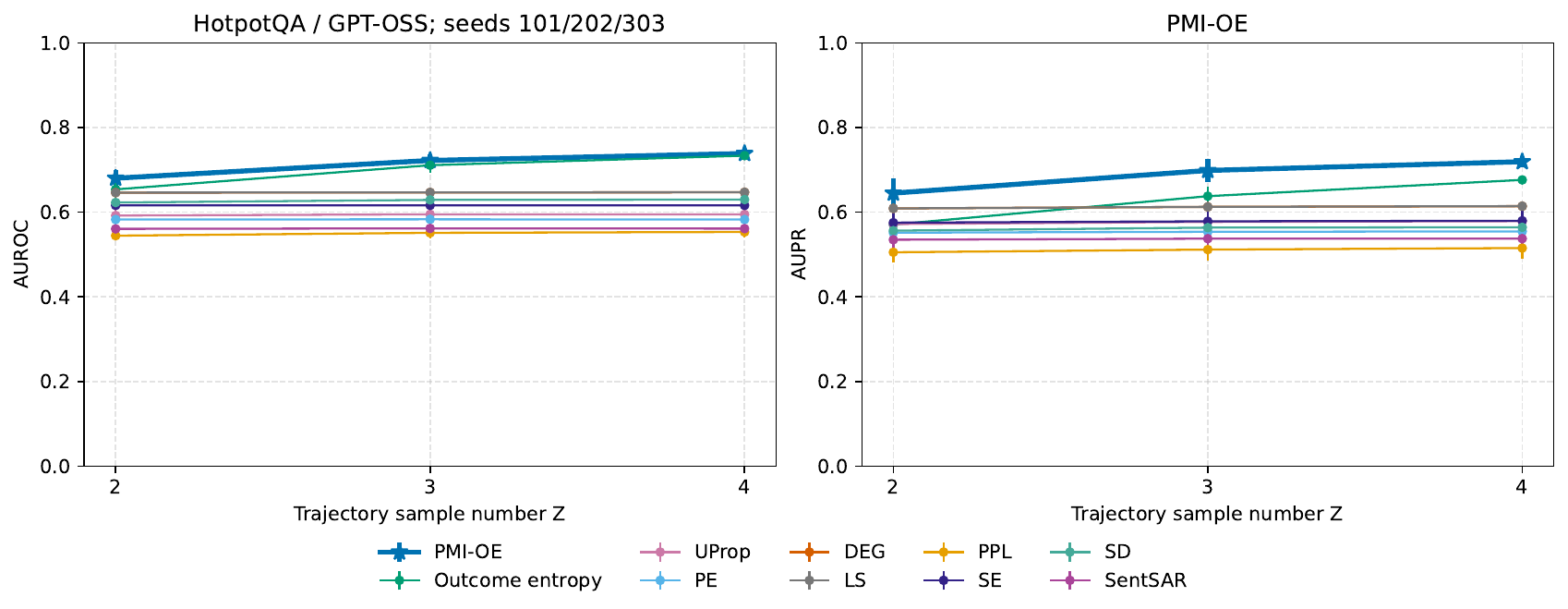}

  \caption{\textbf{Sampling efficiency with respect to the trajectory budget
  \(Z\) on HotpotQA.}
  From top to bottom, the rows correspond to Qwen, Gemma, and GPT-OSS.
  Each row reports AUROC and AUPR as \(Z\) varies, with the per-step
  candidate budget fixed at \(N=4\).}
  \label{fig:sampling-efficiency-hotpotqa-z}
\end{figure*}

\paragraph{Effect of the trajectory budget.}
Figures~\ref{fig:sampling-efficiency-dbbench-z},
\ref{fig:sampling-efficiency-strategyqa-z}, and
\ref{fig:sampling-efficiency-hotpotqa-z} report the corresponding trajectory
budget results.

The trajectory sweep exhibits a clearer and more consistent pattern than the
candidate-budget sweep. PMI-OE achieves the highest AUPR across
most evaluated trajectory budgets; SentSAR is slightly better on
DBBench/Qwen at \(Z=2\). For AUROC, MC-OE is slightly better on
DBBench/GPT-OSS at \(Z=3\) and \(Z=4\).

Increasing \(Z\) from two to four improves PMI-OE in every evaluated setting.
The largest AUPR improvements occur on StrategyQA. These consistent gains indicate that additional
complete trajectories are particularly valuable because they expand coverage
of the semantic outcome distribution rather than only refining local
instability estimates along already observed trajectories.

\paragraph{Summary.}
The complete results extend the two representative settings reported in the
main paper. Increasing the number of complete trajectories produces the most
consistent improvements because it reveals additional evidence about the
distribution of final outcomes. In contrast, a moderate per-step candidate
budget is already sufficient to expose useful decision instability, and
increasing \(N\) beyond four produces smaller and less consistent changes.
Together, these findings support the fixed primary configuration \(N=4\) and
\(Z=4\) as a practical balance between sampling cost and failure-detection
performance.

\FloatBarrier
\end{document}